\documentclass[10pt,twocolumn,letterpaper]{article}

\usepackage[pagenumbers]{cvpr}

\usepackage{calligra}
\usepackage{colortbl}
\usepackage{pgfplots}
\pgfplotsset{compat=1.18}
\usepgfplotslibrary{groupplots}
\usetikzlibrary{arrows.meta,decorations.pathreplacing}

\DeclareMathOperator*{\argmin}{arg\,min}

\makeatletter
\renewcommand\paragraph{\@startsection{paragraph}{4}{\z@}{2pt \@plus 1pt \@minus 1pt}{-1em}{\normalfont\normalsize\bfseries}}
\makeatother

\newcommand{\ours}{MySAM\xspace}

\definecolor{personalgreen}{RGB}{0, 128, 1}
\definecolor{personalred}{RGB}{128, 0, 0}

\definecolor{OrangeFrame}{HTML}{D79B00}
\definecolor{OliveGreen}{RGB}{85, 107, 47}
\definecolor{BrickRed}{RGB}{156, 32, 32}
\definecolor{LightSteelBlue1}{RGB}{202, 225, 255}

\definecolor{appleblue}{RGB}{80,122,255}
\definecolor{appleteal}{RGB}{85,163,152}
\definecolor{applepurple}{RGB}{138,107,221}
\definecolor{applemustard}{RGB}{234,179,77}
\definecolor{appleorange}{RGB}{255,127,80}
\definecolor{applebrown}{RGB}{162,121,92}

\definecolor{appletealD1}{RGB}{68,130,122}
\definecolor{appletealL1}{RGB}{119,181,173}
\definecolor{appletealL2}{RGB}{153,200,193}
\definecolor{appletealL3}{RGB}{187,218,214}
\definecolor{appletealL35}{RGB}{204,228,224}
\definecolor{appletealL4}{RGB}{221,237,234}
\definecolor{appletealD2}{RGB}{51,98,91} 
\definecolor{appletealD4}{RGB}{17,33,30}
\definecolor{appletealD3}{RGB}{34,65,61}

\definecolor{appleorangeL2}{RGB}{255,178,150}
\definecolor{appleorangeD2}{RGB}{153,76,48}

\definecolor{appleorangeL1}{RGB}{255,153,115}

\definecolor{appleorangeD1}{RGB}{204,102,64}

\definecolor{applepink}{RGB}{217,127,174}
\definecolor{applebrownlight}{RGB}{193,153,121} 
\definecolor{applebrowndark}{RGB}{118,88,67}

\definecolor{applegreen}{RGB}{52,199,89}
\definecolor{appledeepgreen}{RGB}{34,135,74}

\definecolor{appleyellow}{RGB}{255,204,0}

\definecolor{applegreen-dark}{RGB}{34,135,74}
\definecolor{applegreen-light}{RGB}{190,237,204}
\definecolor{appleblue-dark}{RGB}{58,103,214}
\definecolor{appleblue-light}{RGB}{202,219,255}

\definecolor{teasergreen}{HTML}{25A825}
\definecolor{teaserorange}{HTML}{F0C131}
\definecolor{teaserblue}{HTML}{3D85C6}
\makeatletter
\newcommand\minuscule{\@setfontsize\minuscule{6}{6.2}}

\newcommand\eqfont{\fontsize{8}{12}\selectfont}
\makeatother

\definecolor{imagequerycolor}{RGB}{255,140,0}

\definecolor{textquerycolor}{rgb}{0.21,0.49,0.74}

\usepackage{nicefrac}

\definecolor{cvprblue}{rgb}{0.21,0.49,0.74}
\usepackage[pagebackref,breaklinks,colorlinks,allcolors=cvprblue]{hyperref}

\def\confName{CVPR}
\def\confYear{2027}

\title{\vspace{-8pt}
\ours: Inverting Any Object Identity into the Prompt Space of SAM3 \vspace{-2pt}}

\author{Tilemachos Aravanis \qquad Bill Psomas \qquad Giorgos Kordopatis-Zilos \qquad Giorgos Tolias\\
Visual Recognition Group, FEE, Czech Technical University in Prague
}

\begin{document}
\maketitle
\begin{abstract}
We address personalized segmentation, where given a single reference image with a masked object, the goal is to segment all objects sharing its identity in a new image, and nothing when it is absent.
SAM3, the most capable segmentation foundation model, does not support this task since language cannot always describe what sets an object apart from its look-alikes.
We show that the prompt space of SAM3, though trained with semantic supervision, can encode object identity. We introduce \ours, which inverts the masked reference into prompt embeddings of a frozen SAM3, without additional pre-training on labeled object identities; optimization runs once per reference object, and each test image needs one forward pass. 
Augmented views of the reference alone are not enough to learn the discrimination of the object from its look-alikes. The key is hard but diverse negatives, retrieved from unlabeled images, which steer \ours from the object's semantics to its identity. \ours sets a new state of the art on the largest personalized segmentation benchmark to date, the first to include hard negatives, \ie images with look-alikes present and the object absent. \href{http://vrg.fel.cvut.cz/MySAM/}{\textcolor{appleteal}{\textbf{Project Page}}}
\vspace{-5pt}
\end{abstract}
    
\section{Introduction}
\label{sec:intro}

\begin{figure}[t]
\centering
\renewcommand{\arraystretch}{0}
\setlength{\fboxsep}{1pt}
\setlength{\fboxrule}{1.5pt}
\newlength{\teasergap}
\setlength{\teasergap}{2pt}
\newlength{\teasercellw}
\setlength{\teasercellw}{0.3\linewidth}
\newlength{\teasercellh}
\setlength{\teasercellh}{0.85\teasercellw}
\newcommand{\teasercell}[1]{\includegraphics[width=\teasercellw,trim=0 30bp 0 60bp,clip]{figs/#1}}
\newcommand{\teasertext}[1]{\raisebox{\fboxsep}[\teasercellh][0pt]{\colorbox{applepurple!12}{%
\parbox[b][\dimexpr\teasercellh-2\fboxsep][c]{\dimexpr\teasercellw-2\fboxsep}{%
\centering\scriptsize\itshape ``#1''}}}}
\newcommand{\teaserhead}[1]{\parbox[b]{\teasercellw}{\centering\scriptsize\itshape #1\par\vspace{1pt}}}
\newcommand{\teasergroup}[2]{\fcolorbox{#1}{white}{%
\begin{tabular}{@{}c@{\hspace{\teasergap}}c@{\hspace{\teasergap}}c@{}}#2\end{tabular}}}
\teasergroup{white}{\teaserhead{Reference} & \teaserhead{Test Image} & \teaserhead{Test Image} \\} \\[-\fboxrule]
\teasergroup{appleteal}{%
\teasercell{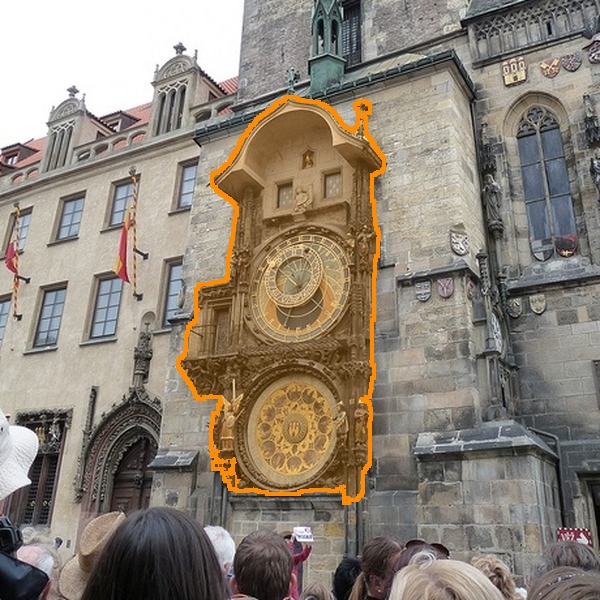} & \teasercell{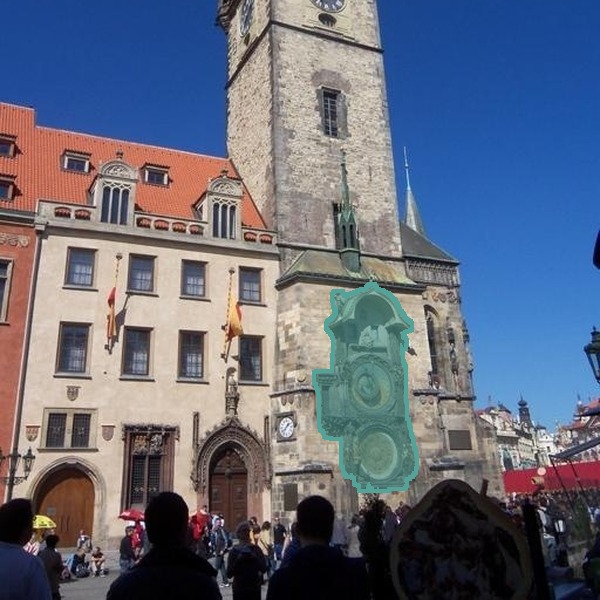} & \teasercell{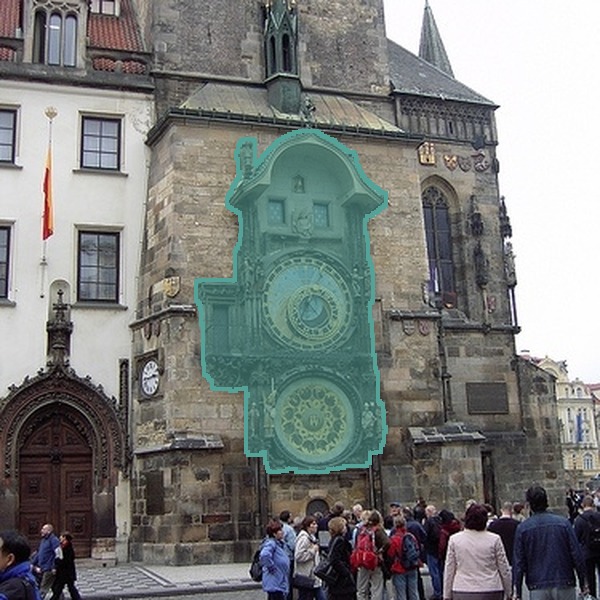} \\[\teasergap]
\teasercell{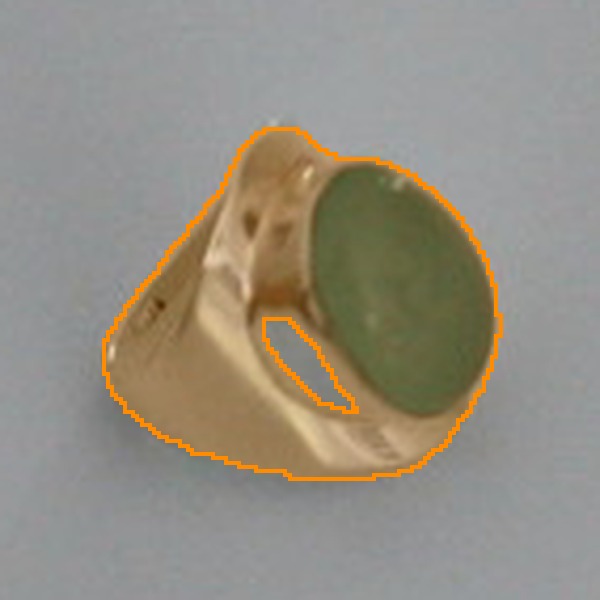} & \teasercell{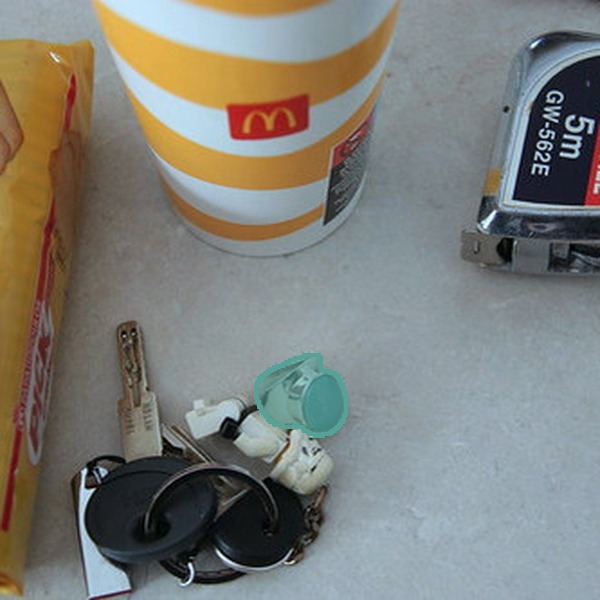} & \teasercell{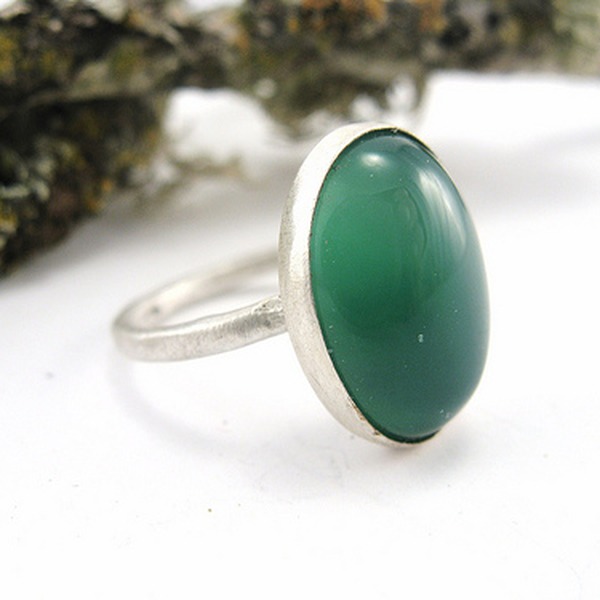} \\} \\[1pt]
\teasergroup{applepurple}{%
\teasertext{an ornate medieval astronomical clock with two gold circular dials} & \teasercell{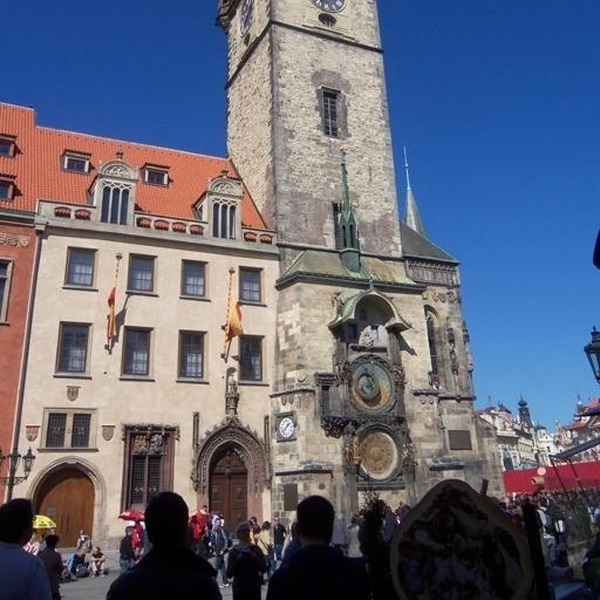} & \teasercell{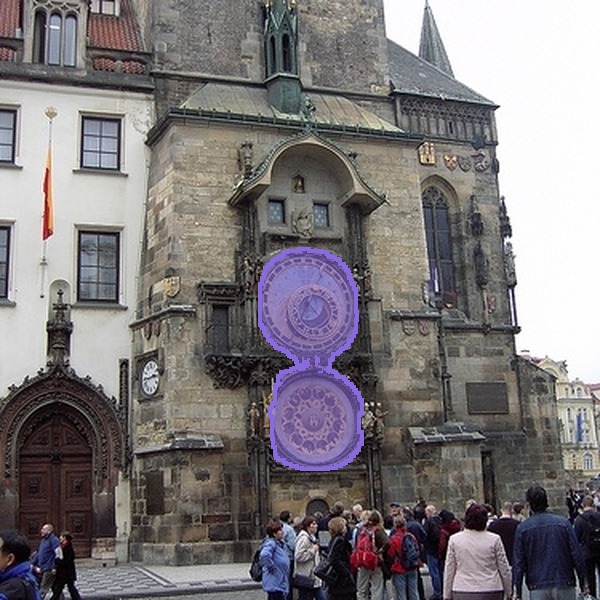} \\[\teasergap]
\teasertext{a silver ring with a large oval turquoise stone} & \teasercell{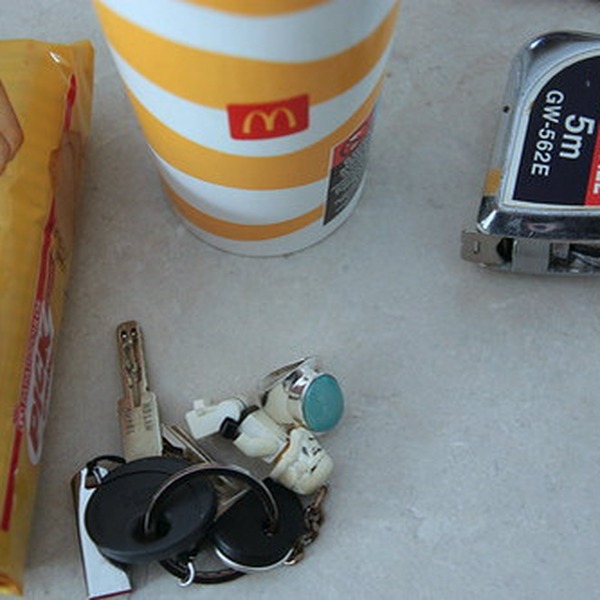} & \teasercell{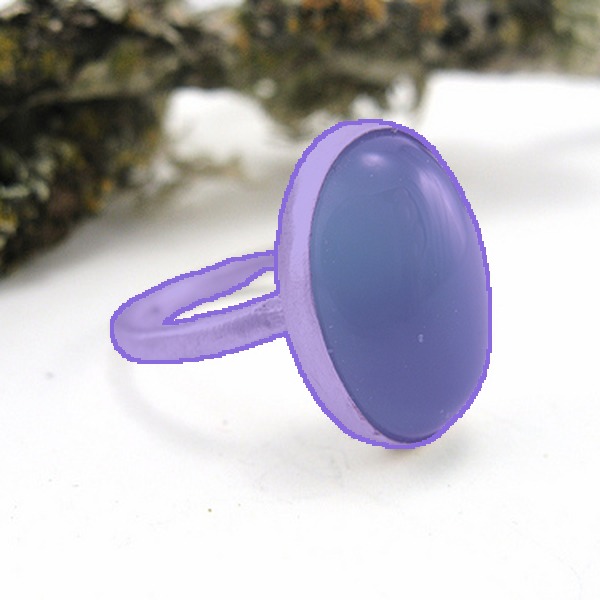} \\}%

\caption{\textbf{\textcolor{appleteal}{\ours} \vs \textcolor{applepurple}{text-prompted SAM3}.} \textcolor{appleteal}{\ours} effectively personalizes SAM3 to the reference object (row 1 \& 2). 
\textcolor{applepurple}{SAM3 prompted with a detailed GPT-6.1 caption} for the reference object fails to capture the identity properly and additionally segments its look-alikes (row 3 \& 4).
\vspace{-12pt}}
\label{fig:teaser}
\end{figure}

Segmentation, like recognition, operates at different levels of the natural object hierarchy, \ie semantic (\eg segment all clocks), fine-grained (\eg all astronomical clocks), and, at the most specific level, object identity (\eg only Prague's astronomical clock).
We focus on the latter, \ie single-shot \emph{personalized segmentation}, where given a reference image with an object mask, the goal is to segment all objects in a new image that share the masked object's identity.
In real-world applications, such as segmenting a personal item across a photo collection, look-alikes are common and must not be segmented, while the object is absent from most images, where the output should be empty.
Unlike existing benchmarks, which contain the object in every test image, we make such \emph{hard negatives} central to our evaluation.

SAM~\cite{kirillov2023segment,ravi2024sam2,carion2025sam3segmentconcepts}, the dominant family of segmentation foundation models, does not natively support personalized segmentation.
The text prompts of SAM3~\cite{carion2025sam3segmentconcepts} are matched against test images at the semantic level, and language cannot describe\footnote{``\emph{Individuum est ineffabile}''---the individual cannot be put into words
(Goethe, letter to Lavater, 1780).} what sets an object apart from its look-alikes (\autoref{fig:teaser}).
Its exemplar prompts are boxes drawn on the test image itself and are likewise trained to capture semantics, not identity.
The point prompts of SAM~\cite{kirillov2023segment} and SAM2~\cite{ravi2024sam2} are exploited by two-step approaches~\cite{zhang2024persam, samuel2024whereswaldo}, which match reference and test features, and then prompt SAM with the matched locations, even when the object is absent; errors of the first step propagate to the second.
Another approach is to repurpose SAM via pre-training on labeled object identities, \eg FoundYou~\cite{trivigno2026foundyou} relies on the SAM2 tracker, which performs cross-image matching, with the reference placed in its memory.
Such pre-training requires image pairs annotated as showing an identical object or not, on datasets much smaller than SAM's, and transfers poorly to distant domains.
Instead, we follow a path that capitalizes on the generalization abilities of SAM3 and leaves them intact, while enabling personalized segmentation without pre-training on labeled object identities.

Our key observation is that the prompt space of SAM3, although trained with semantic-level supervision, is expressive enough to encode object identity. What is missing is the supervision to find such an encoding.
We introduce \ours, which inverts a reference object into a latent prompt of SAM3 via optimization to turn it into a  personalized segmenter (\autoref{fig:teaser}). It obtains supervision from augmented views of the reference image.
We find that this is not enough to handle test images with look-alikes, and obtain additional supervision by mining negative images from a large pool of unlabeled images via retrieval.
The choice of negatives acts as a granularity knob. Negatives that resemble the object, \ie objects of the same category but of different identity, yield a personalized segmenter, which is the main focus of this work, while negatives of similar but not the same semantic category yield a SoA one-shot in-context semantic segmentation model (\autoref{tab:incontext}).

\ours replaces the text prompt embeddings with multiple learnable ones and optimizes them, keeping SAM3 frozen.
Optimization runs once per reference object, after which each test image needs a single forward pass.
Multiple embeddings capture the details that set the object apart from its look-alikes, and are to some extent interpretable (\autoref{fig:token_drop}, \autoref{fig:token_locality}); although the objective does not explicitly  encourage it, many of them are specialized to a particular part of the object, and each is specialized either to increase the score of the object or decrease the one of its look-alikes.
Learning in this space also brings an emergent property. The learned prompt can be combined at inference with unseen text that modifies an attribute of the object (\autoref{fig:compositionality}), \eg a prompt learned on a pink mug, combined with ``blue'', segments only the blue version of that mug, and rejects both the pink original and other blue mugs.

Our contributions are as follows:
\begin{itemize}
\item We show that the semantic-level prompt space of SAM3 can encode object identity, and propose \ours, which inverts a single reference into it using hard negatives retrieved from unlabeled images.
\item We compile the largest personalized segmentation benchmark to date, in terms of datasets and methods, with a strong emphasis on evaluation with hard negative images; \ours achieves state-of-the-art results.
\item \ours reaches beyond object identity: negatives define the granularity, and semantic-level ones make \ours a SoA in-context semantic segmentation model. The inverted prompt composes with language to modify object attributes at inference.
\end{itemize}

\section{Related Work}
\label{sec:related}

\begin{figure*}[t]
\vspace{-5pt}
    \centering
\input{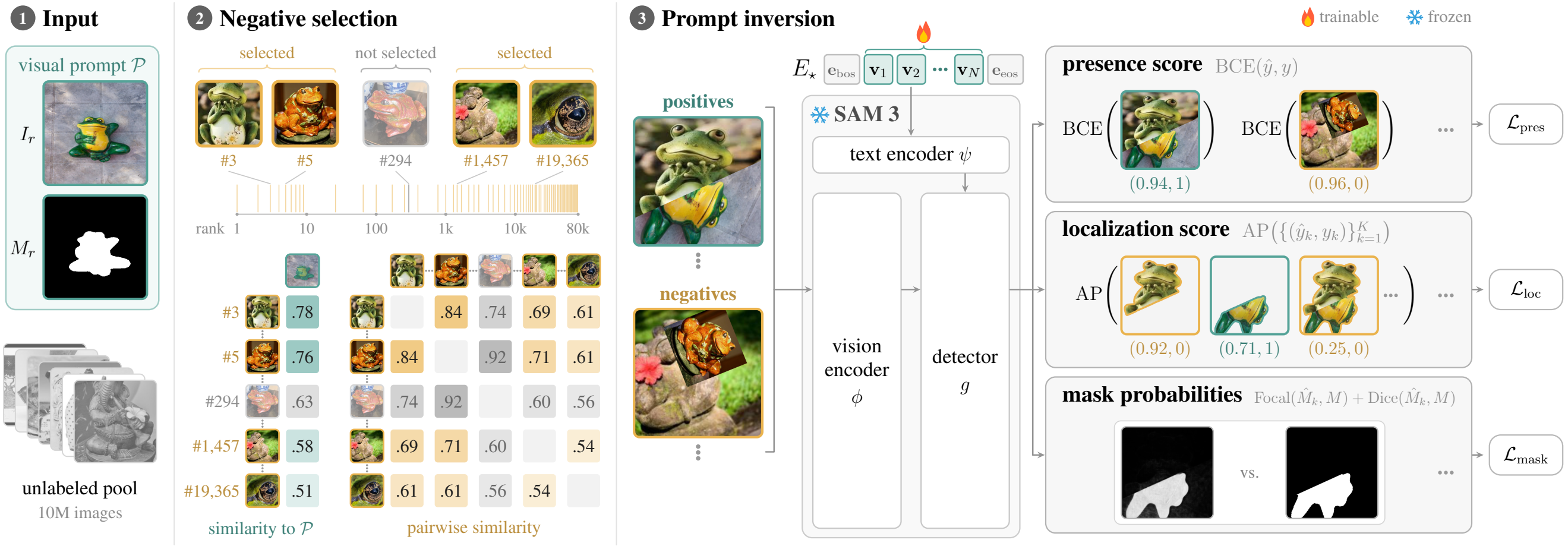}
\vspace{-20pt}
\caption{\textbf{Overview of \ours.}
\ours inverts the visual prompt $\mathcal{P}$, a reference image with the particular object annotated by a mask, into a prompt with which the frozen SAM3 segments that object. Hard and diverse negatives are selected from a pool of unlabeled images: images similar to the reference object, skipping those that look like images already selected. Transformations of the reference image and the selected negatives form the positive and negative training images.
Prompt inversion optimizes only the prompt embeddings $\mathbf{v}_1, \dots, \mathbf{v}_N$ with the presence, localization and mask losses. Unlike in SAM3 training, localization optimizes the average precision of the masks of the positive image. At inference, the learned prompt embeddings $E_\star$ are used to segment the object in a single forward pass per test image.}
\vspace{-5pt}
\label{fig:method}
\end{figure*}

\paragraph{Segmentation} has moved from fixed categories to open concepts, but barely to object identities.
\emph{Semantic} segmentation labels every pixel with a category~\cite{long2015fully,chen2018deeplab}, \emph{instance} segmentation separates the objects of a category~\cite{he2017mask},
and \emph{panoptic} segmentation unifies the two~\cite{kirillov2019panoptic,kirillov2019panopticfpn}.
SAM 1 \& 2~\cite{kirillov2023segment,ravi2024sam2} operate in a class-agnostic way, and  segment object instances related to a 2D point or bounding box.
SAM3~\cite{carion2025sam3segmentconcepts} segments every instance of a concept, named by a phrase or shown by a box exemplar on the image itself.

\paragraph{In-context segmentation}
aims to segment regions of a semantic class from a single reference example~\cite{wang2023seggpt,meng2024segic,liu2024matcher,zhang2024gfsam,cuttano2026insid3}.
Some methods like SegIC~\cite{meng2024segic} are trained on large annotated datasets specialized for this task.
On the other hand, INSID3~\cite{cuttano2026insid3} and FoRIS~\cite{hu2026foris} perform the task in a training-free way by matching DINOv3 features.
Recent approaches build on frozen SAM models~\cite{zhang2024gfsam,tsai2026fsssam3,zhou2026m2c}, two of them specifically on SAM3.
FSS-SAM3~\cite{tsai2026fsssam3} stitches the reference (often referred to as the support image), and the test image into one canvas
and prompts with a box exemplar, to segment every occurrence of the reference class in the stitched image.
M2C~\cite{zhou2026m2c} optimizes prompt embeddings of the class name using only the reference image, without negative images.
In contrast, \ours includes hard negative training images, does not restrict the number of prompt embeddings, and handles both in-context and personalized segmentation with a unified recipe.

\paragraph{Personalized segmentation. }
PerSAM~\cite{zhang2024persam} first localizes the reference object in the test image by feature matching, and then prompts SAM with the matched locations.
This approach is never evaluated on negative images and is designed to segment the object even when it is absent.
FoundYou~\cite{trivigno2026foundyou} adds the reference image in the memory of the SAM2 tracker and trains adapters on a large annotated dataset, segmenting the object and additionally scoring the image for retrieval.
The object identity annotations in the training data equip it with good ability to discriminate between identities, but we observe in our experiments that it does not generalize well to distant domains.
In our experiments, we compare with FoundYou trained on SAM2 and SAM3 of same model size as \ours. 
CNOS~\cite{nguyen2023cnos} is designed to segment identical object instances given multiple reference images by matching object agnostic SAM mask proposals with DINOv2 descriptors~\cite{oquab2024dinov2}.
In contrast to the two step approaches, \ours is end-to-end, and in contrast to FoundYou, it preserves the generalization of the original model by per reference object adaptation, without pre-training on labeled object identities.

\paragraph{Text prompt tuning} is common on different tasks~\cite{lester2021prompttuning,zhou2022coop,gal2023textualinversion}.
The majority of methods uses a single embedding per subject~\cite{gal2023textualinversion,kumari2023customdiffusion,alaluf2024myvlm}, while only Nguyen \etal~\cite{nguyen2024yollava} uses several for  complex reasoning tasks and subjects.

\section{Personalized Segmentation with \ours}
\label{sec:method}

\subsection{Task Formulation}
\label{sec:task}
Given a reference image and a mask of an object in it, the task is to segment all objects of the same identity in a test image, and predict no mask when the object is absent.
The object is specified by the \emph{visual prompt} $\mathcal{P} = (I_r, M_r)$,
a reference image $I_r \in \mathbb{R}^{H_r \times W_r \times 3}$ with a binary mask $M_r \in \{0,1\}^{H_r \times W_r}$ of the object.\footnote{The few-shot case, with several image--mask pairs in $\mathcal{P}$, is a straightforward extension evaluated in the experiments.}

Each image $I \in \mathbb{R}^{H \times W \times 3}$ has a label $y \in \{0,1\}$ indicating whether the object appears in it
and, if so, a ground-truth mask $M \in \{0,1\}^{H \times W}$.\footnote{We assume at most one occurrence per image. Our method generalizes to more than one.}
Given $I$ and $\mathcal{P}$, a predictor $f$ returns $K$ masks $M_k \in \{0,1\}^{H \times W}$ with confidences $s_k \in [0,1]$,
\begin{equation}
  \{(M_k, s_k)\}_{k=1}^{K} = f(I, \mathcal{P}).
  \label{eq:task}
\end{equation}
If $y = 1$, the mask that best covers the object should receive the highest confidence; if $y = 0$, all confidences should be low.
Unlike standard practice~\cite{zhang2024persam, samuel2024whereswaldo, trivigno2026foundyou}, which evaluates only on images with $y = 1$, we also evaluate on images with $y = 0$.
This extends the task commonly referred to as personalized segmentation~\cite{zhang2024persam}.

\subsection{Preliminaries}
\label{sec:preliminaries}

We build on SAM3~\cite{carion2025sam3segmentconcepts}, which segments every occurrence of a concept in an image
given a text prompt describing it.
It consists of a vision encoder $\phi$, a text encoder $\psi$ and a detector $g$, all kept frozen, so we omit their parameters from the notation.
The text prompt enters the model as a sequence of $L$ \emph{prompt embeddings}
$E = [\mathbf{e}_1, \dots, \mathbf{e}_L]$, $\mathbf{e}_l \in \mathbb{R}^{d_e}$, in the input space of the text encoder.
The vision encoder maps the image $I$ to image tokens $\phi(I)$, and the text encoder maps $E$ to prompt tokens $\psi(E)$.
The detector $g$ is DETR-like~\cite{carion2020detr}: a fusion encoder lets the image tokens cross-attend to the prompt tokens,
and a decoder conditioned on the prompt tokens and the fused features predicts $K=200$ mask probabilities\footnote{We omit the corresponding boxes for simplicity, but they are included in the implementation.} $\hat{M}_k \in [0,1]^{H \times W}$
with localization scores $\hat{y}_k \in (0,1)$, together with an image-level presence score $\hat{y} \in (0,1)$,
\begin{equation}
  \bigl(\hat{y}, \{(\hat{M}_k, \hat{y}_k)\}_{k=1}^{K}\bigr) = g(\phi(I), \psi(E)).
  \label{eq:raw}
\end{equation}

SAM3 separates \emph{global recognition}, whether the concept appears in the image, from \emph{localization}, where it appears.
Recognition is handled by the \emph{presence score} $\hat{y}$, which estimates $y$, and localization by the \emph{localization score} $\hat{y}_k$ of each mask;
the final confidence of the $k$-th mask is their product,
\begin{equation}
  s_k = \underbrace{\hat{y}}_{p(\text{present})}
  \cdot \underbrace{\hat{y}_k}_{p(k\text{-th mask is correct} \mid \text{present})},
  \label{eq:sam3_score}
\end{equation}
that is, the probability that the concept is present in the image times the probability that the $k$-th mask covers it, given that it is present. SAM3 enforces this factorization in training: on images without the concept only $\hat{y}$ is supervised,
so $\hat{y}_k$ is optimized only where the concept is present.
At inference, soft masks $\hat{M}_k$ are binarized to $M_k$, which with $s_k$ form the output of \cref{eq:task}.

\begin{figure}[t]
\centering
\setlength{\tabcolsep}{1pt}
\renewcommand{\arraystretch}{0.6}
\newcommand{\tokovcell}[1]{\includegraphics[height=\dimexpr(\linewidth-8pt)*2500/10000\relax]{figs/#1}}
\begin{tabular}{cccc}
\tokovcell{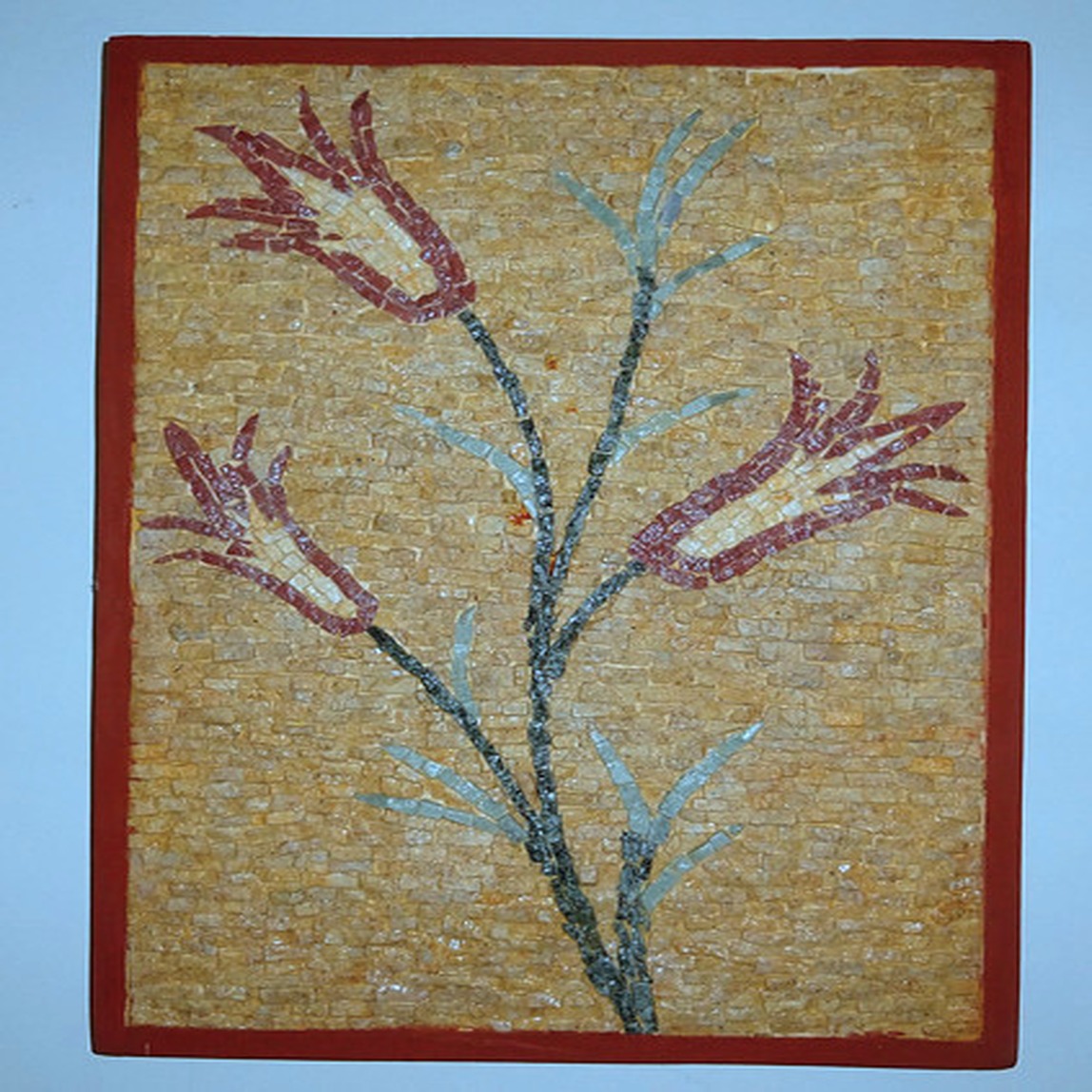} & \tokovcell{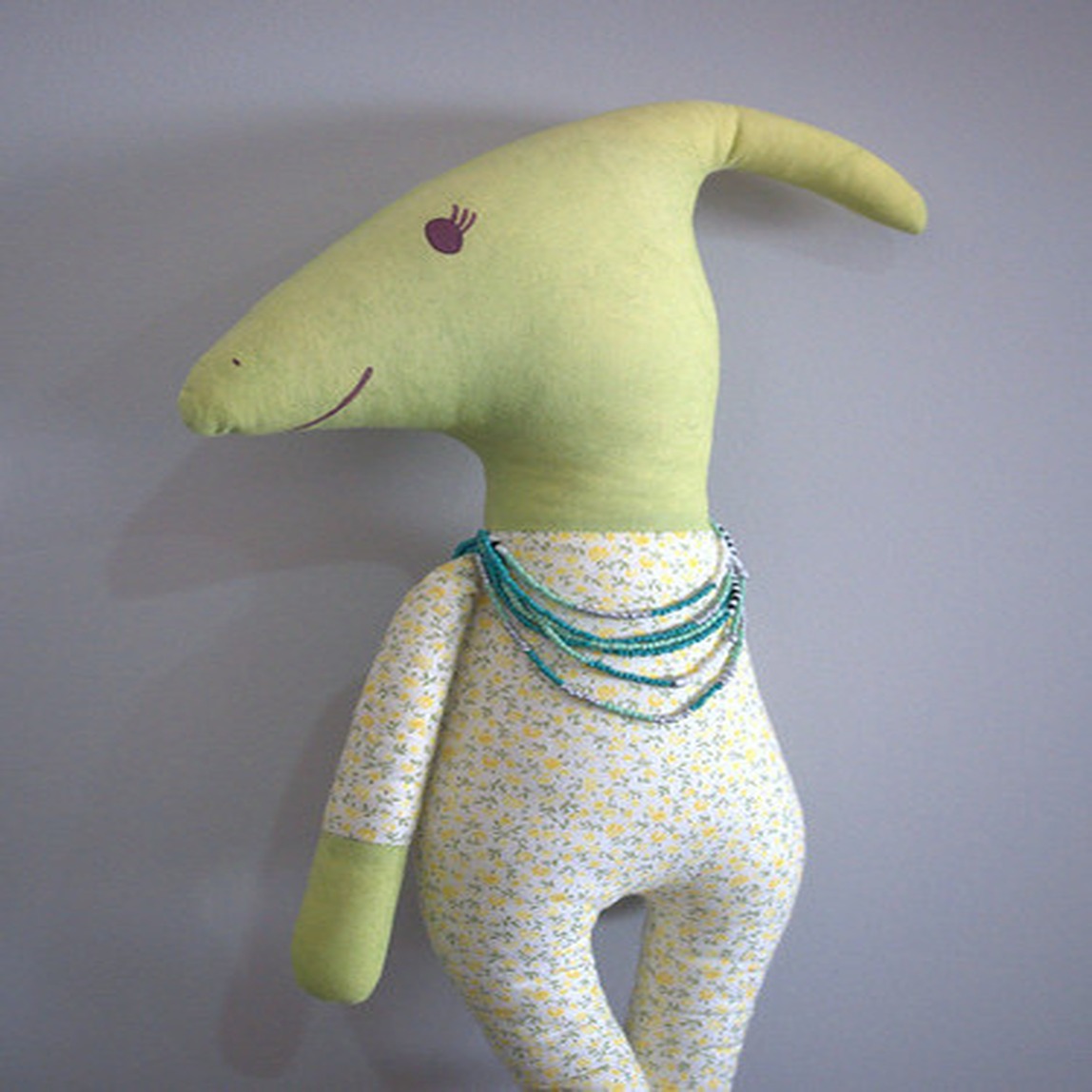} & \tokovcell{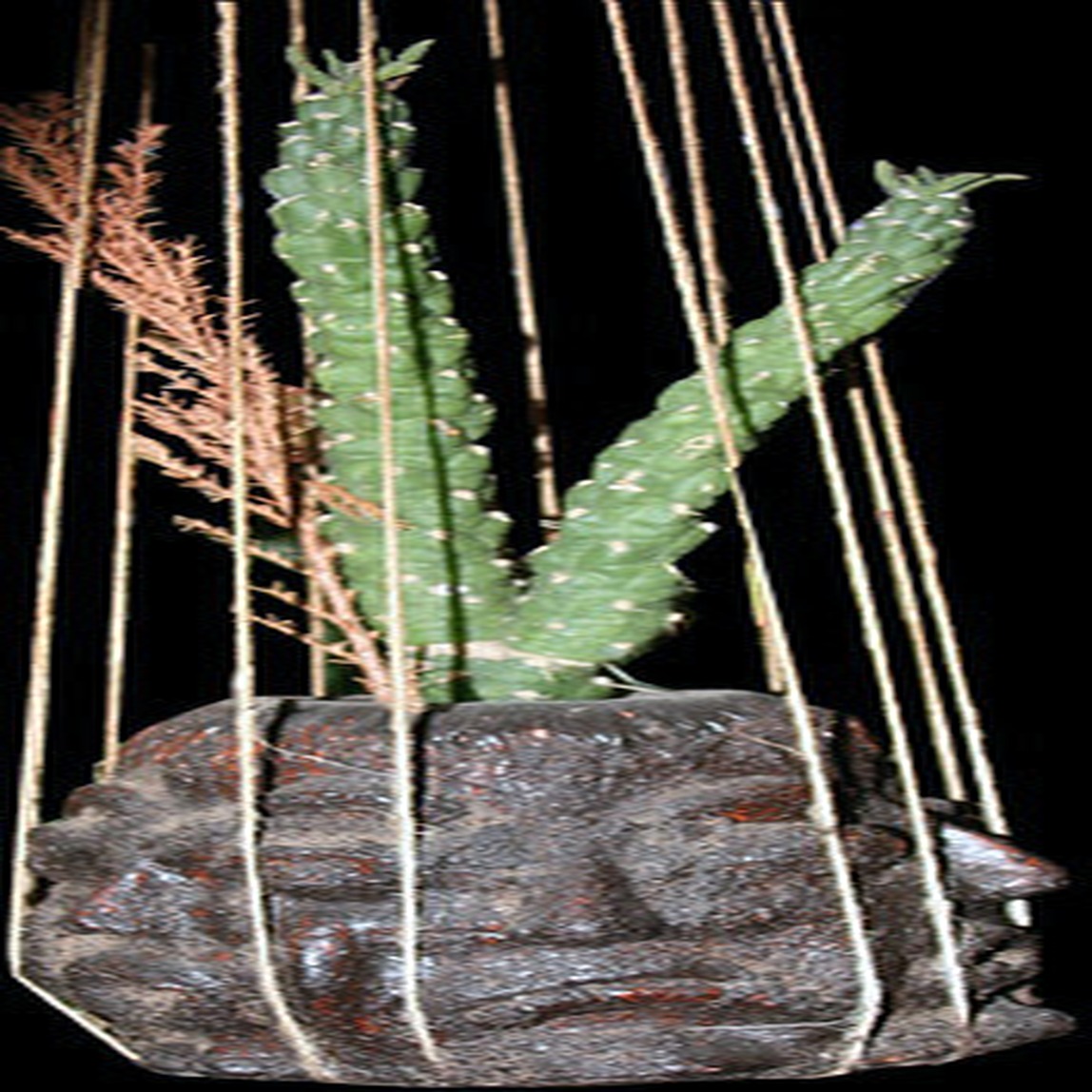} & \tokovcell{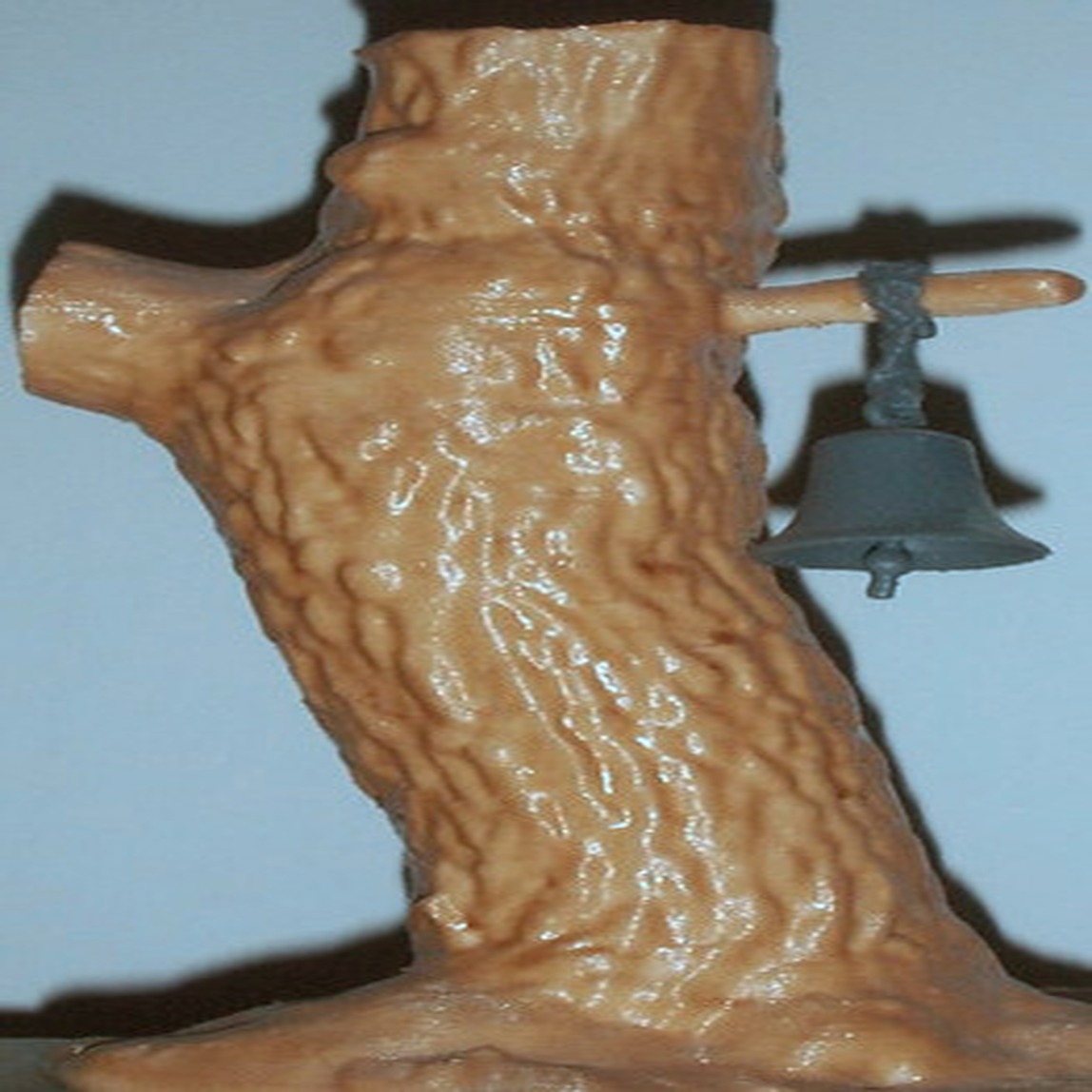} \\
\tokovcell{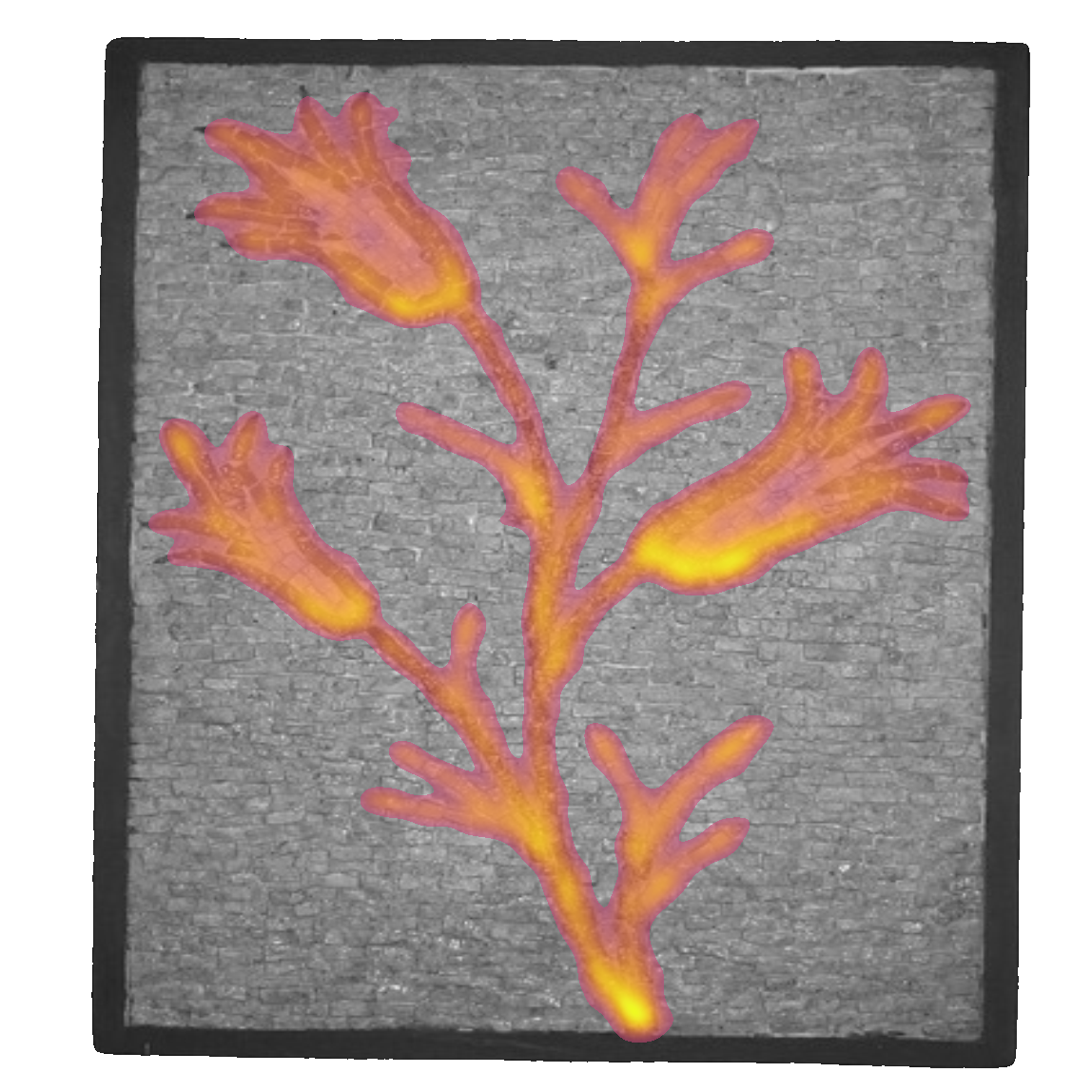} & \tokovcell{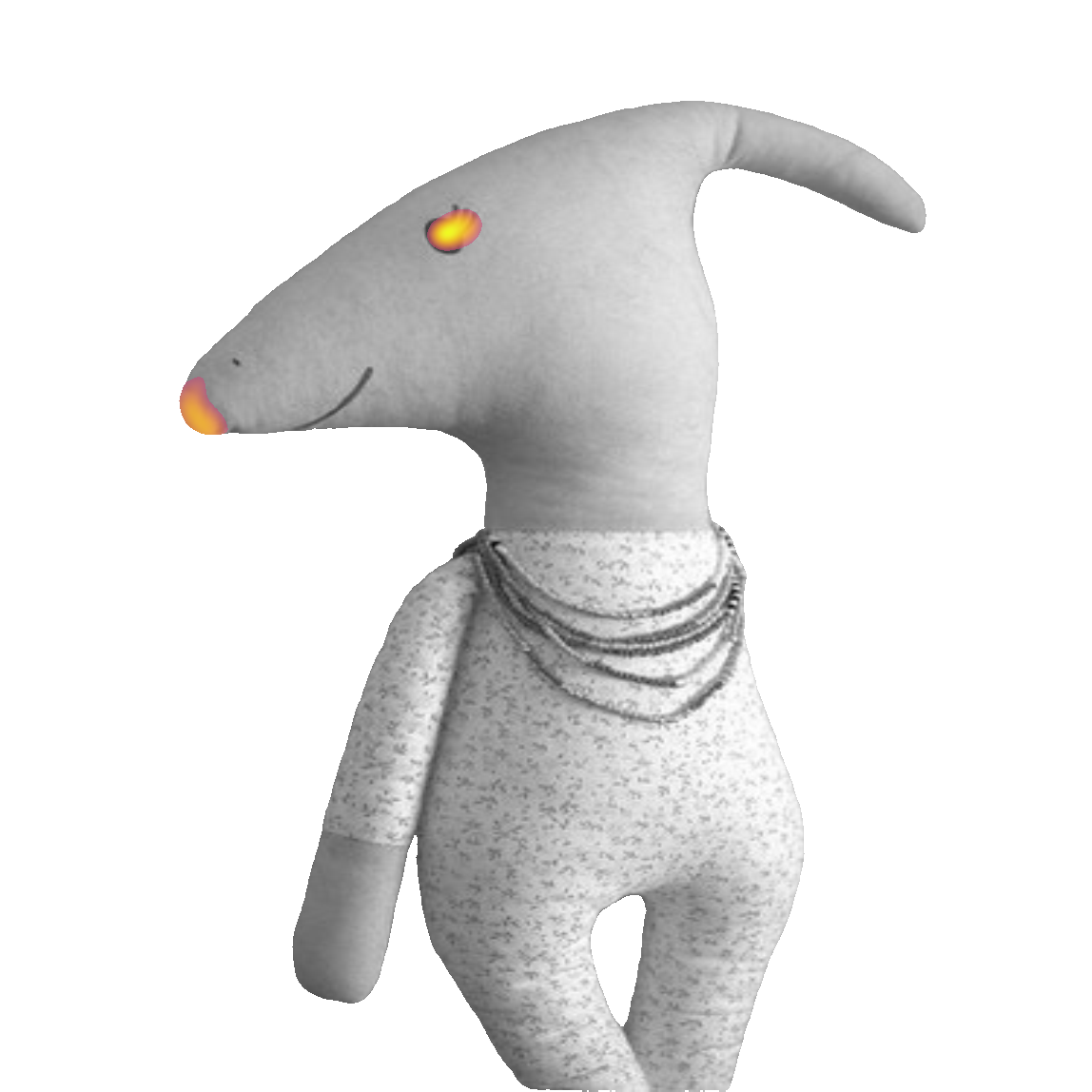} & \tokovcell{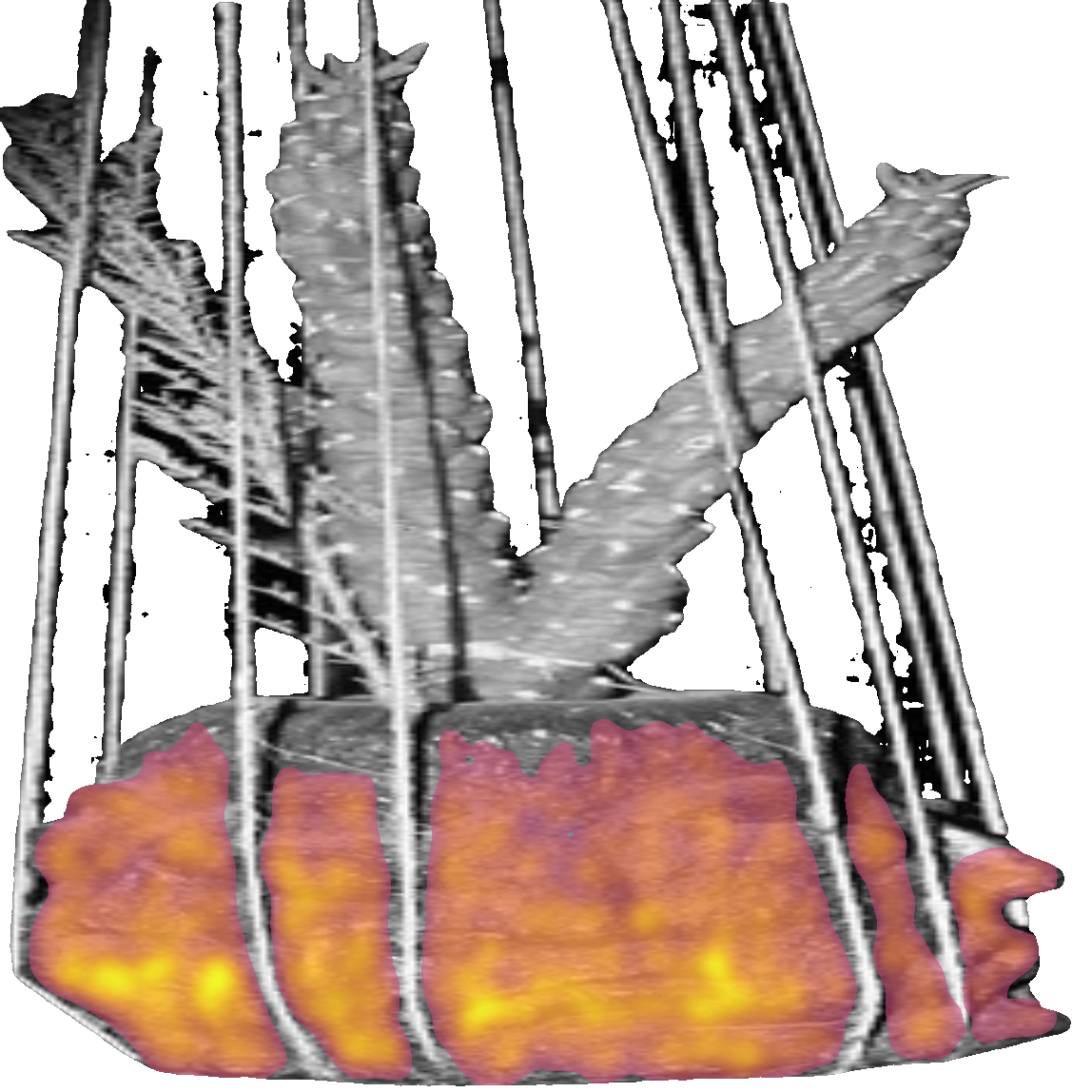} & \tokovcell{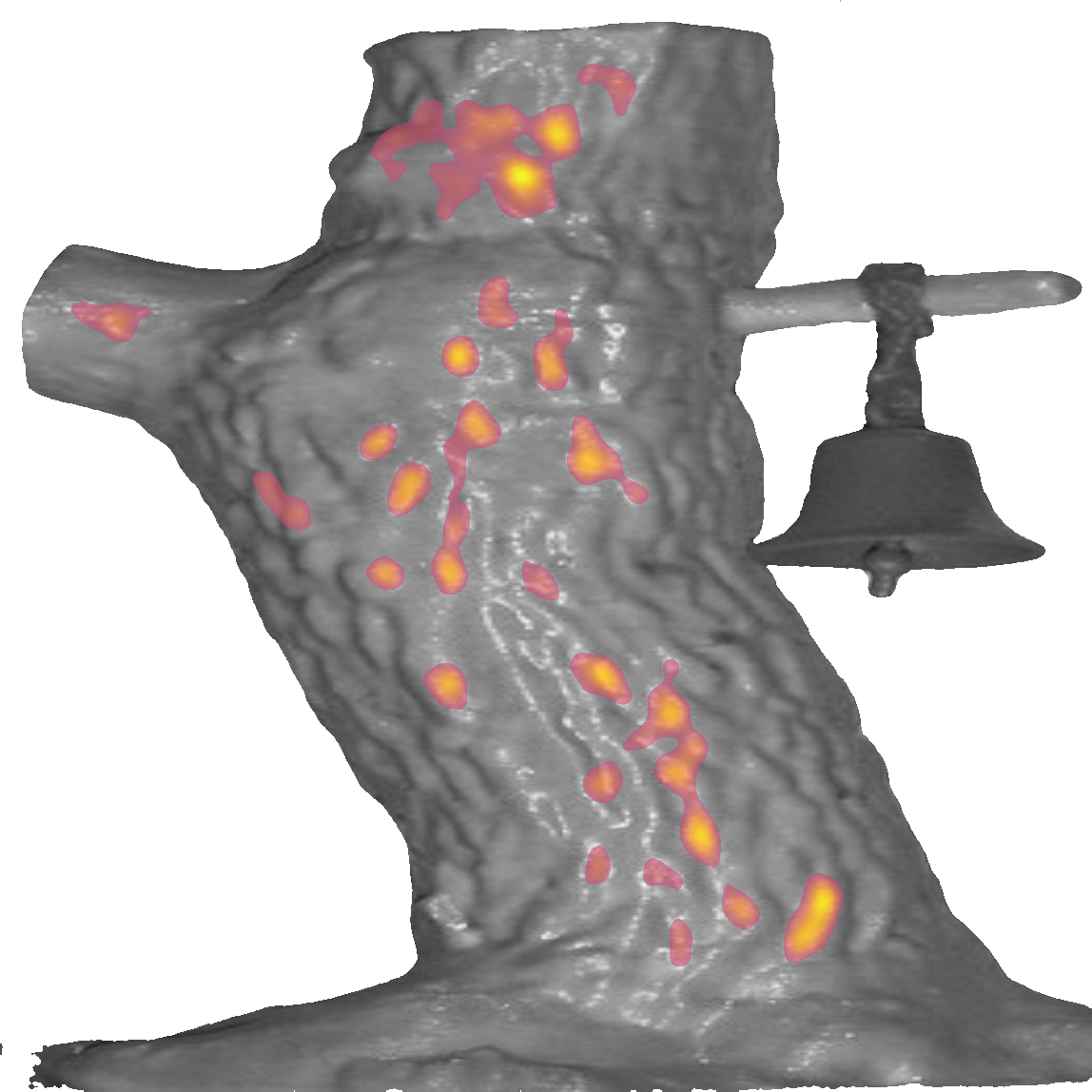} \\
\tokovcell{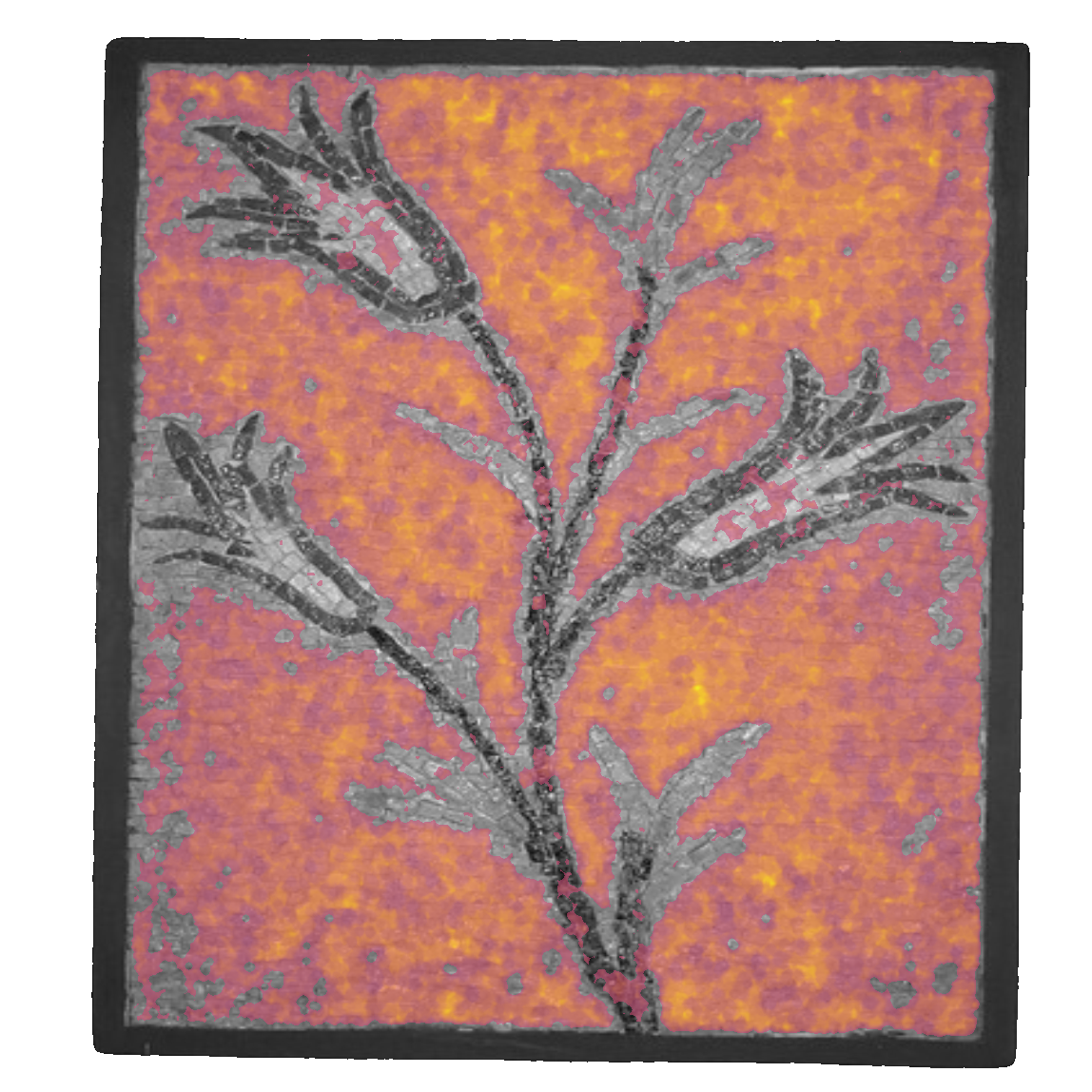} & \tokovcell{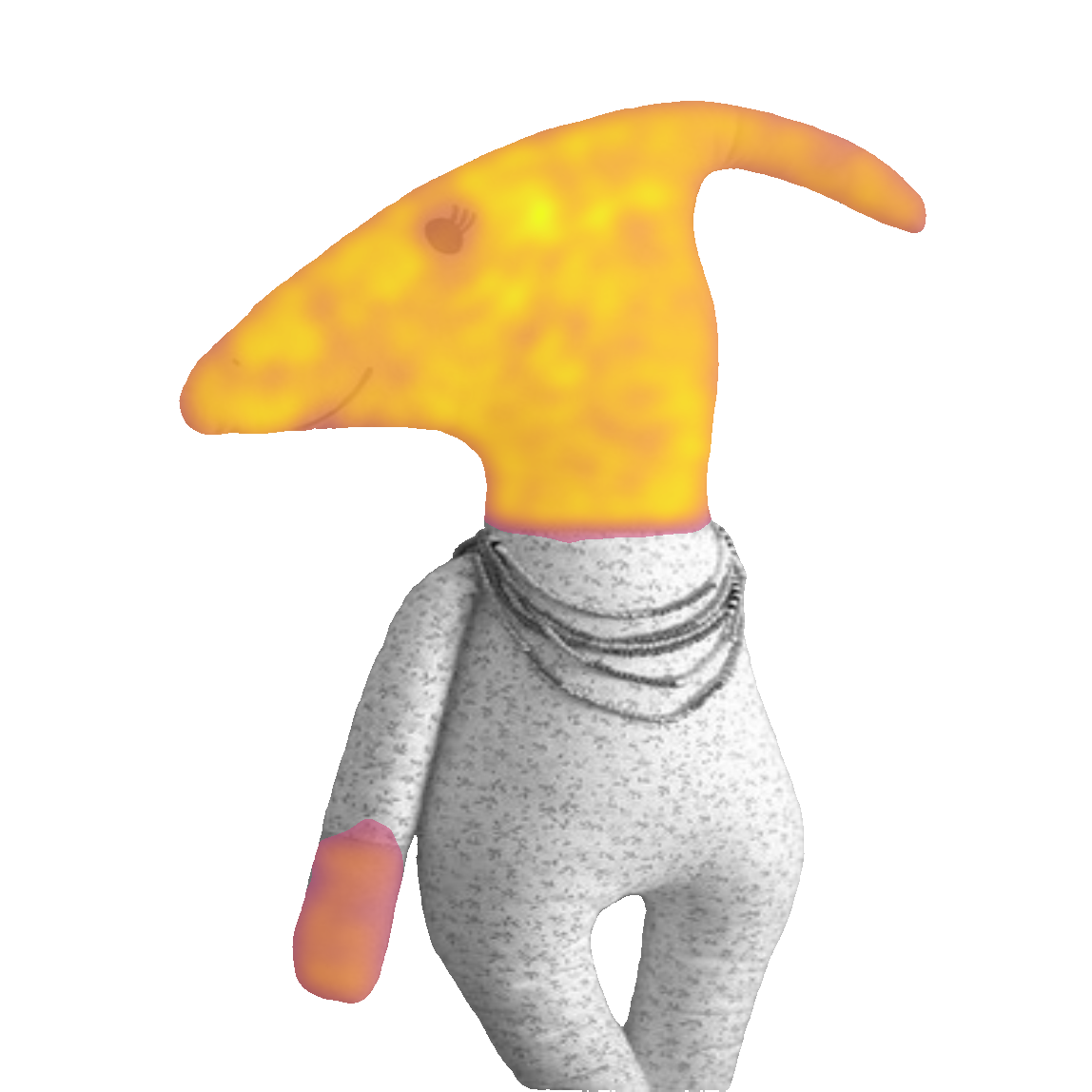} & \tokovcell{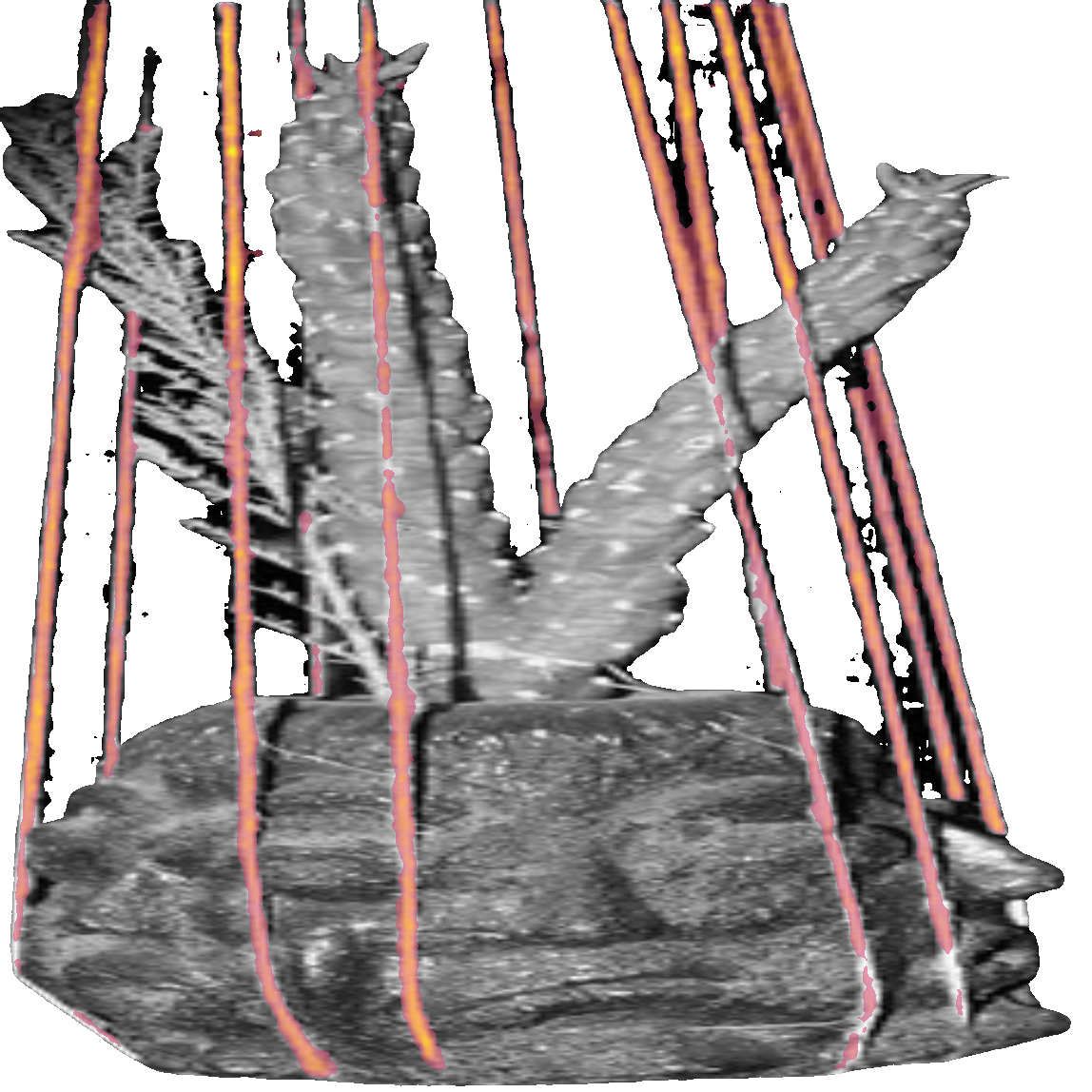} & \tokovcell{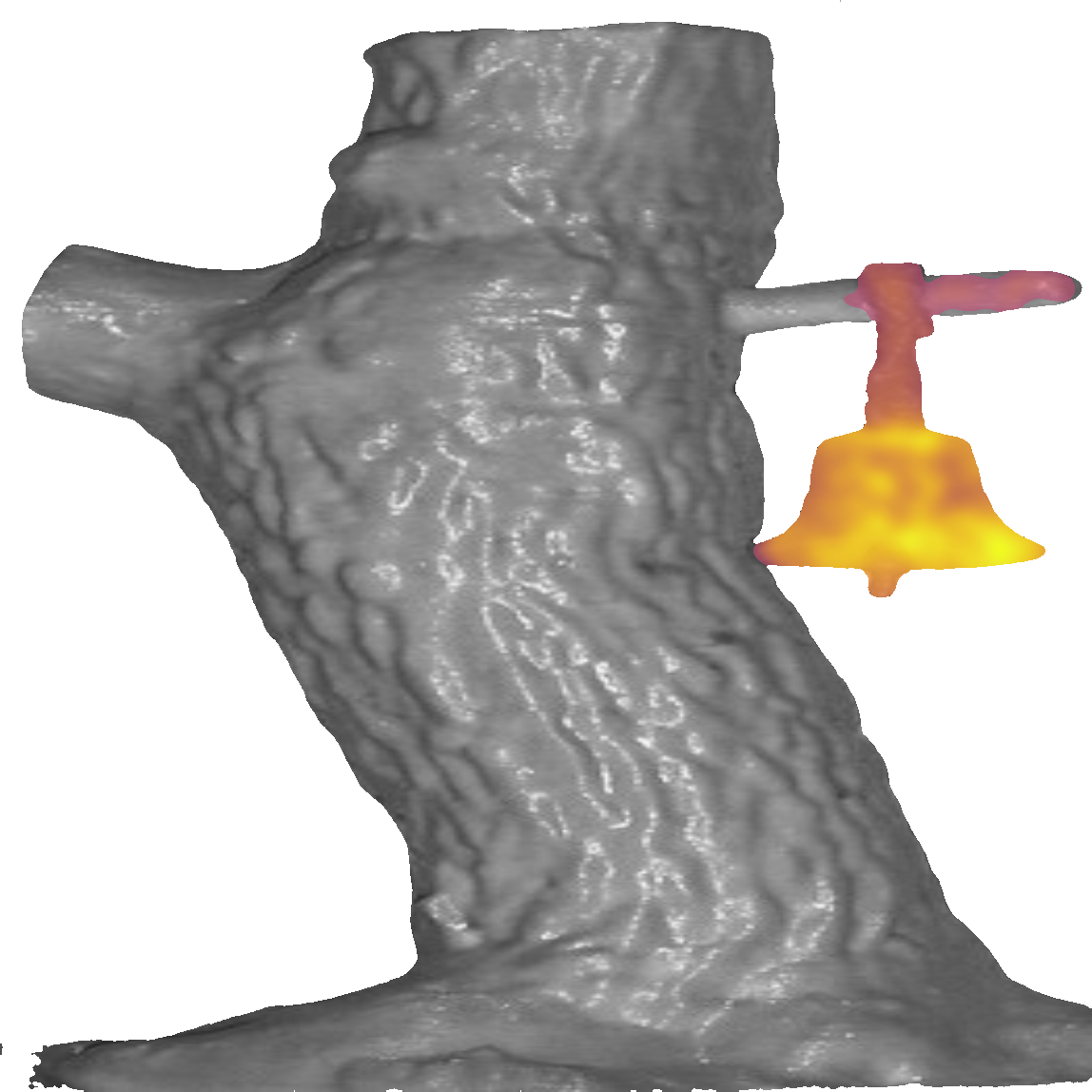} \\
\tokovcell{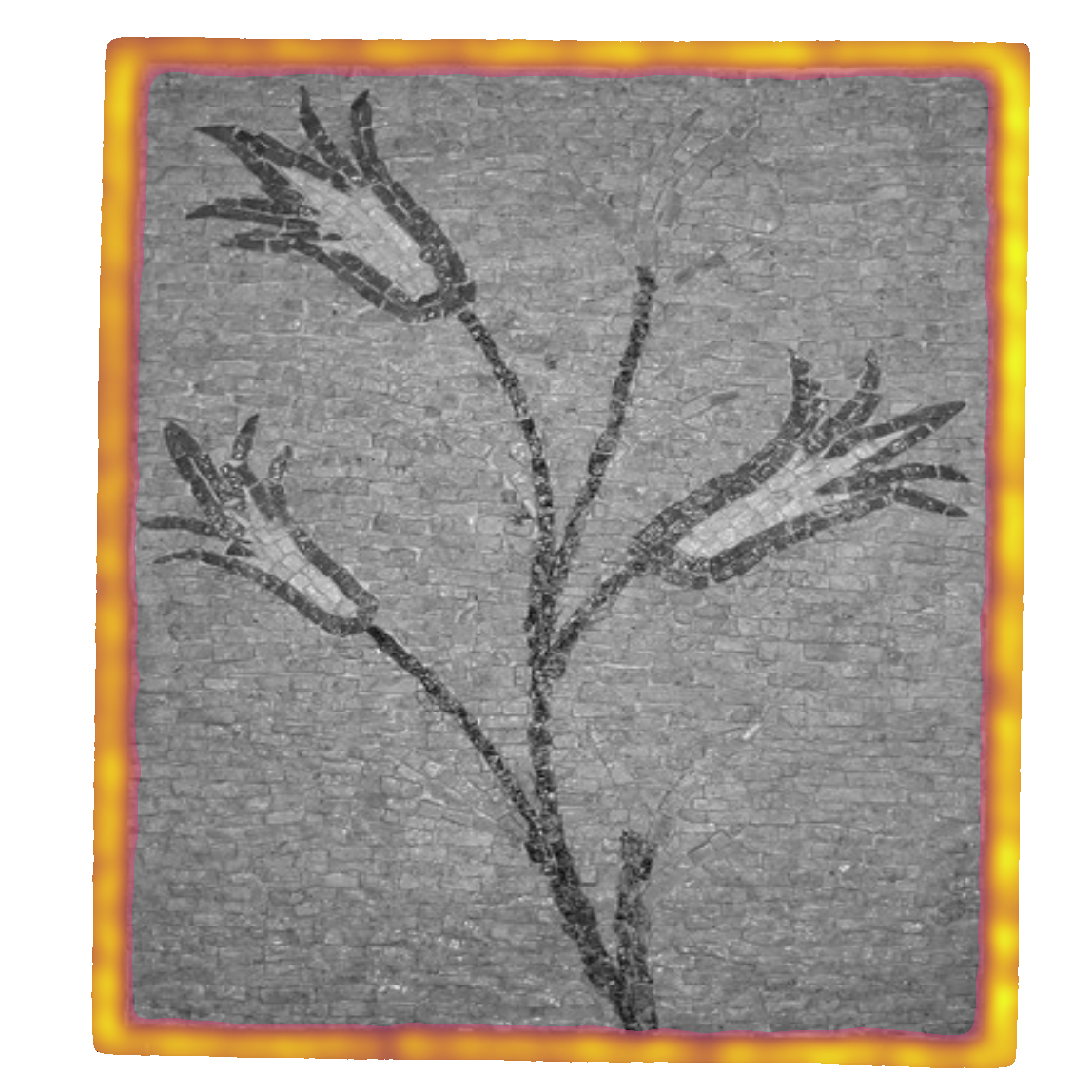} & \tokovcell{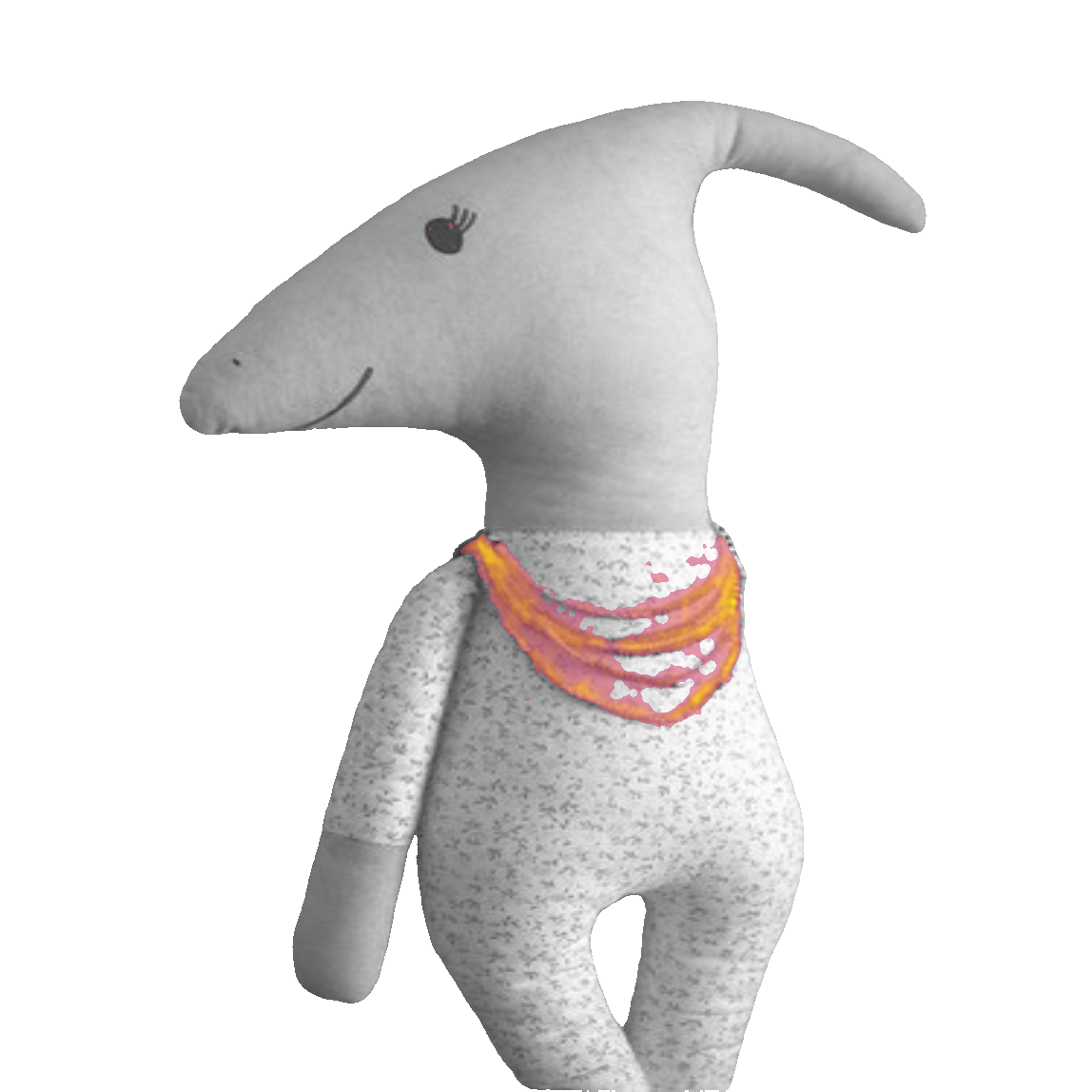} & \tokovcell{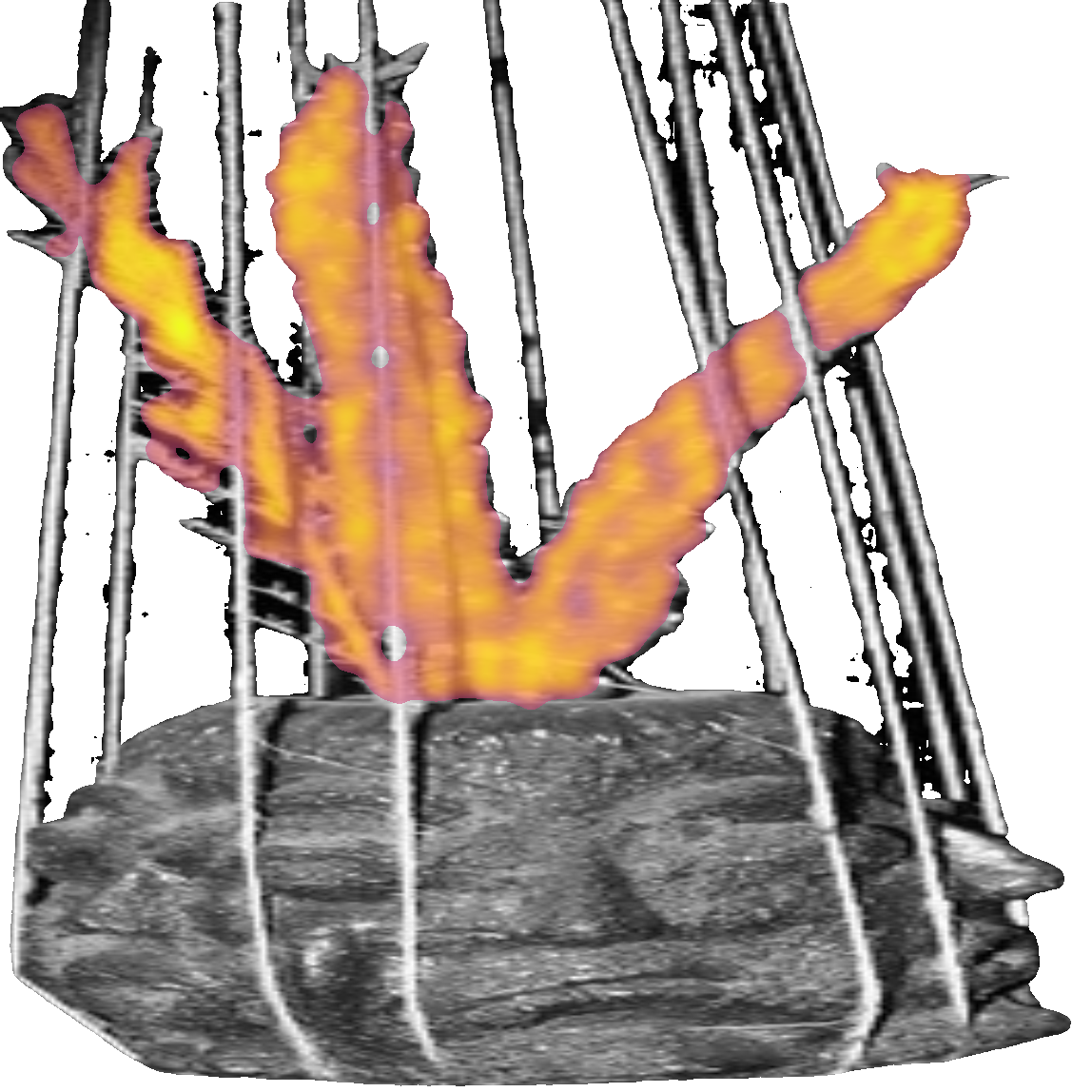} & \tokovcell{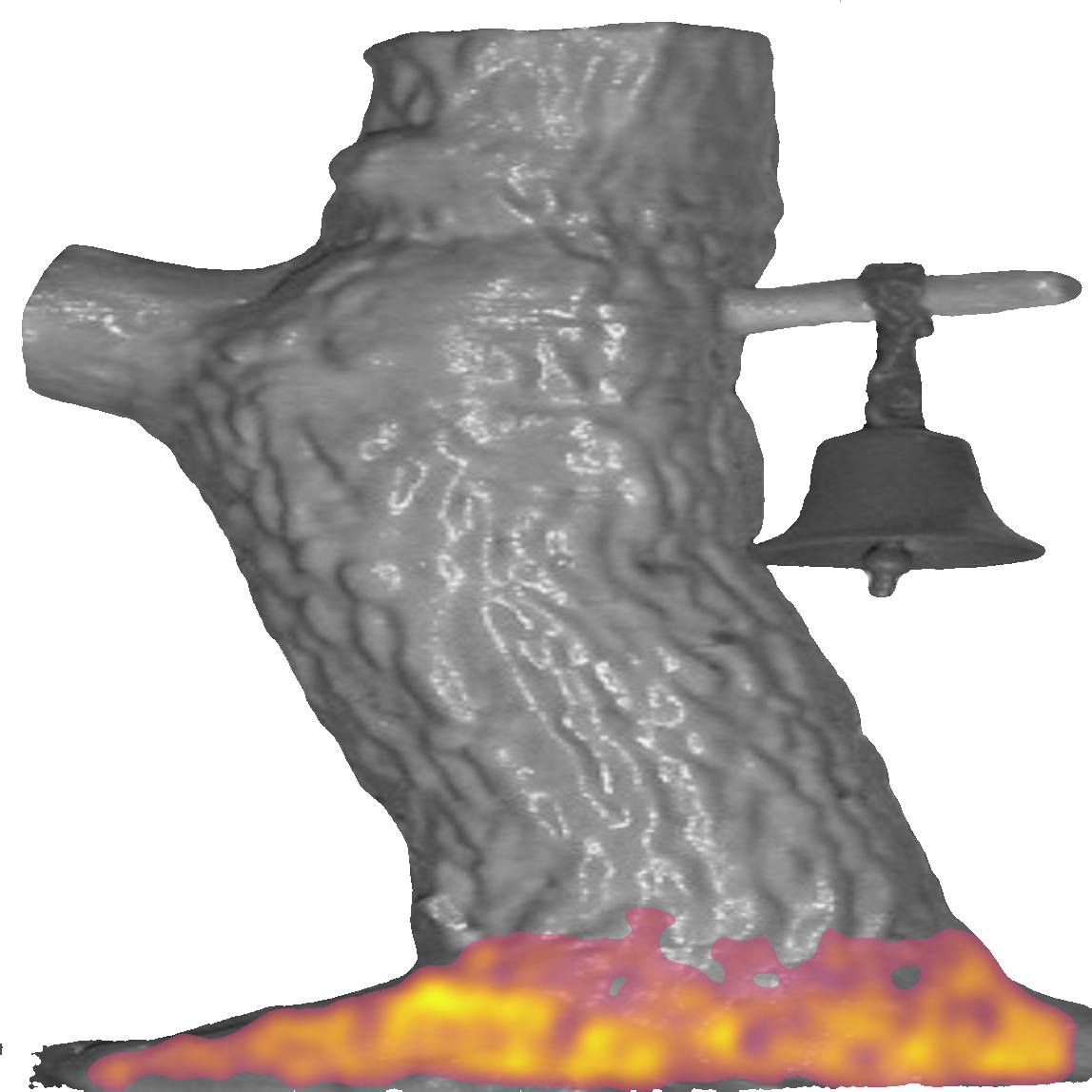} \\
\end{tabular}%
\pgfdeclarehorizontalshading{tokplasma}{100bp}{rgb(0bp)=(0.798,0.280,0.470); rgb(25bp)=(0.798,0.280,0.470); rgb(31.25bp)=(0.853,0.352,0.414); rgb(37.5bp)=(0.902,0.425,0.360); rgb(43.75bp)=(0.943,0.503,0.306); rgb(50bp)=(0.973,0.586,0.252); rgb(56.25bp)=(0.991,0.675,0.198); rgb(62.5bp)=(0.993,0.772,0.155); rgb(68.75bp)=(0.974,0.875,0.144); rgb(75bp)=(0.940,0.975,0.131); rgb(100bp)=(0.940,0.975,0.131)}
\par\vspace{3pt}
\newlength{\tokcbl}\settowidth{\tokcbl}{\scriptsize 0}
\newlength{\tokcbr}\settowidth{\tokcbr}{\scriptsize max per column}
\begin{tikzpicture}
\node[anchor=west,font=\scriptsize,inner sep=0pt] at (0,2pt) {0};
\node[anchor=east,font=\scriptsize,inner sep=0pt] at (\linewidth-2pt,2pt) {max per column};
\shade[shading=tokplasma] (\tokcbl+2pt,0) rectangle (\linewidth-4pt-\tokcbr,4pt);
\draw[line width=0.3pt] (\tokcbl+2pt,0) rectangle (\linewidth-4pt-\tokcbr,4pt);
\end{tikzpicture}%

\vspace{-4pt}
\caption{\textbf{Locality of prompt embeddings.}
We mask out one prompt embedding, at a time, from the model's attention, and visualize the drop in the values of the top predicted mask $\hat{M}_k$, thresholded at zero. 
Large values indicate that the embedding is important for that image region.
Different prompt embeddings focus on different and complementary regions.}
\vspace{0pt}
\label{fig:token_locality}
\end{figure}
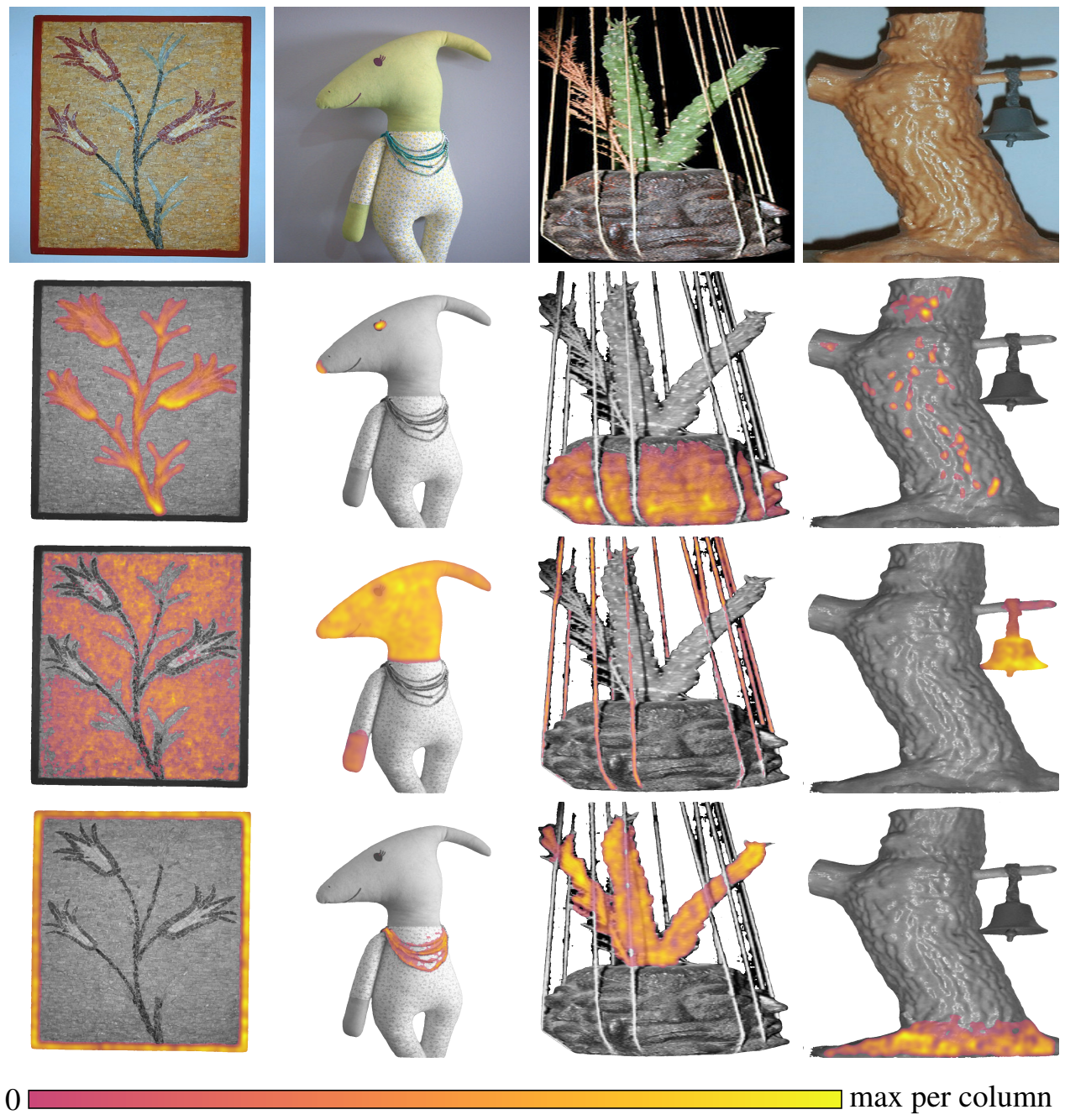

\subsection{Prompt Inversion}
\label{sec:prompt}
An overview of \ours is presented in \autoref{fig:method}.
By analogy to textual inversion~\cite{gal2023textualinversion}, we call our approach \emph{prompt inversion}:
the visual prompt $\mathcal{P}$ is inverted into $N$ learned prompt embeddings $V = [\mathbf{v}_1, \dots, \mathbf{v}_N]$, $\mathbf{v}_n \in \mathbb{R}^{d_e}$,
under which the frozen SAM3 segments the reference object and rejects its look-alikes.
$V$ replaces the prompt embeddings $E = [\mathbf{e}_{\mathrm{bos}}, \mathbf{v}_1, \dots, \mathbf{v}_N,\mathbf{e}_{\mathrm{eos}}]$, at the input of $\psi$,
where $\mathbf{e}_{\mathrm{bos}}$ and $\mathbf{e}_{\mathrm{eos}}$ are the fixed start- and end-of-sentence embeddings.
Each $\mathbf{v}_n$ is randomly initialized and $E$ is optimized to encode the object, as pseudo-words in textual inversion~\cite{gal2023textualinversion}. The prompt embeddings are the only learned parameters of \ours; the rest of SAM3 is never updated, which preserves its pre-trained capabilities.

\begin{figure}[t]
\centering
\input{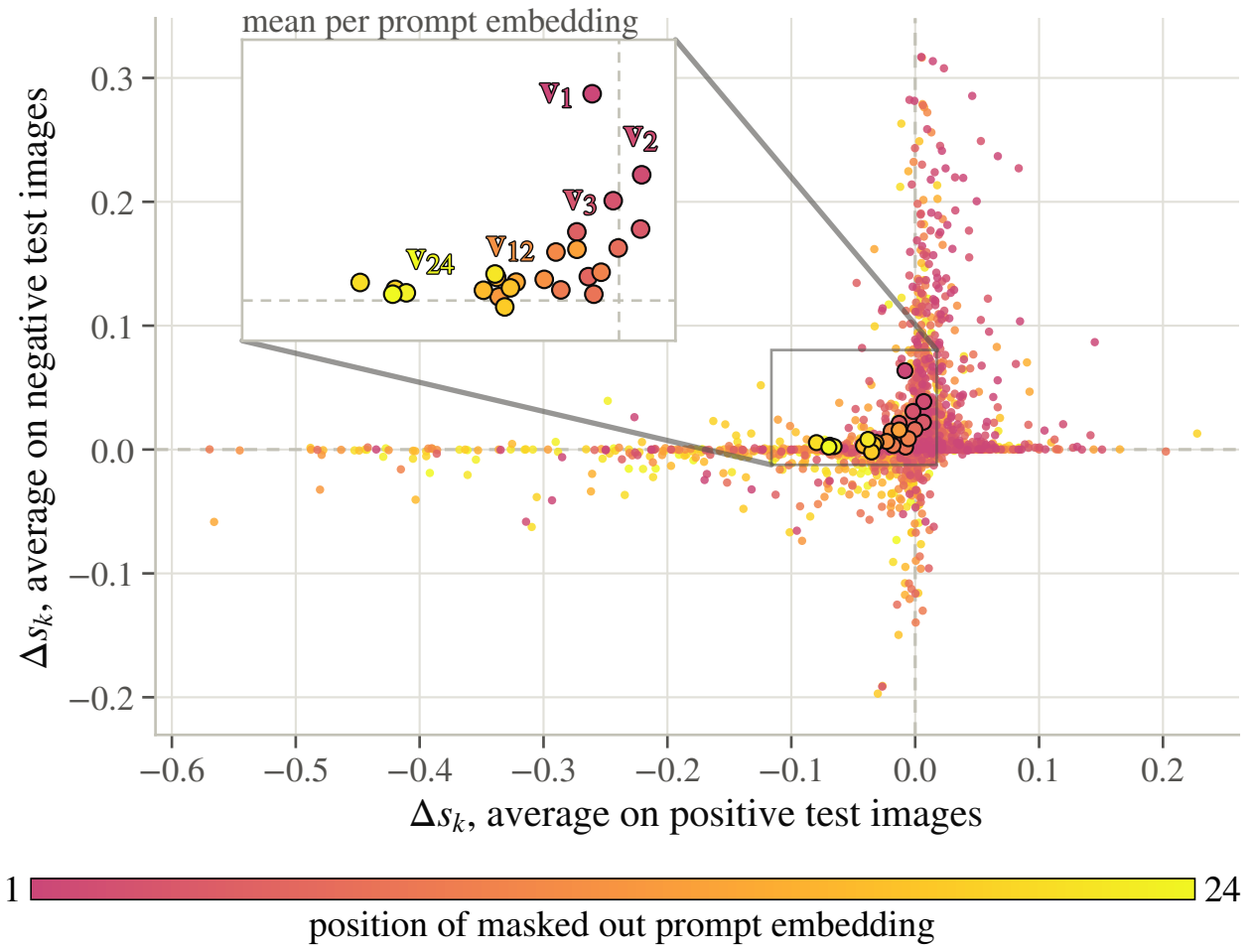}
\vspace{-4pt}
\caption{\textbf{Complementarity of prompt embeddings.}
Difference of $\max_k s_k$ per test image when one prompt embedding, at a time, is masked out from the model's attention, averaged over positive test images (x axis) and over hard negative images (y axis).
Difference is masked out minus original.
\textit{Points:} one per object and masked out embedding.
\textit{Inset:} mean $\mathbf{v}_n$ embedding across objects, $n \in [1, 24]$.
Observe that most points lie near the two axes: on the y-axis lie embeddings that modify the confidence on negatives only and on the x-axis lie the ones that modify on positives only.
\vspace{-10pt}}
\label{fig:token_drop}
\end{figure}

\paragraph{Interpretability of prompt embeddings.} The different prompt embeddings behave like complementary experts and show two emergent properties:
(i) They cover different parts of the object,
\eg separate embeddings account for the plant, the tiled background and the frame of the mosaic in the first column of \autoref{fig:token_locality}.
(ii) Each embedding specializes either in increasing the confidence on the object or in decreasing it on its look-alikes (\autoref{fig:token_drop}). Notably, there is position bias. 
First/last embeddings specialize in negatives/positives.

\begin{figure}[t]
\centering
\setlength{\tabcolsep}{0pt}
\renewcommand{\arraystretch}{0}
\newcommand{\compVR}{\kern2pt\vrule width 0.8pt\kern2pt}
\newcommand{\compVN}{\kern3pt}
\newcommand{\compGap}[1]{\rule[-#1]{0pt}{#1}}
\newlength{\compVcellw}\setlength{\compVcellw}{\dimexpr(\linewidth-4.8pt-9pt)/5\relax}
\newcommand{\compVcell}[1]{\includegraphics[width=\compVcellw]{figs/#1}}
\newsavebox{\compVtitlebox}
\newcommand{\compVtitle}[1]{\sbox{\compVtitlebox}{\tiny ``#1''}%
  \ifdim\wd\compVtitlebox>\compVcellw\resizebox{\compVcellw}{!}{\usebox{\compVtitlebox}}\else\usebox{\compVtitlebox}\fi}
\begin{tabular}{ccccccccc}
\compGap{1pt}\compVcell{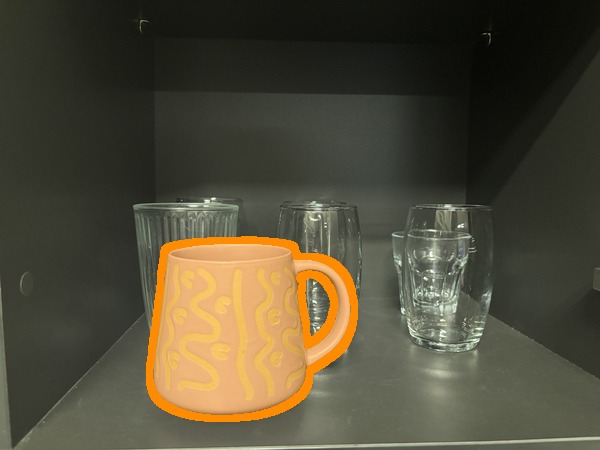} &\compVR& \compVcell{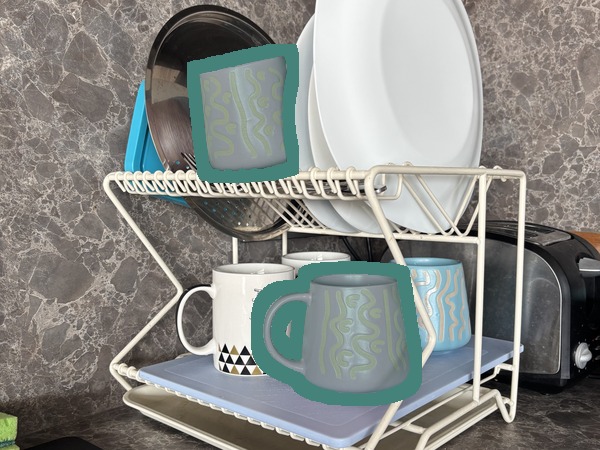} &\compVN& \compVcell{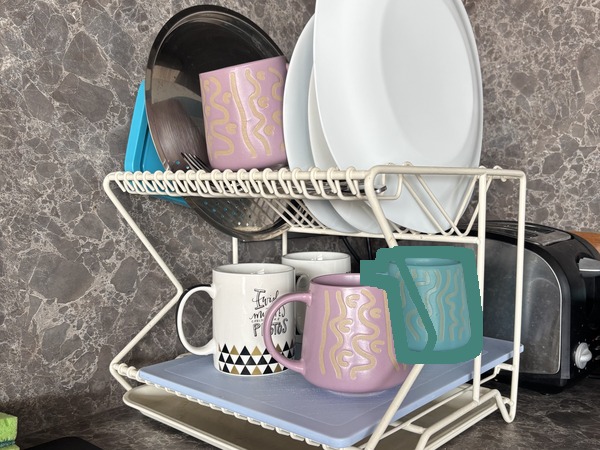} &\compVN& \compVcell{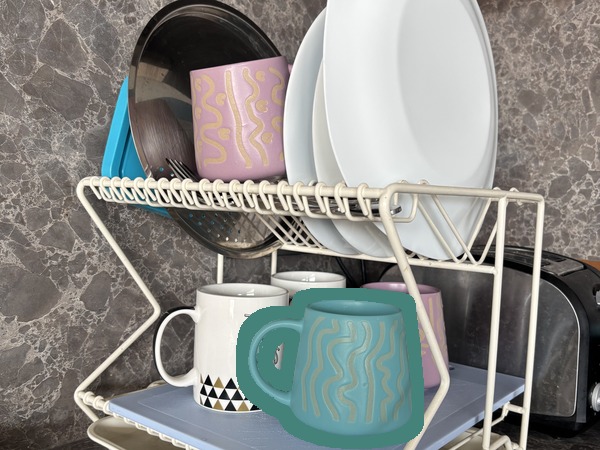} &\compVN& \compVcell{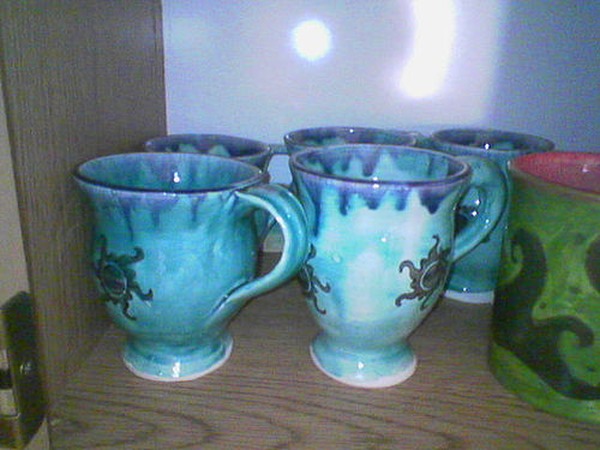} \\
\compGap{3pt}\compVtitle{pink} &\compVR& \compVtitle{pink} &\compVN& \compVtitle{blue} &\compVN& \compVtitle{blue} &\compVN& \compVtitle{blue} \\
\compGap{1pt}\compVcell{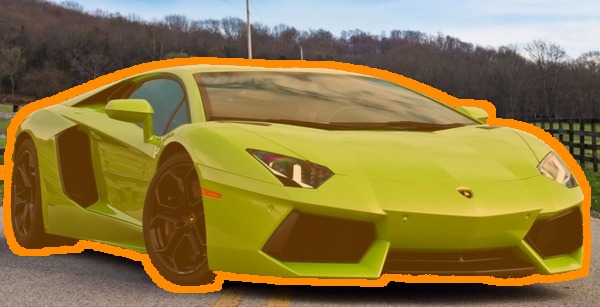} &\compVR& \compVcell{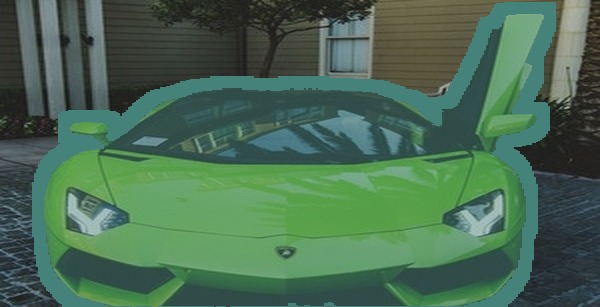} &\compVN& \compVcell{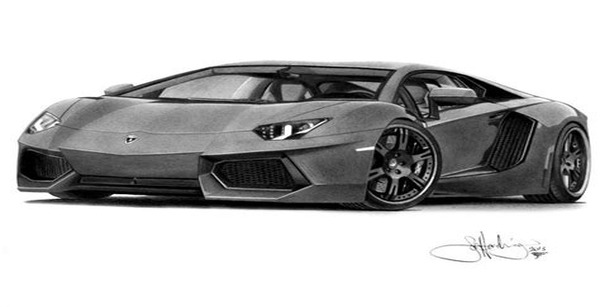} &\compVN& \compVcell{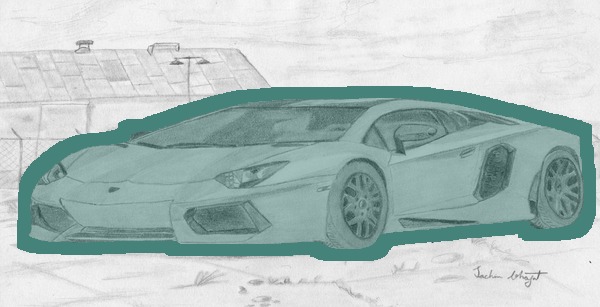} &\compVN& \compVcell{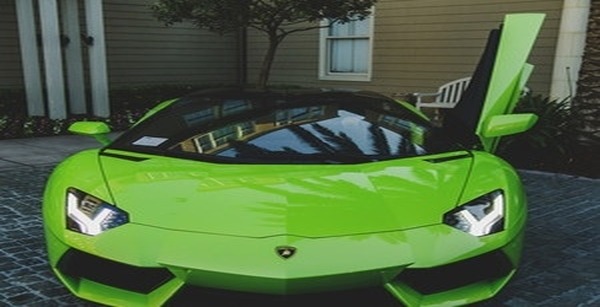} \\
\compGap{3pt}\compVtitle{green} &\compVR& \compVtitle{green} &\compVN& \compVtitle{green} &\compVN& \compVtitle{black line drawing} &\compVN& \compVtitle{black line drawing} \\
\compGap{1pt}\compVcell{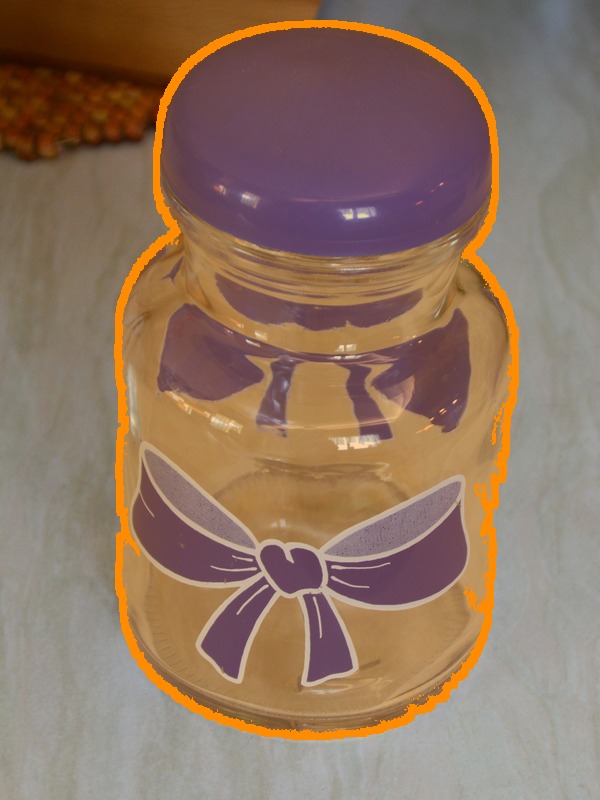} &\compVR& \compVcell{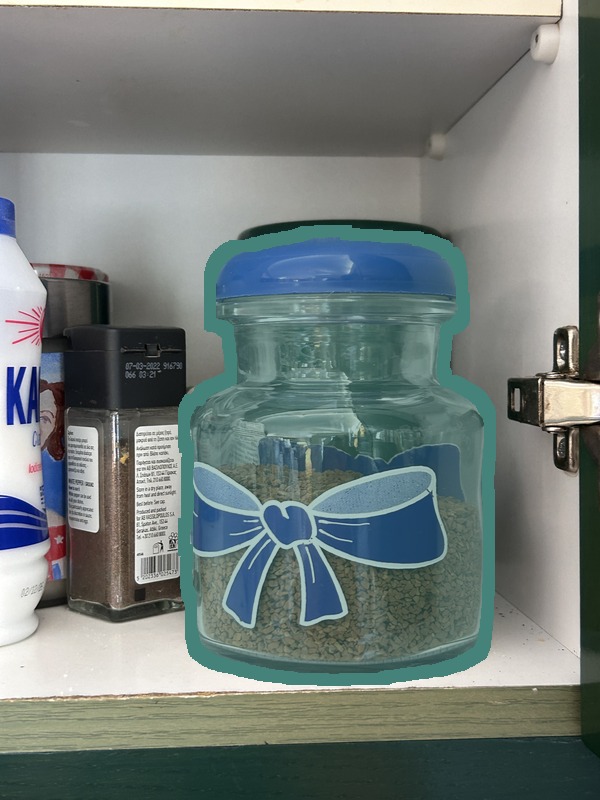} &\compVN& \compVcell{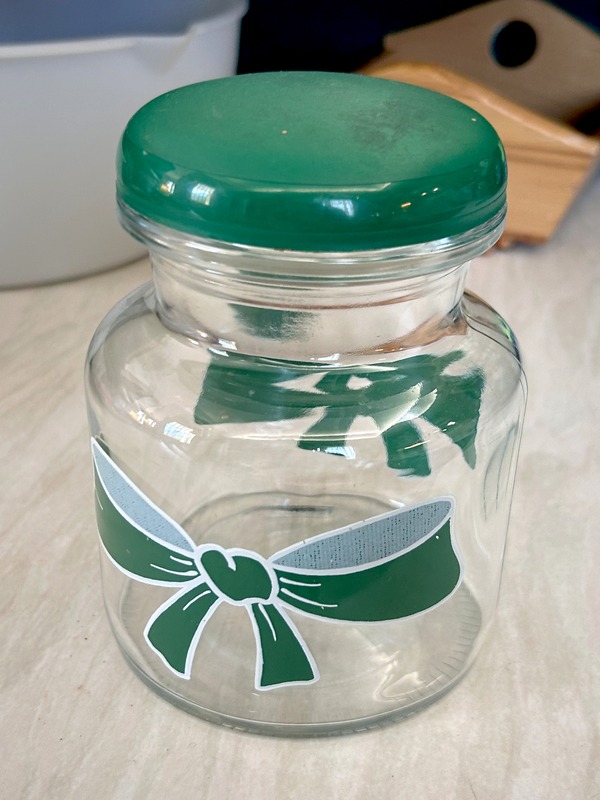} &\compVN& \compVcell{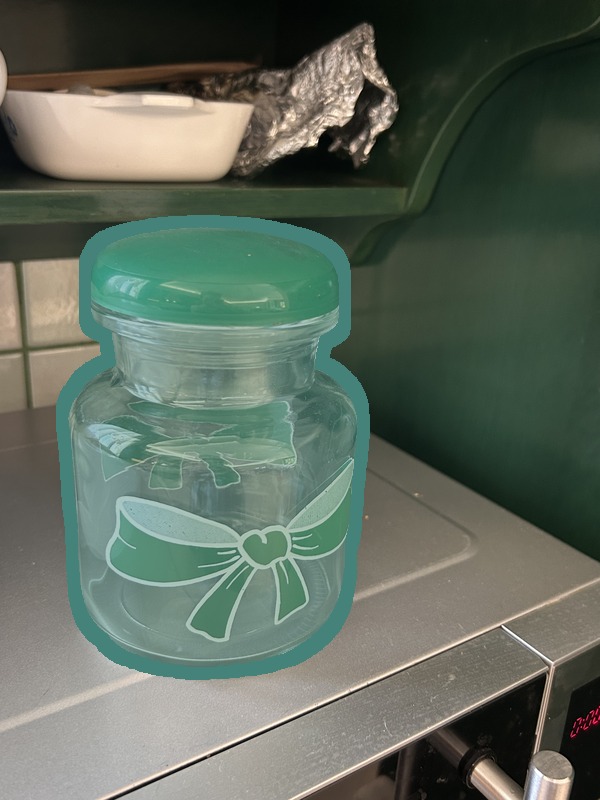} &\compVN& \compVcell{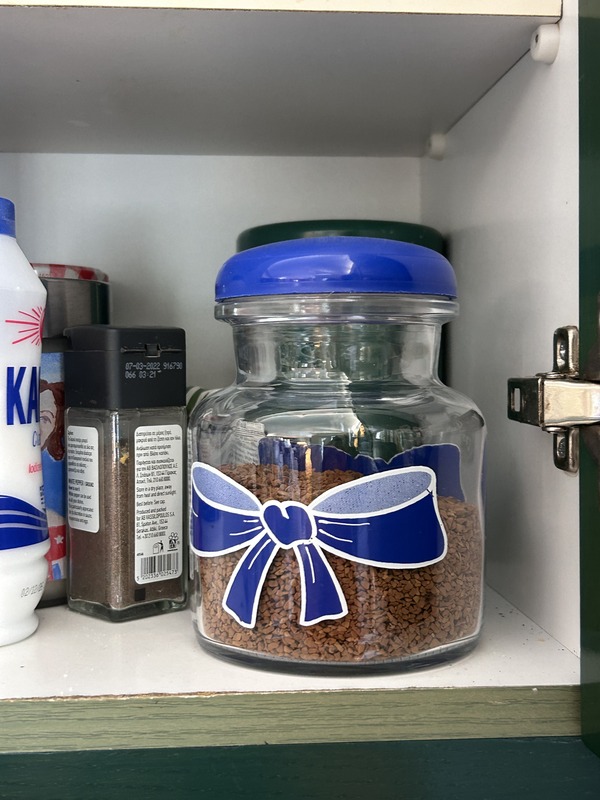} \\
\compGap{3pt}\compVtitle{blue} &\compVR& \compVtitle{blue} &\compVN& \compVtitle{blue} &\compVN& \compVtitle{green} &\compVN& \compVtitle{green} \\
\compGap{1pt}\compVcell{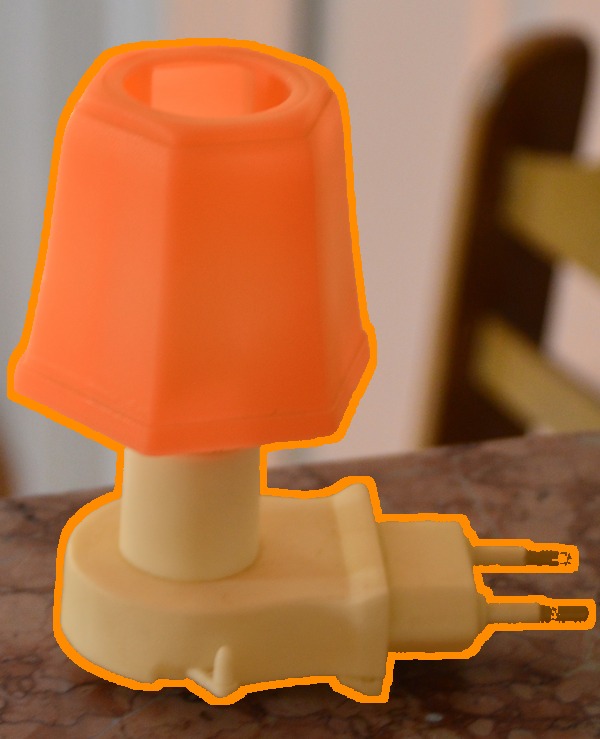} &\compVR& \compVcell{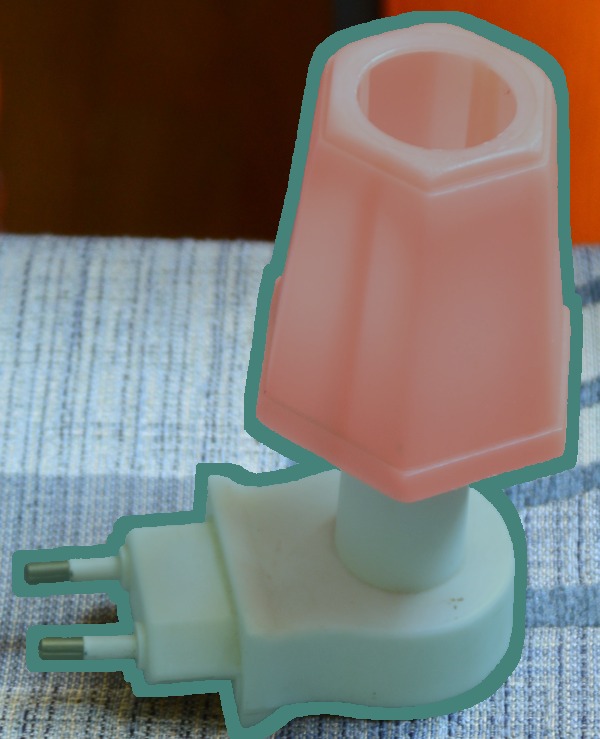} &\compVN& \compVcell{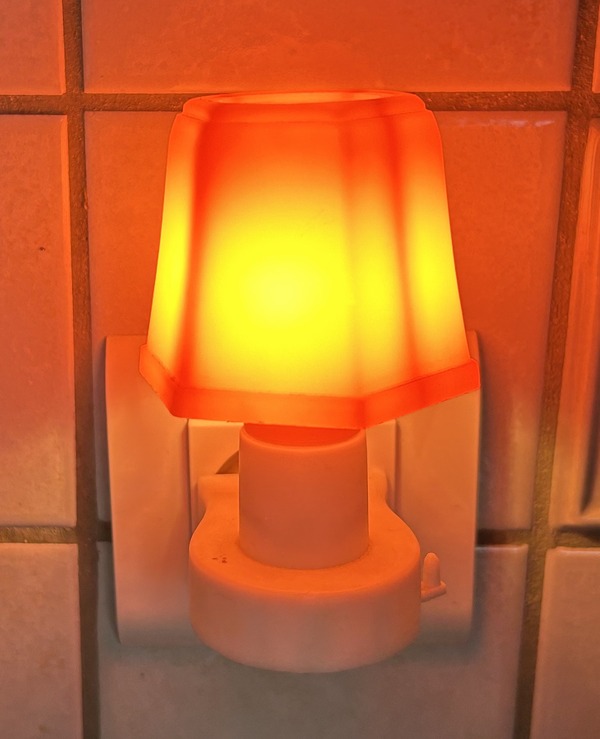} &\compVN& \compVcell{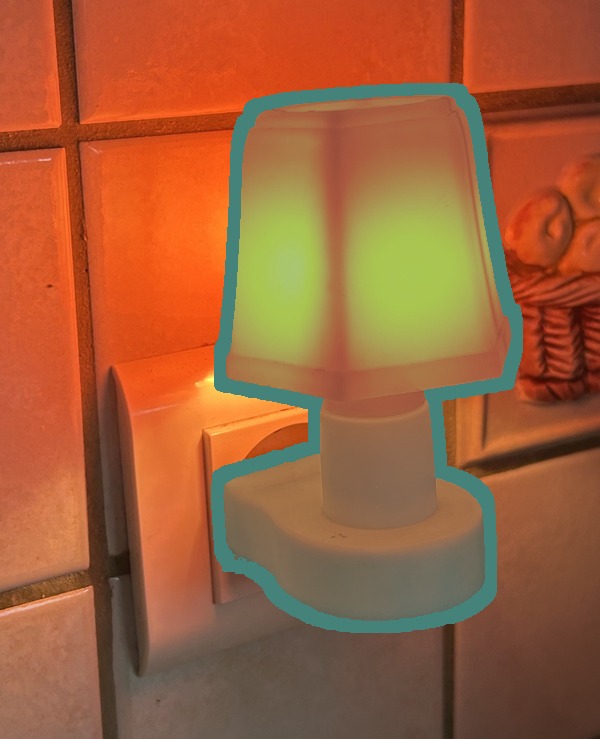} &\compVN& \compVcell{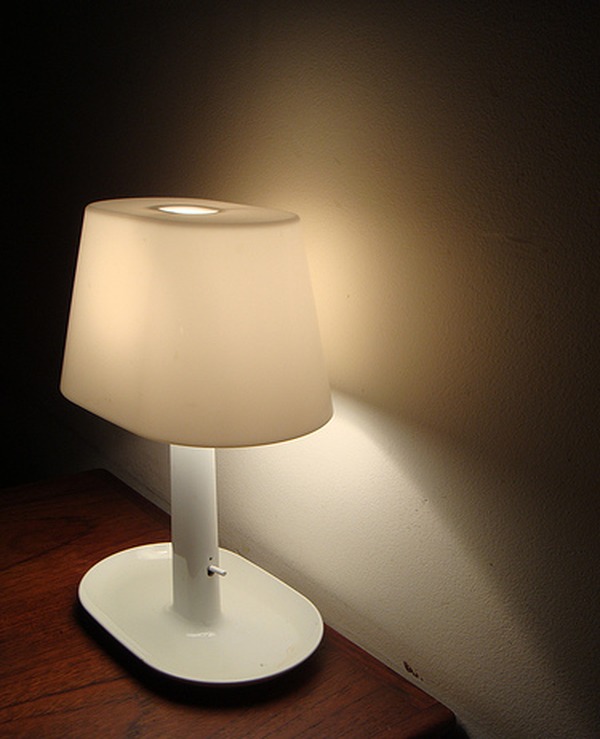} \\
\compGap{3pt}\compVtitle{unlit} &\compVR& \compVtitle{unlit} &\compVN& \compVtitle{unlit} &\compVN& \compVtitle{glowing} &\compVN& \compVtitle{glowing} \\
\compGap{1pt}\compVcell{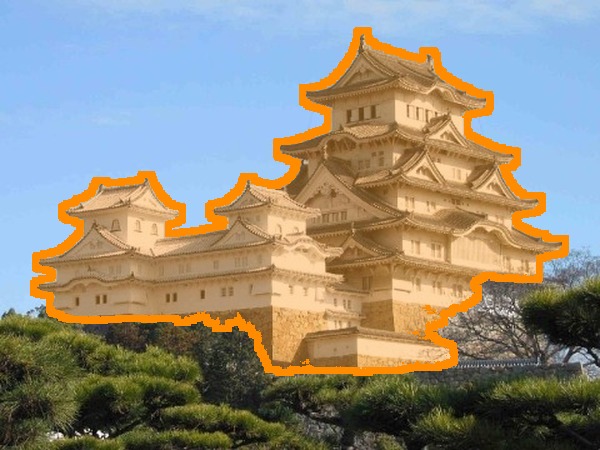} &\compVR& \compVcell{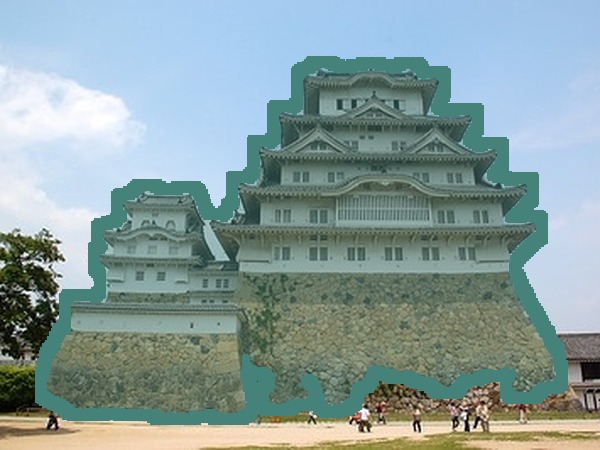} &\compVN& \compVcell{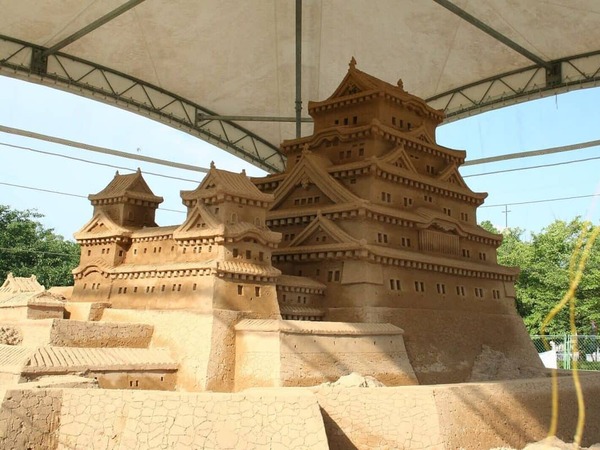} &\compVN& \compVcell{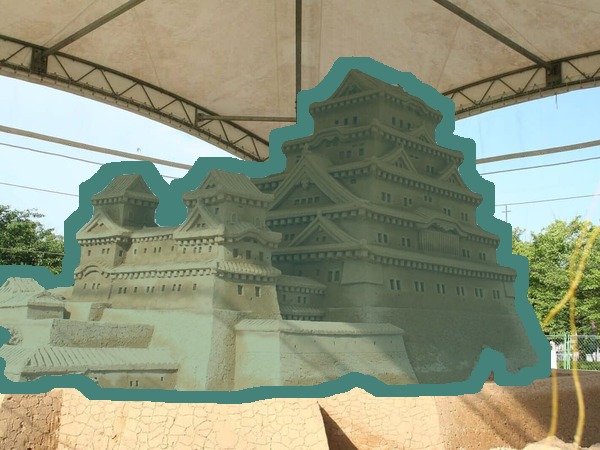} &\compVN& \compVcell{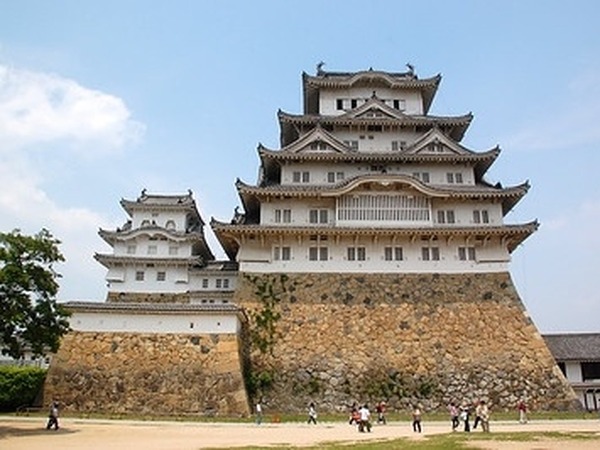} \\
\compVtitle{full-size} &\compVR& \compVtitle{full-size} &\compVN& \compVtitle{full-size} &\compVN& \compVtitle{miniature sand} &\compVN& \compVtitle{miniature sand} \\
\end{tabular}%

\vspace{-4pt}
\caption{\textbf{Compositionality with text modifiers.}
We show the visual prompt and the training attribute phrase (first column) and test images with the inference-time attribute phrase used as a modifier.
No overlay is shown if there is no mask above the confidence threshold. 
Examples from i-CIR~\cite{psomas2025instancelevelcomposedimageretrieval}.
\vspace{-8pt}}
\label{fig:compositionality}
\end{figure}

\textbf{Composition with text modifiers.}
A user may want to find not the reference object itself, but a variant of it, \eg the same mug in another color, as in composed image retrieval~\cite{psomas2025instancelevelcomposedimageretrieval}.
Since $V$ is in the input space of the text encoder, it composes with words, which makes this possible (\autoref{fig:compositionality}).
To this end, during training, an \emph{attribute phrase} describing an attribute of the object is prepended to $V$, \eg ``pink'' for a pink mug.
At inference, the phrase is replaced to change that attribute, \eg ``blue''.
The prompt then segments objects that differ from the reference only in that attribute, \eg the blue mug, and rejects both the original pink mug and objects that also differ in other attributes, \eg a blue mug of a different shape.
We show this compositionality only qualitatively in \autoref{fig:compositionality}, since no benchmark provides masks for this task; all other experiments use only $V$.

\subsection{Training Objectives}
\label{sec:objective}
The training set $\mathcal{D} = \{(I, M, y)\}$ is a collection of tuples, each consisting of an image $I$, its ground-truth mask $M$ and its label $y$.
The prompt embeddings learned via prompt inversion minimize the expected loss between the training examples and the outputs of SAM3 by
\begingroup\eqfont
\begin{align}
  E_\star &= \argmin_{E} \mathop{\mathbb{E}}_{(I, M, y) \sim \mathcal{D}} \mathcal{L}\bigl((M, y),
  g(\phi(I), \psi(E))\bigr) \nonumber \\
&= \argmin_{E} \mathop{\mathbb{E}}_{(I, M, y) \sim \mathcal{D}}\mathcal{L}\bigl((M, y),
  (\hat{y}, \{(\hat{M}_k, \hat{y}_k)\}_{k=1}^{K})\bigr), 
\label{eq:objective} 
\end{align}
\endgroup
where only $\mathbf{v}_1, \dots, \mathbf{v}_N$ from $E_\star$ are optimized. 
Following the factorization of \cref{eq:sam3_score}, the loss combines a recognition term on the presence score, a localization term on the localization scores, and a mask term given by
$  \mathcal{L} = \lambda_{\mathrm{pres}} \mathcal{L}_{\mathrm{pres}}
  + \lambda_{\mathrm{loc}} \mathcal{L}_{\mathrm{loc}}
  + \mathcal{L}_{\mathrm{mask}}$.

\paragraph{Supervision labels.}
The presence score $\hat{y}$ is supervised by the image-level label $y$.
The masks $\hat{M}_k$ and localization scores $\hat{y}_k$ lack direct supervision, since their correspondence to the ground-truth mask is unknown.
We obtain it by the matching used in SAM3 and DETR~\cite{carion2020detr}:
in a positive training image, the masks are ranked by a weighted sum of their localization score and their intersection-over-union (IoU) with the ground-truth mask.\footnote{The IoU is computed between the predicted box and the tightest box around the ground-truth mask.}
The $C$ top-ranked masks are positive ($y_k = 1$), and the remaining $K - C$ are negative ($y_k = 0$).
Thus, \cref{eq:objective} becomes
\begingroup\eqfont
\begin{equation}
  \argmin_{E} \mathop{\mathbb{E}}_{(I, M, y) \sim \mathcal{D}}\mathcal{L}\bigl((y, M, \{y_k\}_{k=1}^{K}),
  (\hat{y}, \{(\hat{M}_k, \hat{y}_k)\}_{k=1}^{K})\bigr).
\label{eq:objective2}
\end{equation}
\endgroup

\paragraph{Global recognition loss.}
We optimize the presence score with binary cross-entropy, weighted so that positive and negative images contribute equally:
$\mathcal{L}_{\mathrm{pres}} = w_y\, \mathrm{BCE}(\hat{y}, y)$, with $w_y$ inversely proportional to the number of images with label $y$ in the batch.
Negative training images teach it to reject all masks when the object is absent.

\paragraph{Localization loss by optimizing average precision.}
SAM3 supervises each localization score with its own binary cross-entropy, which pushes positive mask scores up and negative mask scores down without comparing them.
To achieve a better score separation, we instead force positive masks to \emph{outrank} negative ones
by optimizing the per-image average precision (AP) of the localization scores,
which ignores the absolute score values and decreases with every negative mask ranked above a positive one.
For a positive training image, we collect the scores $\hat{y}_k$ and labels $y_k$ of its $K$ predicted masks and compute

\begingroup\eqfont
\begin{equation}
  \mathrm{AP}\bigl(\{(\hat{y}_k, y_k)\}_{k=1}^{K}\bigr) = \frac{1}{\sum_{k} y_k} \sum_{k} y_k\,
  \frac{\sum_{k'} y_{k'}\, u(\hat{y}_{k'} - \hat{y}_k)}
       {\sum_{k'} u(\hat{y}_{k'} - \hat{y}_k)},
  \label{eq:ap}
\end{equation}
\endgroup
where $u$ is the Heaviside step, $u(x) = 1$ for $x \geq 0$ and $0$ otherwise.
The denominator is the rank of the $k$-th mask and the numerator the number of positive masks ranked above it.
AP is piecewise constant in the scores, so we optimize a differentiable surrogate $\widetilde{\mathrm{AP}}$, smooth AP~\cite{brown2020smoothap}, which replaces $u$ with a sigmoid.
Thus, the localization loss is
\begin{equation}
  \mathcal{L}_{\mathrm{loc}} =
  \begin{cases}
    1 - \widetilde{\mathrm{AP}}\bigl(\{(\hat{y}_k, y_k)\}_{k=1}^{K}\bigr) & y = 1,\\
    0 & y = 0.
  \end{cases}
  \label{eq:ap_loss}
\end{equation}
Each positive image is ranked on its own and negative images take no part in this loss.
Hence $\hat{y}_k$ remains the conditional term of \cref{eq:sam3_score}; it only ranks the masks within an image, while the object presence decision is left to $\hat{y}$.

\begin{table*}[t]
\centering
\scriptsize
\setlength{\tabcolsep}{3.2pt}
\newcolumntype{H}{>{\setbox0=\hbox\bgroup}c<{\egroup}@{}}%
\newcolumntype{P}{r<{\hspace{\tabcolsep}}@{}>{\hspace{-\tabcolsep}\hspace{1pt}/\hspace{1pt}\hfill}r}
\begin{tabular}{lllP|PPPPPPHHP}
\toprule
 & Method & Model & \multicolumn{2}{c|}{Avg} & \multicolumn{2}{c}{ILIAS} & \multicolumn{2}{c}{YCB-V} & \multicolumn{2}{c}{PerSeg} & \multicolumn{2}{c}{T-LESS} & \multicolumn{2}{c}{DF2} & \multicolumn{2}{c}{PODS} & DOGS & & \multicolumn{2}{c}{RT} \\
\midrule
mIoU 0$\times$ & \multicolumn{2}{l}{\textit{Pretraining on particular object annotations}} & \multicolumn{2}{c|}{} \\
 & FoundYou~\cite{trivigno2026foundyou} & SAM2 small & \multicolumn{2}{c|}{54.5} & \multicolumn{2}{c}{57.4} & \multicolumn{2}{c}{42.6} & \multicolumn{2}{c}{96.4} & \multicolumn{2}{c}{14.7} & \multicolumn{2}{c}{74.9} & \multicolumn{2}{c}{74.9} & 90.2 &  & \multicolumn{2}{c}{20.6} \\
 & FoundYou$^\dagger$~\cite{trivigno2026foundyou} & SAM3 & \multicolumn{2}{c|}{70.3} & \multicolumn{2}{c}{84.1} & \multicolumn{2}{c}{59.8} & \multicolumn{2}{c}{\textbf{97.0}} & \multicolumn{2}{c}{20.0} & \multicolumn{2}{c}{81.4} & \multicolumn{2}{c}{88.3} & -- &  & \multicolumn{2}{c}{61.7} \\
\cmidrule{2-21}
 & PerSAM~\cite{zhang2024persam} & SAM & \multicolumn{2}{c|}{40.4} & \multicolumn{2}{c}{32.1} & \multicolumn{2}{c}{16.5} & \multicolumn{2}{c}{87.2} & \multicolumn{2}{c}{12.2} & \multicolumn{2}{c}{67.5} & \multicolumn{2}{c}{62.3} & 87.2 &  & \multicolumn{2}{c}{\phantom{0}4.8} \\
 & CNOS~\cite{nguyen2023cnos} & SAM, DINOv2 & \multicolumn{2}{c|}{64.1} & \multicolumn{2}{c}{63.9} & \multicolumn{2}{c}{59.7} & \multicolumn{2}{c}{92.7} & \multicolumn{2}{c}{33.1} & \multicolumn{2}{c}{63.2} & \multicolumn{2}{c}{80.4} & 83.1 &  & \multicolumn{2}{c}{55.6} \\
 & INSID3~\cite{cuttano2026insid3} & DINOv3 & \multicolumn{2}{c|}{62.3} & \multicolumn{2}{c}{72.3} & \multicolumn{2}{c}{65.8} & \multicolumn{2}{c}{92.3} & \multicolumn{2}{c}{28.7} & \multicolumn{2}{c}{74.2} & \multicolumn{2}{c}{81.4} & 87.0 &  & \multicolumn{2}{c}{21.7} \\
 & FSS-SAM3~\cite{tsai2026fsssam3} & SAM3 & \multicolumn{2}{c|}{66.9} & \multicolumn{2}{c}{77.4} & \multicolumn{2}{c}{62.8} & \multicolumn{2}{c}{94.9} & \multicolumn{2}{c}{16.8} & \multicolumn{2}{c}{86.7} & \multicolumn{2}{c}{90.1} & 90.4 &  & \multicolumn{2}{c}{39.4} \\
 & Caption + SAM3~\cite{carion2025sam3segmentconcepts} & SAM3, GPT-6.1 & \multicolumn{2}{c|}{68.7} & \multicolumn{2}{c}{81.7} & \multicolumn{2}{c}{65.4} & \multicolumn{2}{c}{95.0} & \multicolumn{2}{c}{18.8} & \multicolumn{2}{c}{83.8} & \multicolumn{2}{c}{90.0} & 91.8 &  & \multicolumn{2}{c}{46.0} \\
 & SAM3 + Proposal Matching~\cite{carion2025sam3segmentconcepts,simeoni2025dinov3} & SAM3, DINOv3 & \multicolumn{2}{c|}{69.3} & \multicolumn{2}{c}{75.5} & \multicolumn{2}{c}{69.4} & \multicolumn{2}{c}{91.6} & \multicolumn{2}{c}{25.9} & \multicolumn{2}{c}{69.7} & \multicolumn{2}{c}{83.4} & 87.7 &  & \multicolumn{2}{c}{69.3} \\
\rowcolor{appletealL4} & \ours & SAM3 & \multicolumn{2}{c|}{\underline{78.7}} & \multicolumn{2}{c}{\underline{87.6}} & \multicolumn{2}{c}{\underline{80.0}} & \multicolumn{2}{c}{\underline{96.8}} & \multicolumn{2}{c}{\underline{34.9}} & \multicolumn{2}{c}{\underline{87.9}} & \multicolumn{2}{c}{\underline{91.6}} & \underline{93.1} &  & \multicolumn{2}{c}{\underline{72.4}} \\
\rowcolor{appletealL4} & \ours + DINOv3~\cite{simeoni2025dinov3} & SAM3, DINOv3 & \multicolumn{2}{c|}{\textbf{80.6}} & \multicolumn{2}{c}{\textbf{88.2}} & \multicolumn{2}{c}{\textbf{80.2}} & \multicolumn{2}{c}{\textbf{97.0}} & \multicolumn{2}{c}{\textbf{39.1}} & \multicolumn{2}{c}{\textbf{88.0}} & \multicolumn{2}{c}{\textbf{92.1}} & \textbf{93.5} &  & \multicolumn{2}{c}{\textbf{79.8}} \\
\midrule
mAP 1$\times$\,/\,5$\times$ & \multicolumn{2}{l}{\textit{Pretraining on particular object annotations}} & \multicolumn{2}{c|}{} \\
 & FoundYou~\cite{trivigno2026foundyou} & SAM2 small & 43.0 & 39.7 & 47.8 & 45.6 & 18.1 & 10.5 & 93.5 & 91.7 & 4.1 & 3.4 & 50.0 & 43.8 & 66.9 & 64.5 & 63.2 & 44.8 & 20.5 & 18.2 \\
 & FoundYou$^\dagger$~\cite{trivigno2026foundyou} & SAM3 & 57.5 & 56.0 & 75.5 & \underline{74.9} & 42.9 & 39.7 & \underline{96.1} & \underline{93.1} & 6.7 & 6.1 & 60.8 & \underline{59.7} & 80.0 & 78.9 & -- & -- & 40.2 & 39.4 \\
\cmidrule{2-21}
 & PerSAM~\cite{zhang2024persam} & SAM & 22.4 & 13.6 & 14.7 & 6.3 & 7.8 & 4.1 & 69.1 & 48.0 & 3.4 & 1.8 & 21.6 & 10.1 & 39.1 & 24.7 & 46.2 & 19.2 & 1.0 & 0.3 \\
 & CNOS~\cite{nguyen2023cnos} & SAM, DINOv2 & 48.2 & 41.8 & 47.9 & 40.4 & 34.1 & 25.5 & 89.7 & 86.4 & 27.9 & \underline{24.7} & 29.8 & 20.8 & 52.9 & 41.6 & 62.0 & \underline{51.6} & 55.1 & 53.3 \\
 & INSID3~\cite{cuttano2026insid3} & DINOv3 & 38.6 & 32.5 & 45.2 & 37.1 & 39.5 & 36.1 & 79.0 & 70.3 & 5.3 & 5.1 & 35.9 & 23.1 & 56.9 & 47.4 & 43.6 & 21.6 & 8.6 & 8.4 \\
 & FSS-SAM3~\cite{tsai2026fsssam3} & SAM3 & 46.5 & 30.0 & 46.4 & 21.6 & 51.0 & 36.4 & 76.2 & 55.1 & 14.0 & 9.1 & 60.8 & 43.9 & 54.7 & 34.0 & 47.3 & 18.3 & 22.3 & 10.2 \\
 & Caption + SAM3~\cite{carion2025sam3segmentconcepts} & SAM3, GPT-6.1 & 48.5 & 38.8 & 58.2 & 42.7 & 42.7 & 31.7 & 85.6 & 75.6 & 9.5 & 6.4 & 62.5 & 55.1 & 61.5 & 46.9 & 61.2 & 32.0 & 19.2 & 12.9 \\
 & SAM3 + Proposal Matching~\cite{carion2025sam3segmentconcepts,simeoni2025dinov3} & SAM3, DINOv3 & 45.1 & 40.2 & 35.4 & 26.6 & 46.2 & 39.3 & 77.7 & 76.9 & 22.5 & 21.0 & 30.9 & 22.6 & 51.3 & 46.6 & 47.9 & 33.1 & 51.3 & 48.4 \\
\rowcolor{appletealL4} & \ours & SAM3 & \underline{68.4} & \underline{61.9} & \underline{78.6} & 72.6 & \underline{64.1} & \underline{56.0} & 92.2 & 86.3 & \underline{29.1} & 23.7 & \underline{66.9} & 58.3 & \textbf{84.1} & \underline{80.7} & \underline{67.0} & 41.7 & \underline{63.9} & \underline{55.8} \\
\rowcolor{appletealL4} & \ours + DINOv3~\cite{simeoni2025dinov3} & SAM3, DINOv3 & \textbf{71.6} & \textbf{68.3} & \textbf{79.0} & \textbf{76.2} & \textbf{65.0} & \textbf{58.6} & \textbf{96.4} & \textbf{94.8} & \textbf{36.7} & \textbf{34.0} & \textbf{67.6} & \textbf{62.7} & \underline{84.0} & \textbf{81.8} & \textbf{75.2} & \textbf{64.7} & \textbf{72.3} & \textbf{70.2} \\
\bottomrule
\end{tabular}%

\vspace{-2pt}
\caption{\textbf{One-shot personalized segmentation.}
We compare against methods with pre-training on annotated object identities (top) and without it (bottom), on seven datasets with one reference image per object. \textit{mIoU 0$\times$:} evaluated on positive test images only. \textit{mAP 1$\times$/5$\times$:} mAP with 1 and 5 distractor images per positive image.
$^\dagger$: our re-implementation of FoundYou on SAM3, based on authors' training code. Best in bold, second best underlined.}
\vspace{-8pt}
\label{tab:main}
\end{table*}

\paragraph{Mask loss.}
$\mathcal{L}_{\mathrm{mask}}$ combines the focal~\cite{lin2017focal} and dice~\cite{milletari2016vnet} losses, as in SAM3.
It is applied between the ground-truth mask $M$ and each predicted mask $\hat{M}_k$ with $y_k = 1$.

\subsection{Training Data}
\label{sec:training_data}

Training images combine the visual prompt with negative images retrieved from an external pool.

\paragraph{Training augmentations.}
A \emph{positive training image} is the reference image, randomly rescaled, rotated, translated, while with some probability a part of the object is cut out to model occlusion. The transformed image is pasted onto a random negative image, that acts as background. The reference object mask undergoes the same transformation.  A \emph{negative training image} is a random negative that undergoes exactly the same transformation as the reference. Sharing the transformation leaves no space for shortcut learning via a mismatch in the transformation.

\paragraph{Hard and diverse negative image selection.}
The negatives that are hardest to reject are images of other objects of the same semantic category, with similar parts and appearance.
We retrieve them from a large pool of unlabeled web images, ranked by their similarity to the reference object.
Throughout, similarity is the cosine similarity of global image descriptors.
The top part of the ranking is a poor negative set: web pools contain many near-duplicate shots of similar objects, which fill the top ranks while other confusers are left out.
We therefore select the negatives by trading off their \emph{hardness} against their \emph{redundancy}.

Consider the $R$ highest-ranked images of the pool as candidates.
Let $\mathbf{r} \in \mathbb{R}^R$ hold their similarities to the reference object, and $A \in \mathbb{R}^{R \times R}$ their pairwise similarities.
A set of $m$ negatives is encoded by an indicator vector $\mathbf{z} \in \{0,1\}^R$ with $\mathbf{1}^\top \mathbf{z} = m$, and we choose the one that maximizes
\begingroup\eqfont
\begin{equation}
  c_\lambda(\mathbf{z}) = (1 - \lambda)\, \underbrace{\frac{\mathbf{r}^\top \mathbf{z}}{m}}_{\text{hardness}}
  \;-\; \lambda\, \underbrace{\frac{\mathbf{z}^\top (A - \mathbf{I})\, \mathbf{z}}{m (m - 1)}}_{\text{redundancy}},
  \quad \lambda \in [0, 1].
  \label{eq:qp}
\end{equation}
\endgroup
The hardness is the mean similarity of the selected images to the reference object, and the redundancy is their mean pairwise similarity.
For $\lambda = 0$ the selection reduces to the top-$m$ of the ranking, while for $\lambda = 1$ it ignores the reference and picks the $m$ most mutually dissimilar candidates.
The number of candidates $R$ bounds how easy a selected negative can be.
We solve this max-sum diversification problem~\cite{gollapudi2009diversification} greedily, followed by a local exchange search,
once per reference object before prompt inversion.

\subsection{Inference}
\label{sec:inference}
Once $E_\star$ is obtained, its prompt tokens $\psi(E_\star)$ represent the reference object and serve as the prompt of the frozen SAM3.
A test image $I$ is forwarded once, yielding a set of predicted masks $\{M_k\}_{k=1}^{K}$ with confidences $s_k = \hat{y} \cdot \hat{y}_k$ \eqref{eq:sam3_score}.
Optionally, the confidence of each mask is combined, with the similarity $r_k$ of the mask region to the reference object using an external encoder, \eg DINOv3~\cite{simeoni2025dinov3}.

\subsection{\ours for In-context Semantic Segmentation}
\label{sec:class_level}
For semantic-level in-context segmentation, the target is the semantic category of the reference object rather than its identity.
To obtain suitable negatives, we use the reference mask as guidance and retrieve images that match the region outside the mask but not the region inside it.
The motivation is that semantically related categories typically appear in similar environments, so matching the context yields hard negatives for this task. At the same time, we exclude images containing the category of the reference object, since they would be false negatives. The final selection of negatives then follows \autoref{sec:training_data}.

\section{Experiments}
\label{sec:experiments}

\subsection{Experimental Setup}
\label{sec:setup}

\paragraph{Datasets.}
We evaluate personalized segmentation on seven datasets. We repurpose the identity retrieval benchmark ILIAS~\cite{kordopatiszilos2025ilias} (1,000 objects) by annotating masks for its query and positive images, two pose-estimation datasets, YCB-V~\cite{xiang2018posecnn} and T-LESS~\cite{hodan2017tless} (industrial parts), and the novel-instance segmentation dataset RoboTools (RT)~\cite{li2023voxdet}. PerSeg, PODS and DF2~\cite{ge2019deepfashion2} are used as in prior work~\cite{zhang2024persam, sundaram2025personalized}. These benchmarks contain only positive images, so firing on look-alikes remains not penalized. We therefore add, for each positive test image, $k$ hard negative test images from YFCC15M~\cite{thomee2016yfcc100m,radford2021learning} (\emph{$k\times$} distractors), retrieved with an ensemble of global descriptors. Details in supplementary. For in-context segmentation, we follow INSID3~\cite{cuttano2026insid3} on eight benchmarks (\autoref{tab:incontext}):
LVIS-92$^i$~\cite{liu2024matcher} and COCO-20$^i$~\cite{nguyen2019fwb} (natural),
ISIC~\cite{codella2019isic,tschandl2018ham10000} and Chest X-ray~\cite{candemir2014lung,jaeger2014tuberculosis} (medical),
SUIM~\cite{islam2020suim} (underwater), iSAID-5$^i$~\cite{yao2022isaid5i} (aerial), Pascal-Part and PACO-Part~\cite{liu2024matcher} (parts).

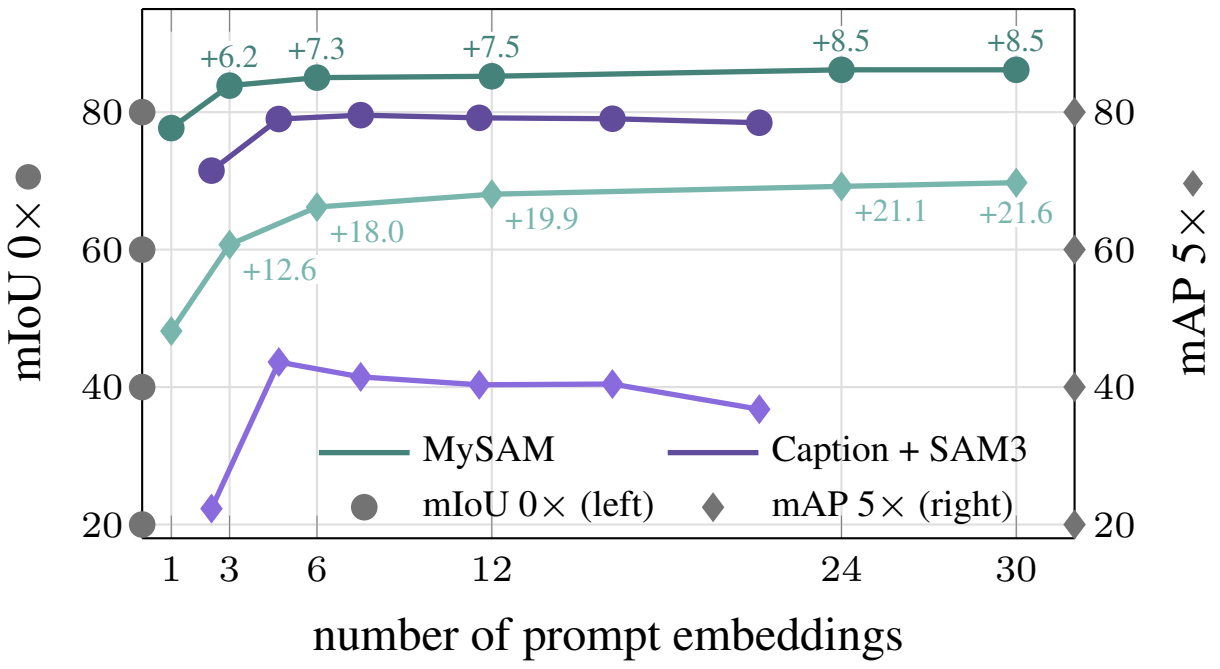
\begin{figure}[t]
\centering
\begin{tikzpicture}
\def\axmark#1{\,\tikz[baseline=-0.55ex]\draw[black!55] plot[mark=#1, mark size=2.2pt, mark options={rotate=-90}] coordinates {(0,0)};}
\pgfplotsset{tokaxes/.style={
  scale only axis, width=0.74\linewidth, height=0.42\linewidth,
  xmin=0, xmax=32, xtick={1,3,6,12,24,30},
  tick label style={font=\scriptsize}, label style={font=\small},
  every axis plot/.append style={line width=1pt, mark size=2pt},
  ytick style={draw=none},
}}
\pgfplotsset{delta/.style={draw=none, mark=none, forget plot,
  nodes near coords={\pgfmathprintnumber[fixed, fixed zerofill, precision=1, showpos, assume math mode=true]{\pgfplotspointmeta}},
  every node near coord/.append style={font=\fontsize{6}{7}\selectfont, inner sep=0.6pt, fill=white, #1}}}
\pgfplotstableread{data/token_curves.dat}\tokdata
\pgfplotstablegetrowsof{\tokdata}\pgfmathtruncatemacro\toklast{\pgfplotsretval-1}\pgfmathtruncatemacro\tokend{\pgfplotsretval}
\pgfplotstablegetelem{0}{miou0}\of\tokdata\let\tokmiouz\pgfplotsretval
\pgfplotstablegetelem{0}{map5}\of\tokdata\let\tokmapz\pgfplotsretval
\begin{axis}[tokaxes,
  axis y line*=left, xlabel={number of prompt embeddings}, ylabel={mIoU 0$\times$\axmark{*}},
  ymin=18, ymax=95, ytick={20,40,60,80},
  grid=major, grid style={gray!25},
  legend style={font=\scriptsize, draw=none, fill=none, at={(0.98,-0.015)}, anchor=south east},
  legend columns=2, legend cell align=left,
]
\addplot[black!55, only marks, mark=*, forget plot] coordinates {(0,20) (0,40) (0,60) (0,80)};
\addplot[appletealD1, mark=*, forget plot] table[x=tokens, y=miou0] {\tokdata};
\addplot[delta={text=appletealD1, anchor=south, yshift=2.4pt}, point meta={\thisrow{miou0}-\tokmiouz}, skip coords between index={0}{1}] table[x=tokens, y=miou0] {\tokdata};
\addplot[applepurple!70!black, mark=*, forget plot] table[x=tokens, y=miou0] {data/caption_curves.dat};
\addlegendimage{appletealD1, line width=1pt}\addlegendentry{\ours}
\addlegendimage{applepurple!70!black, line width=1pt}\addlegendentry{Caption + SAM3}
\addlegendimage{black!55, only marks, mark=*, mark size=2pt}\addlegendentry{mIoU 0$\times$ (left)}
\addlegendimage{black!55, only marks, mark=diamond*, mark size=2pt}\addlegendentry{mAP 5$\times$ (right)}
\end{axis}
\begin{axis}[tokaxes,
  axis y line*=right, axis x line=none, ylabel={mAP 5$\times$\axmark{diamond*}},
  ymin=18, ymax=95, ytick={20,40,60,80},
]
\addplot[black!55, only marks, mark=diamond*] coordinates {(32,20) (32,40) (32,60) (32,80)};
\addplot[appletealL1, mark=diamond*] table[x=tokens, y=map5] {\tokdata};
\addplot[delta={text=appletealL1, anchor=north west, xshift=1.4pt, yshift=-1.4pt}, point meta={\thisrow{map5}-\tokmapz}, skip coords between index={0}{1}, skip coords between index={\toklast}{\tokend}] table[x=tokens, y=map5] {\tokdata};
\addplot[delta={text=appletealL1, anchor=north, yshift=-2.4pt}, point meta={\thisrow{map5}-\tokmapz}, skip coords between index={0}{\toklast}] table[x=tokens, y=map5] {\tokdata};
\addplot[applepurple, mark=diamond*] table[x=tokens, y=map5] {data/caption_curves.dat};
\end{axis}
\end{tikzpicture}%
\vspace{-5pt}
\caption{\textbf{Number of prompt embeddings.} Performance \vs number of prompt embeddings. \textit{Caption + SAM3:} GPT-6.1 captions of increasing level of detail and, consequently, increasing caption length. Reported by average prompt length per level of detail.
\textit{$+x$:} gain of multiple prompt embeddings over a single one with \ours.
Performance mean over ILIAS, YCB-V and PODS.
\vspace{-8pt}}
\label{fig:tokens}
\end{figure}

\paragraph{Metrics.}
Following prior personalized segmentation work~\cite{zhang2024persam,trivigno2026foundyou}, we report the mIoU (averaged over objects) on the positive test images (\emph{mIoU 0$\times$}). The prediction on a test image is the union of its masks with confidence above a threshold.
However, mIoU is ill-suited for negative images since it evaluates a single confidence threshold and ignores how the object's masks rank against look-alike masks across images.
Thus, after adding $k$ distractors per positive image, we report COCO-style mask AP~\cite{lin2014coco} (\emph{mAP $k\times$}) averaged over IoU thresholds $0.50{:}0.05{:}0.95$.
mAP jointly rates the mask quality, their ranking within an image, and the rejection of look-alikes across positive and negative images. All results are the mean over three seeds.

\paragraph{Implementation details.}
\ours optimizes $N = 24$ prompt embeddings of SAM3~\cite{carion2025sam3segmentconcepts} for 300 iterations, with a batch of 8 images, 6 positive and 2 negative.
This takes about 48 seconds per object on a single H200 GPU; details in supplementary.
The pool consists of 10M images sampled at random from the research-safe release of LAION-2B-en, the English subset of LAION-5B~\cite{schuhmann2022laion5b}.
We select $m = 1000$ training negatives per object out of the $R = 80{,}000$ highest-ranked pool images, with $\lambda = 0.5$ \eqref{eq:qp}.
For \ours + DINOv3 (\autoref{sec:inference}), $r_k$ is the cosine similarity between the global descriptors of DINOv3 ViT-L/16~\cite{simeoni2025dinov3}
for the reference object and the image area of the predicted mask, via image cropping and masking out the remaining background.
This similarity is computed only for the three most confident predicted masks, while other masks are assigned the lowest of these three values of $r_k$.
For class-level in-context segmentation, we optimize $N = 12$ prompt embeddings for 75 iterations. The remaining details are in the supplementary.

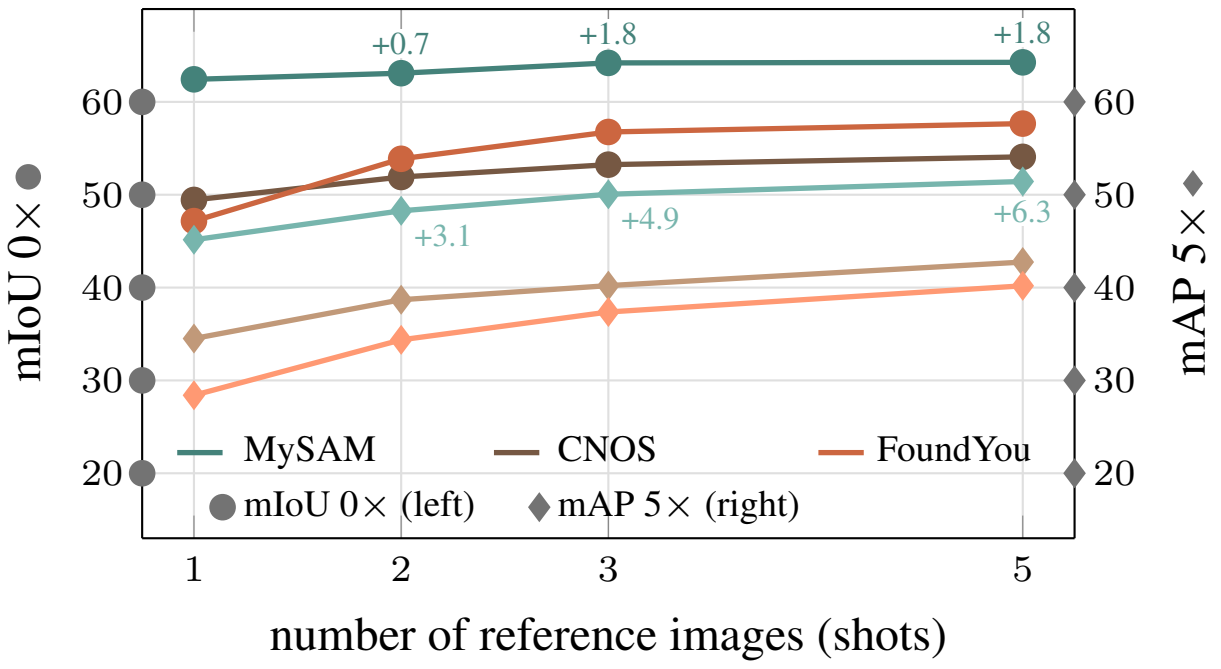
\begin{figure}[t]
\centering
\begin{tikzpicture}
\def\axmark#1{\,\tikz[baseline=-0.55ex]\draw[black!55] plot[mark=#1, mark size=2.2pt, mark options={rotate=-90}] coordinates {(0,0)};}
\pgfplotsset{shotaxes/.style={
  scale only axis, width=0.74\linewidth, height=0.42\linewidth,
  xmin=0.75, xmax=5.25, xtick={1,2,3,5},
  tick label style={font=\scriptsize}, label style={font=\small},
  every axis plot/.append style={line width=1pt, mark size=2pt},
  ytick style={draw=none},
}}
\pgfplotsset{delta/.style={draw=none, mark=none, forget plot,
  nodes near coords={\pgfmathprintnumber[fixed, fixed zerofill, precision=1, showpos, assume math mode=true]{\pgfplotspointmeta}},
  every node near coord/.append style={font=\fontsize{6}{7}\selectfont, inner sep=0.6pt, fill=white, #1}}}
\pgfplotstableread{data/shot_curves.dat}\shotdata
\pgfplotstablegetrowsof{\shotdata}\pgfmathtruncatemacro\shotlast{\pgfplotsretval-1}\pgfmathtruncatemacro\shotend{\pgfplotsretval}
\pgfplotstablegetelem{0}{miou0}\of\shotdata\let\shotmiouz\pgfplotsretval
\pgfplotstablegetelem{0}{map5}\of\shotdata\let\shotmapz\pgfplotsretval
\begin{axis}[shotaxes,
  axis y line*=left, xlabel={number of reference images (shots)}, ylabel={mIoU 0$\times$\axmark{*}},
  ymin=13, ymax=70, ytick={20,30,40,50,60},
  grid=major, grid style={gray!25},
  legend style={font=\scriptsize, draw=none, fill=none, at={(0.5,-0.015)}, anchor=south,
    /tikz/every even column/.append style={column sep=1pt}},
  legend columns=3, legend cell align=left,
  shortline/.style={legend image code/.code={\draw[#1] (0cm,0cm) -- (0.3cm,0cm);}},
]
\addplot[black!55, only marks, mark=*, forget plot] coordinates {(0.75,20) (0.75,30) (0.75,40) (0.75,50) (0.75,60)};
\addplot[appletealD1, mark=*, forget plot] table[x=shots, y=miou0] {\shotdata};
\addplot[delta={text=appletealD1, anchor=south, yshift=2.4pt}, point meta={\thisrow{miou0}-\shotmiouz}, skip coords between index={0}{1}] table[x=shots, y=miou0] {\shotdata};
\addplot[applebrowndark, mark=*, forget plot] table[x=shots, y=cnos_miou0] {\shotdata};
\addplot[appleorangeD1, mark=*, forget plot] table[x=shots, y=fy_miou0] {\shotdata};
\addlegendimage{appletealD1, line width=1pt, shortline}\addlegendentry{\ours}
\addlegendimage{applebrowndark, line width=1pt, shortline}\addlegendentry{CNOS}
\addlegendimage{appleorangeD1, line width=1pt, shortline}\addlegendentry{FoundYou}
\addlegendimage{black!55, only marks, mark=*, mark size=2pt}\addlegendentry{mIoU 0$\times$ (left)}
\addlegendimage{black!55, only marks, mark=diamond*, mark size=2pt}\addlegendentry{mAP 5$\times$ (right)}
\end{axis}
\begin{axis}[shotaxes,
  axis y line*=right, axis x line=none, ylabel={mAP 5$\times$\axmark{diamond*}},
  ymin=13, ymax=70, ytick={20,30,40,50,60},
]
\addplot[black!55, only marks, mark=diamond*] coordinates {(5.25,20) (5.25,30) (5.25,40) (5.25,50) (5.25,60)};
\addplot[appletealL1, mark=diamond*] table[x=shots, y=map5] {\shotdata};
\addplot[delta={text=appletealL1, anchor=north west, xshift=1.4pt, yshift=-1.4pt}, point meta={\thisrow{map5}-\shotmapz}, skip coords between index={0}{1}, skip coords between index={\shotlast}{\shotend}] table[x=shots, y=map5] {\shotdata};
\addplot[delta={text=appletealL1, anchor=north, yshift=-2.4pt}, point meta={\thisrow{map5}-\shotmapz}, skip coords between index={0}{\shotlast}] table[x=shots, y=map5] {\shotdata};
\addplot[applebrownlight, mark=diamond*] table[x=shots, y=cnos_map5] {\shotdata};
\addplot[appleorangeL1, mark=diamond*] table[x=shots, y=fy_map5] {\shotdata};
\end{axis}
\end{tikzpicture}%
\vspace{-5pt}
\caption{\textbf{Few-shot Personalized Segmentation.} Performance \vs number of reference images per object. \textit{$+x$:} gain of multiple reference images over a single one with \ours.
Performance mean over YCB-V, T-LESS and RoboTools.
\vspace{-8pt}}
\label{fig:shots}
\end{figure}

\paragraph{Competitors.}
We compare against personalized segmentation methods (FoundYou~\cite{trivigno2026foundyou}, PerSAM),
one-shot in-context segmenters (SegIC~\cite{meng2024segic}, GF-SAM~\cite{zhang2024gfsam}, INSID3~\cite{cuttano2026insid3} and FoRIS~\cite{hu2026foris}),
and template-based novel object segmentation methods (CNOS~\cite{nguyen2023cnos}).
Three further baselines give SAM3 the visual prompt in the ways it natively accepts:
(i) \emph{FSS-SAM3}~\cite{tsai2026fsssam3} stitches the reference and the test image into one square canvas and prompts SAM3 with an exemplar box around the reference object, (ii) 
\emph{SAM3 + Proposal Matching} prompts SAM3 for object-agnostic masks and scores each by the cosine similarity of its mask-pooled DINOv3 features to those of the reference object, and (iii) \emph{Caption + SAM3} prompts SAM3 with a detailed noun phrase that GPT-6.1 writes from the visual prompt. Their protocols, and more details can be found in supplementary.

\subsection{Experimental Results}
\label{sec:results}

\noindent\textbf{One-shot Personalized segmentation.}
\ours achieves on average 78.7 mIoU 0$\times$, 68.4 mAP 1$\times$ and 61.9 mAP 5$\times$ (\autoref{tab:main}),
which is 8.4, 10.9 and 5.9 above the best competitor, FoundYou on SAM3. FoundYou's pre-training on UnED~\cite{ypsilantis2023uned} pays off on common objects, making it the strongest competitor on ILIAS, PerSeg and PODS, but does not transfer to domains far from it, \ie on T-LESS and RoboTools it performs worse even than SAM3 + Proposal Matching, a simplistic baseline. The native prompts of SAM3 can not distinguish the object apart from its look-alikes; both FSS-SAM3 and Caption + SAM3 segment the positives (mIoU 0$\times$) well but suffers on negatives (mAP 5$\times$). Two-step pipelines (PerSAM, INSID3, CNOS and SAM3 + Proposal Matching) suffer on negatives as well.
Combining \ours with DINOv3 provides complementary information and adds 1.9 mIoU 0$\times$ and 6.4 mAP 5$\times$, thus making \ours + DINOv3 the best on every dataset and metric by 10.3 mIoU 0$\times$, 14.1 mAP 1$\times$ and 12.3 mAP 5$\times$ on average. A more detailed comparison including more competitors is in the supplementary material.

\begin{table}[t]
\centering
\scriptsize
\setlength{\tabcolsep}{1.71pt}
\begin{tabular}{lc|*{8}{c}}
\toprule
& \multicolumn{1}{c|}{} & \multicolumn{2}{c}{Natural} & \multicolumn{2}{c}{Medical} & & & \multicolumn{2}{c}{Parts} \\
\cmidrule(lr){3-4}\cmidrule(lr){5-6}\cmidrule(lr){9-10}
Method & Avg. & LVIS & COCO & ISIC & X-Ray & SUIM & iSAID & Pascal & PACO \\
\midrule
\multicolumn{10}{@{}l}{\textit{Fine-tuned on segmentation episodes}} \\
SegIC~\cite{meng2024segic} & 43.1 & \underline{44.6} & \textbf{76.1} & 25.3 & 34.5 & 52.5 & 46.1 & 39.9 & 25.9 \\
\midrule
\multicolumn{10}{@{}l}{\textit{No task-specific training}} \\
PerSAM~\cite{zhang2024persam} & 24.1 & 11.5 & 23.0 & 23.9 & 31.7 & 28.7 & 19.2 & 32.5 & 22.5 \\
GF-SAM~\cite{zhang2024gfsam} & 46.8 & 35.2 & 58.7 & 48.7 & 51.0 & 53.1 & 47.1 & 44.5 & 36.3 \\
INSID3~\cite{cuttano2026insid3} & 53.6 & 41.8 & 57.6 & 54.4 & 78.8 & 54.9 & 52.1 & 50.5 & 38.7 \\
FoRIS$^\dagger$~\cite{hu2026foris} & \underline{58.1} & 43.4 & 60.8 & 62.2 & 87.6 & \underline{59.2} & \textbf{53.4} & \textbf{55.1} & \textbf{42.9} \\
FSS-SAM3$^\dagger$~\cite{tsai2026fsssam3} & 46.2 & 31.2 & 55.6 & \textbf{71.7} & \underline{89.2} & 38.6 & 30.3 & 32.5 & 20.8 \\
M2C$^\dagger$~\cite{zhou2026m2c} & 35.0 & 11.0 & 27.4 & \underline{69.2} & \textbf{89.9} & 17.5 & 30.3 & 20.3 & 14.7 \\
\midrule
\rowcolor{appletealL4} \ours & \textbf{59.6} & \textbf{50.7} & \underline{68.6} & 66.8 & 87.6 & \textbf{59.4} & \underline{52.7} & \underline{51.6} & \underline{39.3} \\
\bottomrule
\end{tabular}%

\vspace{-2pt}
\caption{\textbf{One-shot in-context segmentation.}
We follow~\cite{cuttano2026insid3} and compare methods fine-tuned on segmentation episodes, methods w/o task-specific training and \ours on eight benchmarks, with one reference image per episode.
$^\dagger$: evaluated by us; the other numbers are from~\cite{cuttano2026insid3}.
Best in bold, second best underlined.}
\label{tab:incontext}
\end{table}

\noindent\textbf{Multiple prompt embeddings}
are important for the performance of \ours (\autoref{fig:tokens}): from one, which is common practice~\cite{gal2023textualinversion}, to 24, mIoU 0$\times$ rises from 77.7 to 86.2 and mAP 5$\times$ from 48.1 to 69.2.
Different prompt embeddings capture different details
and are what set the object apart from its look-alikes, thus the gain is largest with distractors: 21.1 mAP 5$\times$ against 8.5 mIoU 0$\times$. Text prompts do not offer a significant advantage by extra length; it performs best with captions of 4.7 tokens on average then declines.

\begin{table}[t]
\vspace{-3pt}
\centering
\scriptsize
\setlength{\tabcolsep}{1.85pt}
\begin{tabular}{lccc}
\toprule
Method & mIoU 0$\times$ & mAP 1$\times$ & mAP 5$\times$ \\
\midrule
\rowcolor{appletealL4} \ours & \textbf{86.4} & \textbf{75.6} & \textbf{69.8} \\
w/o negatives as training images & 85.3 & 73.3 & 64.1 \\
w/o negatives as background & 86.0 & 73.3 & 65.2 \\
w/o negatives at all & 82.7 & 60.8 & 41.2 \\
w/o negatives as background, w/o geom.\ transform & 82.2 & 68.0 & 58.1 \\
\midrule
BCE on $\mathcal{L}_{\mathrm{loc}}$ & 85.4 & 69.3 & 64.4 \\
\bottomrule
\end{tabular}%

\vspace{-2pt}
\caption{\textbf{Ablations.}
Top: how the training images are built; bottom: the loss the prompt is optimized with.
\textit{w/o negatives as training images:} all training images are positive.
\textit{w/o negatives as background:} the transformed reference is pasted onto its mean color instead of a negative image.
\textit{w/o negatives at all:} both of the above, tuning sees the reference only.
\textit{w/o geom.\ transform:} the training images (positive or negative) do not undergo any transformation.
\textit{BCE on $\mathcal{L}_{\mathrm{loc}}$:} SAM3's per-mask BCE replaces the Smooth-AP ranking loss.
Performance mean over ILIAS, YCB-V and PODS; best in bold.}
\vspace{-6pt}
\label{tab:ablations}
\end{table}

\noindent\textbf{Few-shot personalized segmentation.}
We evaluate \ours on a few-shot setting using datasets that provide up to five reference images per object. The extension of \ours is straightforward: each positive training image in a batch comes from uniform sampling of the $k$ reference images.
\ours is the best at all settings, and with one reference it outperforms CNOS and FoundYou with five (\autoref{fig:shots}).
More reference images help \ours mostly with distractors, \ie larger increase in mAP 5$\times$ than in mIoU. 

\noindent\textbf{In-context segmentation.}
\ours tackles in-context segmentation as described in \autoref{sec:class_level}.
\ours is the best performing method on average. Notably, it is the best on the large multi-class LVIS-92$^i$ by 6.1 points. 

\begin{table}[t]
\centering
\scriptsize
\setlength{\tabcolsep}{12pt}
\begin{tabular}{lccc}
\toprule
Method & mIoU 0$\times$ & mAP 1$\times$ & mAP 5$\times$ \\
\midrule
\rowcolor{appletealL4} \ours & 89.0 & \textbf{79.8} & \textbf{73.9} \\
w/o redundancy term & 88.0 & 78.3 & 71.9 \\
w/o hardness term & \textbf{89.2} & 79.4 & 73.0 \\
\bottomrule
\end{tabular}%

\vspace{-2pt}
\caption{\textbf{Selection of negative images.}
\ours selects its training negatives with both terms of \cref{eq:qp} ($\lambda = 0.5$).
\textit{w/o redundancy term:} $\lambda = 0$.
\textit{w/o hardness term:} $\lambda = 1$.
Performance mean over ILIAS, YCB-V, PODS and PerSeg; best in bold.}
\vspace{-10pt}
\label{tab:abl_neg}
\end{table}

\noindent\textbf{Ablations on training images and loss}
are presented in \autoref{tab:ablations}.
Training \emph{w/o negatives at all}, neither as training images nor as background, is the worst performing setting.
Negatives enable the discrimination of the object among distractors.
Training \emph{w/o negatives as training images} or \emph{w/o negatives as background} hurts as well, so the two uses are complementary.
Geometric transformations matter the most for mask quality;
\emph{w/o negatives as background, w/o geom.\ transform} loses 4.2 mIoU 0$\times$ and 11.7 mAP 5$\times$ against \ours.
Among the losses, the Smooth-AP ranking loss matters most in the presence of distractors: \emph{BCE on $\mathcal{L}_{\mathrm{loc}}$}, as in SAM3, costs 6.3 mAP 1$\times$, 5.4 mAP 5$\times$.

\noindent\textbf{Ablations on negative selection.}
Both terms of the selection objective \eqref{eq:qp} contribute in the performance of \ours (\autoref{tab:abl_neg}).
Selecting by hardness only ($\lambda = 0$) costs 2.0 mAP 5$\times$ and 1.0 mIoU 0$\times$; without the redundancy term, many negatives look like each other.
Selecting by diversity only ($\lambda = 1$) keeps mIoU 0$\times$ high but costs 0.9 mAP 5$\times$ when distractors are present.
Note that the selection process is restricted to the top $R = 80{,}000$ pool images, so they are all relatively hard already.

\noindent\textbf{\ours goes beyond SAM3.}
Applied to Grounding DINO~\cite{liu2024groundingdino} the same method achieves 71.2 mIoU 0$\times$, 55.1 mAP 1$\times$ and 39.0 mAP 5$\times$ on average,
and 76.9, 66.3 and 62.3 combined with DINOv3 as in \autoref{sec:inference}, which is 6.6, 8.8 and 6.3 above the best competitor.
Details are in the supplementary.

\section{Conclusion}
\label{sec:conclusion}

The prompt space of SAM3 was trained only on semantic concepts, yet it can encode the identity of a single object. \ours finds this encoding from one masked reference and hard negatives retrieved from unlabeled images, and sets the state of the art in both personalized and in-context semantic segmentation. Two of its properties have further potential. First, the negatives set the granularity of the target, which makes \ours multi-granular. We used this at two levels: look-alikes as negatives target an object's identity, \eg Prague's astronomical clock, and clock-free scenes its class, all clocks. This could also reach other levels, \eg all astronomical clocks with other kinds of clocks as negatives, or a defect with intact copies of the part as negatives which need no labels. Second, the inverted prompt composes with attribute phrases that select a variant of the object at inference, which we show only qualitatively due to lack of a benchmark and leave its evaluation to future work.

\pagebreak

\clearpage
\setcounter{page}{1}
\twocolumn[{%
\centering
\Large
\textbf{\thetitle}\\
\vspace{0.5em}Supplementary Material \\
\vspace{1.0em}
\normalsize
\begin{minipage}{\textwidth}
\centering
\setlength{\tabcolsep}{0pt}
\renewcommand{\arraystretch}{0}
\newcommand{\clVR}{\kern2pt\vrule width 0.8pt\kern2pt}
\newcommand{\clVN}{\kern3pt}
\newcommand{\clGap}[1]{\rule[-#1]{0pt}{#1}}
\newlength{\clcellw}\setlength{\clcellw}{\dimexpr(\linewidth-2\dimexpr4.8pt\relax-12pt)/7\relax}
\newcommand{\clcell}[1]{\includegraphics[width=\clcellw]{figs/#1}}
\newsavebox{\cltitlebox}
\newcommand{\cltitle}[1]{\sbox{\cltitlebox}{\tiny ``#1''}%
  \ifdim\wd\cltitlebox>\clcellw\resizebox{\clcellw}{!}{\usebox{\cltitlebox}}\else\usebox{\cltitlebox}\fi}
\begin{tabular}{ccccccccccccc}
\clGap{1pt}\clcell{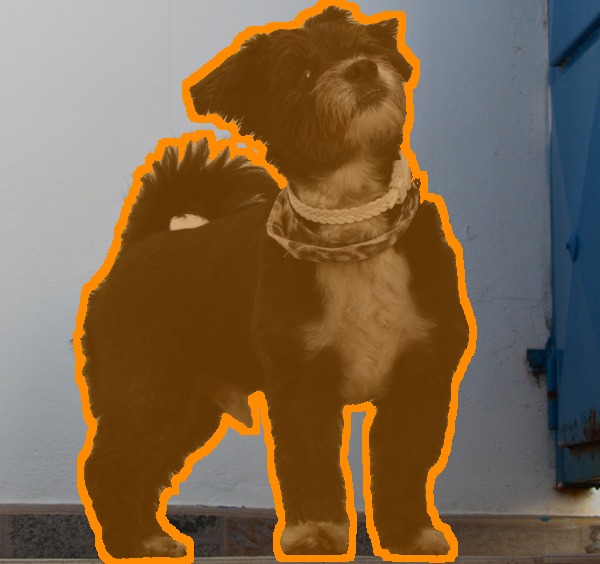} &\clVR& \clcell{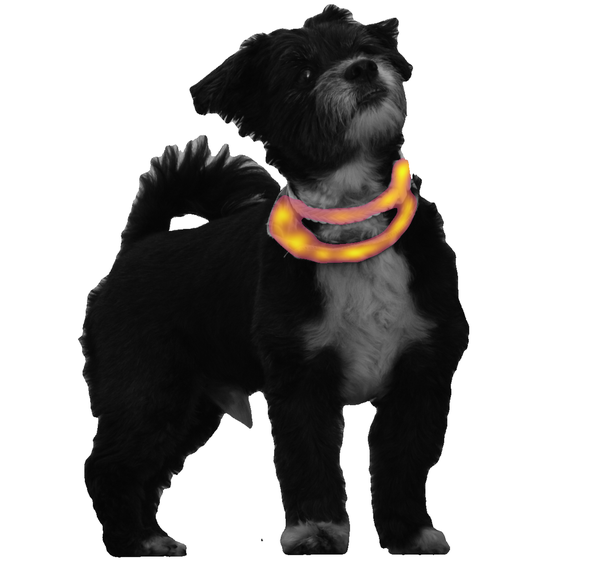} &\clVN& \clcell{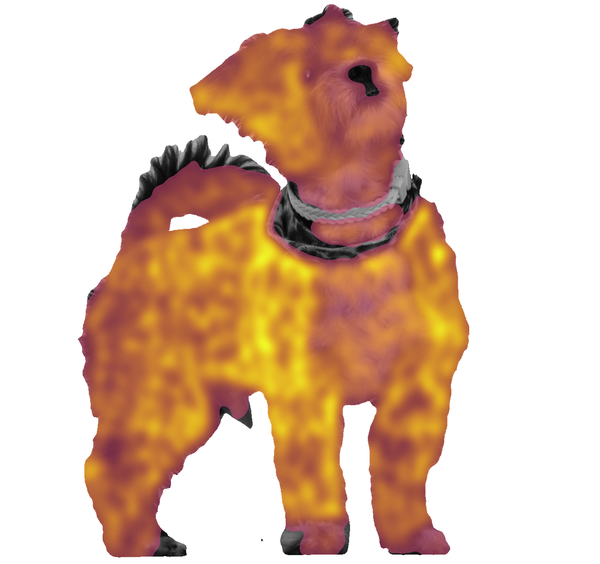} &\clVR& \clcell{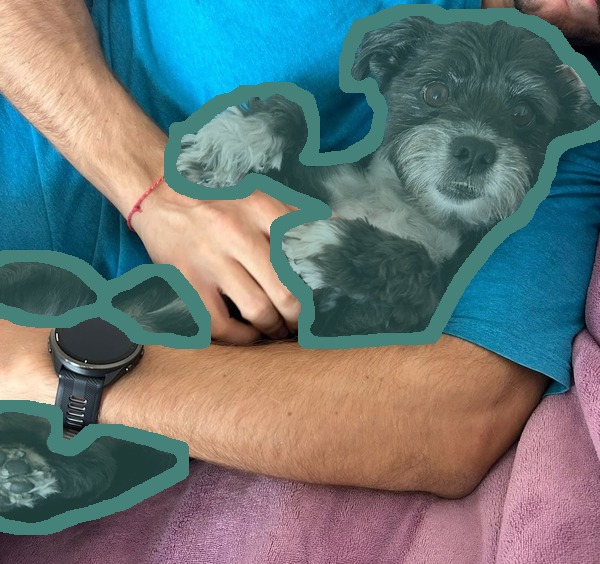} &\clVN& \clcell{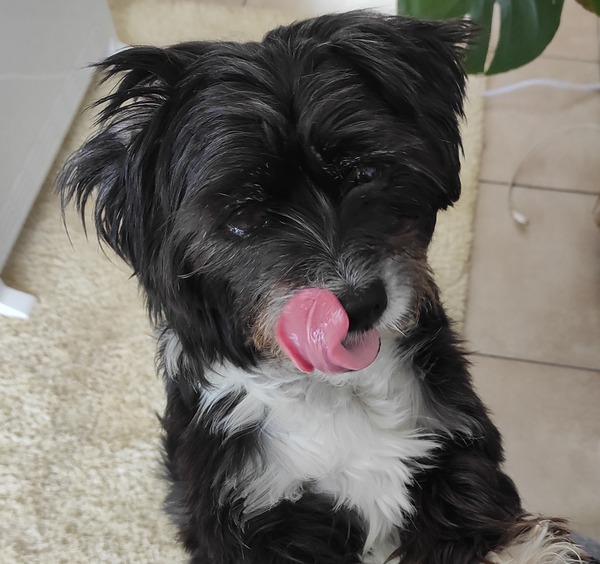} &\clVN& \clcell{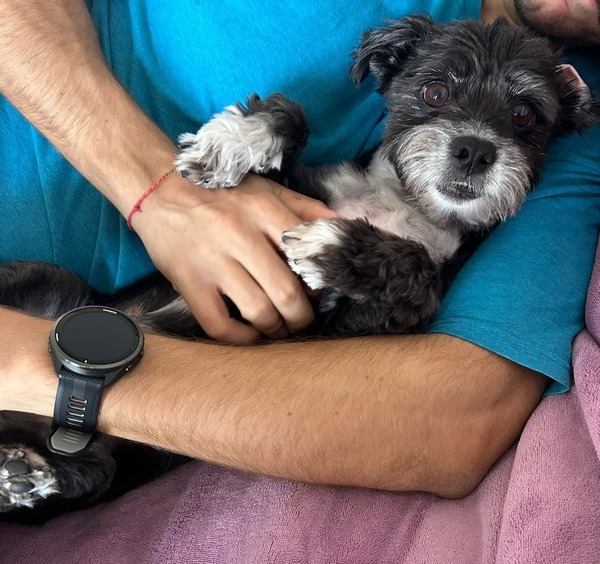} &\clVN& \clcell{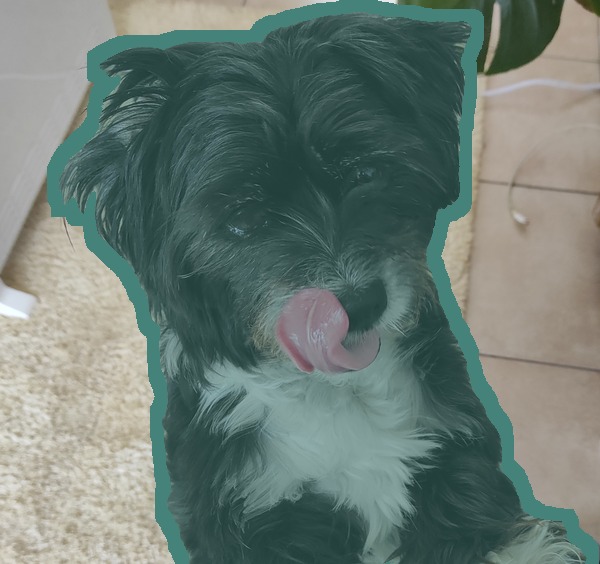} \\
\clGap{3pt}\cltitle{closed-mouth} &\clVR&  &\clVN&  &\clVR& \cltitle{closed-mouth} &\clVN& \cltitle{closed-mouth} &\clVN& \cltitle{tongue-out} &\clVN& \cltitle{tongue-out} \\
\clGap{1pt}\clcell{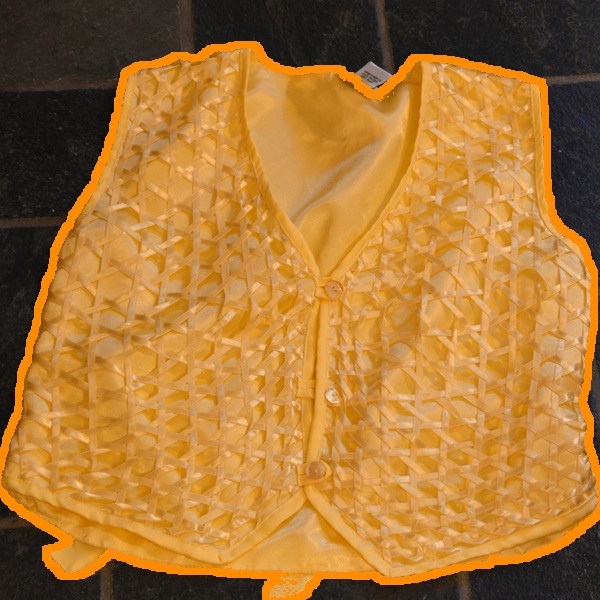} &\clVR& \clcell{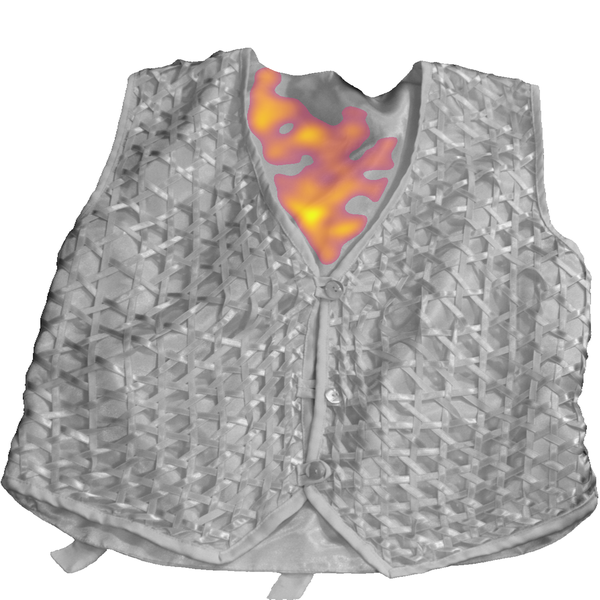} &\clVN& \clcell{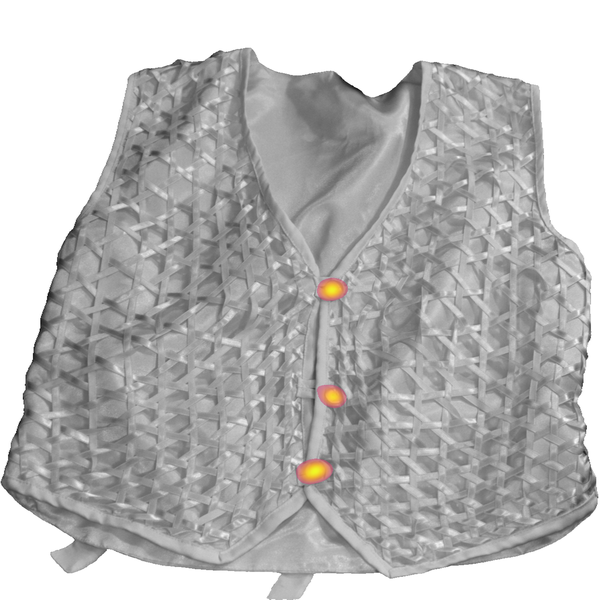} &\clVR& \clcell{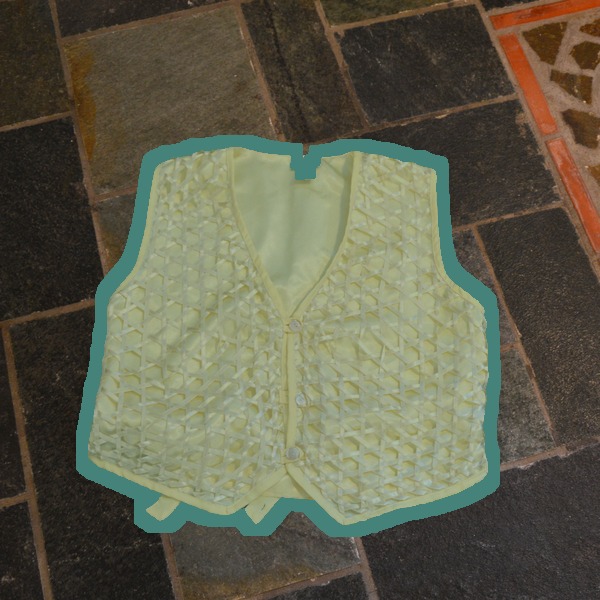} &\clVN& \clcell{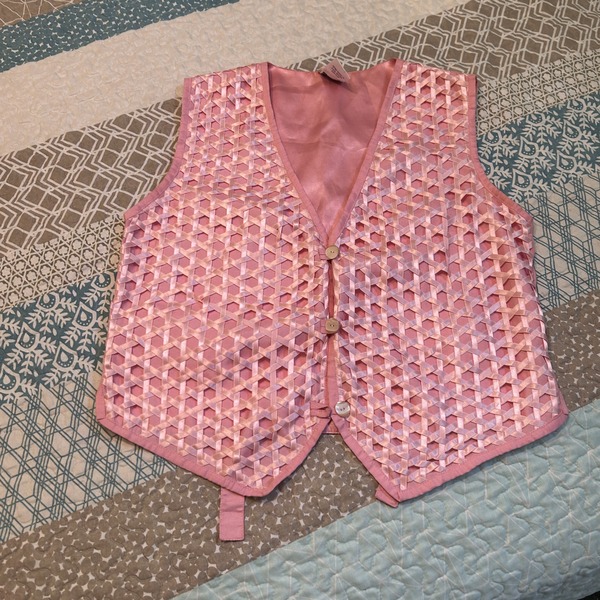} &\clVN& \clcell{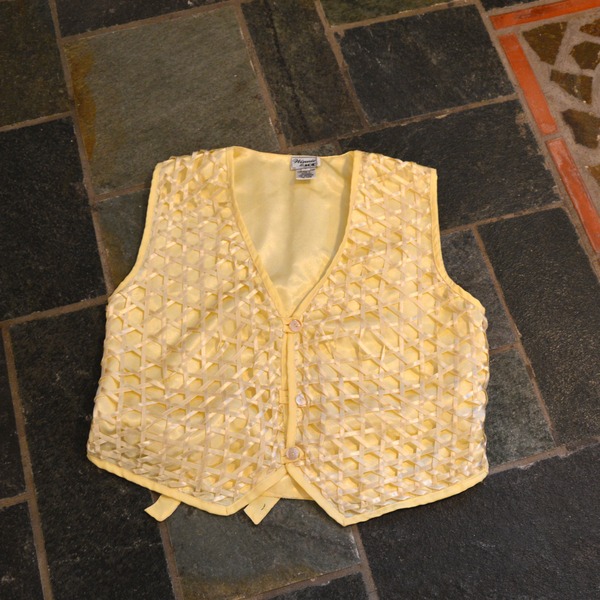} &\clVN& \clcell{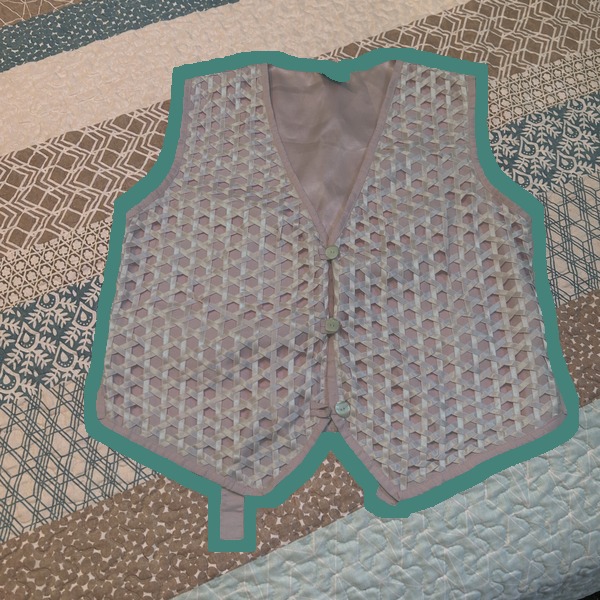} \\
\cltitle{yellow} &\clVR&  &\clVN&  &\clVR& \cltitle{yellow} &\clVN& \cltitle{yellow} &\clVN& \cltitle{pink} &\clVN& \cltitle{pink} \\
\end{tabular}%

\vspace{-4.0pt}
\captionof{figure}{\textbf{Locality and Compositionality.} \ours focuses on discriminative local and complementary features that make it robust when one of those features is occluded or absent at test time (\eg the dog collar). \ours can also be combined with attribute phrases that modify the target identity during test-time.
Visualizations follow \autoref{fig:token_locality} and \autoref{fig:compositionality} of the main paper.
\textit{First column:} the visual prompt and the training attribute phrase.
\textit{Second and third columns:} locality maps of two prompt embeddings of $V$ (not of the text modifier).
\textit{Last four columns:} test images with the training or the inference-time attribute phrase as a modifier.
Examples from i-CIR~\cite{psomas2025instancelevelcomposedimageretrieval}.}
\label{fig:comp_locality}
\end{minipage}
\vspace{3em}
}]

\section*{Supplementary Overview}
Supplementary material contains:
\begin{itemize}
  \item \textbf{Additional experimental details (Section~\ref{sec:supp_details})} ---
  datasets, with the mask annotation of ILIAS and the retrieval of test distractors (Section~\ref{sec:supp_datasets}),
  implementation specifics and hyper-parameters of \ours (Section~\ref{sec:supp_impl}),
  \ours on Grounding DINO (Section~\ref{sec:supp_gdino}),
  details on semantic-level inversion for in-context segmentation (Section~\ref{sec:supp_class}),
  and competitor configurations for personalized segmentation (Section~\ref{sec:supp_comp_pers}) and in-context segmentation (Section~\ref{sec:supp_comp_incontext}).
  \item \textbf{Full results} --- \autoref{tab:main_full} extends \autoref{tab:main} of the main paper with more competitors.
  \item \textbf{Additional experimental results (Section~\ref{sec:supp_results})} ---
  short discussion of the additional baselines (Section~\ref{sec:supp_baselines}),
  number of distractors (Section~\ref{sec:supp_distractors}),
  comparison of PEFT methods (Section~\ref{sec:supp_peft}),
  hardness against redundancy (Section~\ref{sec:supp_lambda}),
  pool size and number of selected negatives (Section~\ref{sec:supp_pool}),
  optimization iterations and training resolution versus inversion time (Section~\ref{sec:supp_iterations}),
  false negatives in the pool (Section~\ref{sec:supp_pollution}),
  and ablation on the training negatives for in-context segmentation (Section~\ref{sec:supp_incontext_negs}).
  \item \textbf{Qualitative results (Section~\ref{sec:supp_qual})} ---
  personalized segmentation on one object of each benchmark (\autoref{fig:qualitative}),
  in-context segmentation on one episode of each benchmark (\autoref{fig:qualitative_cls}),
  and training negatives with and without the redundancy term (\autoref{fig:qp_negatives}).
  \item \textbf{Locality and compositionality} properties of the prompt embeddings are visualized in \autoref{fig:comp_locality}.
\end{itemize}

\begin{table*}[t]
\centering
\scriptsize
\setlength{\tabcolsep}{2.3pt}
\newcolumntype{H}{>{\setbox0=\hbox\bgroup}c<{\egroup}@{}}%
\newcolumntype{P}{r<{\hspace{\tabcolsep}}@{}>{\hspace{-\tabcolsep}\hspace{1pt}/\hspace{1pt}\hfill}r}
\begin{tabular}{lllP|PPPPPPHHP}
\toprule
 & Method & Model & \multicolumn{2}{c|}{Avg} & \multicolumn{2}{c}{ILIAS} & \multicolumn{2}{c}{YCB-V} & \multicolumn{2}{c}{PerSeg} & \multicolumn{2}{c}{T-LESS} & \multicolumn{2}{c}{DF2} & \multicolumn{2}{c}{PODS} & DOGS & & \multicolumn{2}{c}{RT} \\
\midrule
mIoU 0$\times$ & \multicolumn{2}{l}{\textit{Pre-training on annotated object identities}} & \multicolumn{2}{c|}{} \\
 & FoundYou~\cite{trivigno2026foundyou} & SAM2 small & \multicolumn{2}{c|}{54.5} & \multicolumn{2}{c}{57.4} & \multicolumn{2}{c}{42.6} & \multicolumn{2}{c}{96.4} & \multicolumn{2}{c}{14.7} & \multicolumn{2}{c}{74.9} & \multicolumn{2}{c}{74.9} & 90.2 &  & \multicolumn{2}{c}{20.6} \\
 & FoundYou$^\dagger$~\cite{trivigno2026foundyou} & SAM3 & \multicolumn{2}{c|}{70.3} & \multicolumn{2}{c}{84.1} & \multicolumn{2}{c}{59.8} & \multicolumn{2}{c}{\textbf{97.0}} & \multicolumn{2}{c}{20.0} & \multicolumn{2}{c}{81.4} & \multicolumn{2}{c}{88.3} & -- &  & \multicolumn{2}{c}{61.7} \\
 & FoundYou$^\dagger$ + DINOv3~\cite{trivigno2026foundyou,simeoni2025dinov3} & SAM3, DINOv3 & \multicolumn{2}{c|}{70.3} & \multicolumn{2}{c}{84.1} & \multicolumn{2}{c}{59.8} & \multicolumn{2}{c}{\textbf{97.0}} & \multicolumn{2}{c}{20.0} & \multicolumn{2}{c}{81.4} & \multicolumn{2}{c}{88.3} & -- &  & \multicolumn{2}{c}{61.7} \\
\cmidrule{2-21}
 & PerSAM~\cite{zhang2024persam} & SAM & \multicolumn{2}{c|}{40.4} & \multicolumn{2}{c}{32.1} & \multicolumn{2}{c}{16.5} & \multicolumn{2}{c}{87.2} & \multicolumn{2}{c}{12.2} & \multicolumn{2}{c}{67.5} & \multicolumn{2}{c}{62.3} & 87.2 &  & \multicolumn{2}{c}{\phantom{0}4.8} \\
 & PerSAM-F~\cite{zhang2024persam} & SAM & \multicolumn{2}{c|}{41.6} & \multicolumn{2}{c}{33.0} & \multicolumn{2}{c}{16.8} & \multicolumn{2}{c}{90.3} & \multicolumn{2}{c}{12.7} & \multicolumn{2}{c}{68.4} & \multicolumn{2}{c}{63.3} & 88.3 &  & \multicolumn{2}{c}{\phantom{0}6.2} \\
 & PDM~\cite{samuel2024whereswaldo} & SAM, SD & \multicolumn{2}{c|}{37.9} & \multicolumn{2}{c}{31.9} & \multicolumn{2}{c}{19.2} & \multicolumn{2}{c}{83.8} & \multicolumn{2}{c}{\phantom{0}5.8} & \multicolumn{2}{c}{62.9} & \multicolumn{2}{c}{55.1} & 77.6 &  & \multicolumn{2}{c}{\phantom{0}6.3} \\
 & RNS~\cite{aravanis2026retrievesegmentexamplesbridge} & SAM2, DINOv3 & \multicolumn{2}{c|}{44.5} & \multicolumn{2}{c}{39.7} & \multicolumn{2}{c}{53.4} & \multicolumn{2}{c}{73.1} & \multicolumn{2}{c}{17.1} & \multicolumn{2}{c}{68.6} & \multicolumn{2}{c}{51.6} & 71.2 &  & \multicolumn{2}{c}{\phantom{0}7.9} \\
 & CNOS~\cite{nguyen2023cnos} & SAM, DINOv2 & \multicolumn{2}{c|}{64.1} & \multicolumn{2}{c}{63.9} & \multicolumn{2}{c}{59.7} & \multicolumn{2}{c}{92.7} & \multicolumn{2}{c}{33.1} & \multicolumn{2}{c}{63.2} & \multicolumn{2}{c}{80.4} & 83.1 &  & \multicolumn{2}{c}{55.6} \\
 & INSID3~\cite{cuttano2026insid3} & DINOv3 & \multicolumn{2}{c|}{62.3} & \multicolumn{2}{c}{72.3} & \multicolumn{2}{c}{65.8} & \multicolumn{2}{c}{92.3} & \multicolumn{2}{c}{28.7} & \multicolumn{2}{c}{74.2} & \multicolumn{2}{c}{81.4} & 87.0 &  & \multicolumn{2}{c}{21.7} \\
 & FSS-SAM3~\cite{tsai2026fsssam3} & SAM3 & \multicolumn{2}{c|}{66.9} & \multicolumn{2}{c}{77.4} & \multicolumn{2}{c}{62.8} & \multicolumn{2}{c}{94.9} & \multicolumn{2}{c}{16.8} & \multicolumn{2}{c}{86.7} & \multicolumn{2}{c}{90.1} & 90.4 &  & \multicolumn{2}{c}{39.4} \\
 & Caption + SAM3~\cite{carion2025sam3segmentconcepts} & SAM3, GPT-6.1 & \multicolumn{2}{c|}{68.7} & \multicolumn{2}{c}{81.7} & \multicolumn{2}{c}{65.4} & \multicolumn{2}{c}{95.0} & \multicolumn{2}{c}{18.8} & \multicolumn{2}{c}{83.8} & \multicolumn{2}{c}{90.0} & 91.8 &  & \multicolumn{2}{c}{46.0} \\
 & Caption + SAM3~\cite{carion2025sam3segmentconcepts,qwen2025qwen3vl} & SAM3, Qwen3-VL & \multicolumn{2}{c|}{68.0} & \multicolumn{2}{c}{79.0} & \multicolumn{2}{c}{65.4} & \multicolumn{2}{c}{95.2} & \multicolumn{2}{c}{18.0} & \multicolumn{2}{c}{84.0} & \multicolumn{2}{c}{91.2} & 91.8 &  & \multicolumn{2}{c}{43.2} \\
 & SAM3 + Proposal Matching~\cite{carion2025sam3segmentconcepts,simeoni2025dinov3} & SAM3, DINOv3 & \multicolumn{2}{c|}{69.3} & \multicolumn{2}{c}{75.5} & \multicolumn{2}{c}{69.4} & \multicolumn{2}{c}{91.6} & \multicolumn{2}{c}{25.9} & \multicolumn{2}{c}{69.7} & \multicolumn{2}{c}{83.4} & 87.7 &  & \multicolumn{2}{c}{69.3} \\
\cmidrule{2-21}
 & \ours on G-DINO~\cite{liu2024groundingdino} & G-DINO, SAM & \multicolumn{2}{c|}{71.2} & \multicolumn{2}{c}{77.5} & \multicolumn{2}{c}{73.9} & \multicolumn{2}{c}{94.7} & \multicolumn{2}{c}{23.9} & \multicolumn{2}{c}{78.6} & \multicolumn{2}{c}{86.7} & 88.0 &  & \multicolumn{2}{c}{63.0} \\
 & \ours on G-DINO + DINOv3~\cite{simeoni2025dinov3} & G-DINO, SAM, DINOv3 & \multicolumn{2}{c|}{76.9} & \multicolumn{2}{c}{82.9} & \multicolumn{2}{c}{75.0} & \multicolumn{2}{c}{95.5} & \multicolumn{2}{c}{\underline{35.4}} & \multicolumn{2}{c}{80.9} & \multicolumn{2}{c}{90.8} & 90.0 &  & \multicolumn{2}{c}{\underline{77.5}} \\
\rowcolor{appletealL4} & \ours & SAM3 & \multicolumn{2}{c|}{\underline{78.7}} & \multicolumn{2}{c}{\underline{87.6}} & \multicolumn{2}{c}{\underline{80.0}} & \multicolumn{2}{c}{\underline{96.8}} & \multicolumn{2}{c}{34.9} & \multicolumn{2}{c}{\underline{87.9}} & \multicolumn{2}{c}{\underline{91.6}} & \underline{93.1} &  & \multicolumn{2}{c}{72.4} \\
\rowcolor{appletealL4} & \ours + DINOv3~\cite{simeoni2025dinov3} & SAM3, DINOv3 & \multicolumn{2}{c|}{\textbf{80.6}} & \multicolumn{2}{c}{\textbf{88.2}} & \multicolumn{2}{c}{\textbf{80.2}} & \multicolumn{2}{c}{\textbf{97.0}} & \multicolumn{2}{c}{\textbf{39.1}} & \multicolumn{2}{c}{\textbf{88.0}} & \multicolumn{2}{c}{\textbf{92.1}} & \textbf{93.5} &  & \multicolumn{2}{c}{\textbf{79.8}} \\
\midrule
mAP 1$\times$\,/\,5$\times$ & \multicolumn{2}{l}{\textit{Pre-training on annotated object identities}} & \multicolumn{2}{c|}{} \\
 & FoundYou~\cite{trivigno2026foundyou} & SAM2 small & 43.0 & 39.7 & 47.8 & 45.6 & 18.1 & 10.5 & 93.5 & 91.7 & 4.1 & 3.4 & 50.0 & 43.8 & 66.9 & 64.5 & 63.2 & 44.8 & 20.5 & 18.2 \\
 & FoundYou$^\dagger$~\cite{trivigno2026foundyou} & SAM3 & 57.5 & 56.0 & 75.5 & 74.9 & 42.9 & 39.7 & 96.1 & 93.1 & 6.7 & 6.1 & 60.8 & \underline{59.7} & 80.0 & 78.9 & -- & -- & 40.2 & 39.4 \\
 & FoundYou$^\dagger$ + DINOv3~\cite{trivigno2026foundyou,simeoni2025dinov3} & SAM3, DINOv3 & 59.2 & 58.3 & 76.0 & \underline{75.3} & 46.4 & 44.9 & \textbf{97.0} & \textbf{95.7} & 9.9 & 9.8 & 61.3 & 59.2 & 80.2 & 79.6 & -- & -- & 43.8 & 43.8 \\
\cmidrule{2-21}
 & PerSAM~\cite{zhang2024persam} & SAM & 22.4 & 13.6 & 14.7 & 6.3 & 7.8 & 4.1 & 69.1 & 48.0 & 3.4 & 1.8 & 21.6 & 10.1 & 39.1 & 24.7 & 46.2 & 19.2 & 1.0 & 0.3 \\
 & PerSAM-F~\cite{zhang2024persam} & SAM & 24.3 & 14.1 & 15.0 & 6.4 & 7.0 & 3.3 & 71.9 & 47.9 & 2.6 & 1.4 & 29.9 & 13.9 & 41.8 & 24.9 & 44.8 & 18.3 & 1.7 & 0.6 \\
 & PDM~\cite{samuel2024whereswaldo} & SAM, SD & 24.5 & 19.5 & 18.2 & 12.9 & 9.5 & 4.9 & 74.9 & 70.2 & 1.5 & 1.2 & 26.9 & 17.2 & 37.2 & 27.9 & 43.2 & 22.6 & 3.3 & 2.3 \\
 & RNS~\cite{aravanis2026retrievesegmentexamplesbridge} & SAM2, DINOv3 & 23.4 & 20.3 & 18.2 & 15.4 & 21.7 & 15.3 & 55.9 & 53.0 & 0.3 & 0.2 & 30.2 & 23.1 & 37.2 & 34.6 & 38.0 & 28.5 & 0.6 & 0.5 \\
 & CNOS~\cite{nguyen2023cnos} & SAM, DINOv2 & 48.2 & 41.8 & 47.9 & 40.4 & 34.1 & 25.5 & 89.7 & 86.4 & 27.9 & 24.7 & 29.8 & 20.8 & 52.9 & 41.6 & 62.0 & 51.6 & 55.1 & 53.3 \\
 & INSID3~\cite{cuttano2026insid3} & DINOv3 & 38.6 & 32.5 & 45.2 & 37.1 & 39.5 & 36.1 & 79.0 & 70.3 & 5.3 & 5.1 & 35.9 & 23.1 & 56.9 & 47.4 & 43.6 & 21.6 & 8.6 & 8.4 \\
 & FSS-SAM3~\cite{tsai2026fsssam3} & SAM3 & 46.5 & 30.0 & 46.4 & 21.6 & 51.0 & 36.4 & 76.2 & 55.1 & 14.0 & 9.1 & 60.8 & 43.9 & 54.7 & 34.0 & 47.3 & 18.3 & 22.3 & 10.2 \\
 & Caption + SAM3~\cite{carion2025sam3segmentconcepts} & SAM3, GPT-6.1 & 48.5 & 38.8 & 58.2 & 42.7 & 42.7 & 31.7 & 85.6 & 75.6 & 9.5 & 6.4 & 62.5 & 55.1 & 61.5 & 46.9 & 61.2 & 32.0 & 19.2 & 12.9 \\
 & Caption + SAM3~\cite{carion2025sam3segmentconcepts,qwen2025qwen3vl} & SAM3, Qwen3-VL & 48.6 & 39.0 & 55.6 & 40.2 & 39.4 & 28.1 & 86.1 & 75.3 & 11.2 & 7.7 & 63.3 & 56.0 & 67.6 & 54.5 & 61.5 & 34.0 & 17.3 & 11.3 \\
 & SAM3 + Proposal Matching~\cite{carion2025sam3segmentconcepts,simeoni2025dinov3} & SAM3, DINOv3 & 45.1 & 40.2 & 35.4 & 26.6 & 46.2 & 39.3 & 77.7 & 76.9 & 22.5 & 21.0 & 30.9 & 22.6 & 51.3 & 46.6 & 47.9 & 33.1 & 51.3 & 48.4 \\
\cmidrule{2-21}
 & \ours on G-DINO~\cite{liu2024groundingdino} & G-DINO, SAM & 55.1 & 39.0 & 63.7 & 47.9 & 55.8 & 43.8 & 83.2 & 61.0 & 17.8 & 9.3 & 48.0 & 29.5 & 70.9 & 55.2 & 60.6 & 32.7 & 46.1 & 26.1 \\
 & \ours on G-DINO + DINOv3~\cite{simeoni2025dinov3} & G-DINO, SAM, DINOv3 & 66.3 & \underline{62.3} & 71.2 & 67.5 & 57.5 & 50.5 & 95.1 & 93.1 & \underline{32.6} & \underline{30.0} & 57.3 & 50.4 & 78.7 & 74.4 & \underline{74.1} & \textbf{65.5} & \underline{72.0} & \textbf{70.2} \\
\rowcolor{appletealL4} & \ours & SAM3 & \underline{68.4} & 61.9 & \underline{78.6} & 72.6 & \underline{64.1} & \underline{56.0} & 92.2 & 86.3 & 29.1 & 23.7 & \underline{66.9} & 58.3 & \textbf{84.1} & \underline{80.7} & 67.0 & 41.7 & 63.9 & \underline{55.8} \\
\rowcolor{appletealL4} & \ours + DINOv3~\cite{simeoni2025dinov3} & SAM3, DINOv3 & \textbf{71.6} & \textbf{68.3} & \textbf{79.0} & \textbf{76.2} & \textbf{65.0} & \textbf{58.6} & \underline{96.4} & \underline{94.8} & \textbf{36.7} & \textbf{34.0} & \textbf{67.6} & \textbf{62.7} & \underline{84.0} & \textbf{81.8} & \textbf{75.2} & \underline{64.7} & \textbf{72.3} & \textbf{70.2} \\
\bottomrule
\end{tabular}%

\vspace{-4pt}
\caption{\textbf{One-shot personalized segmentation.}
We compare against methods with pre-training on annotated object identities (top) and without it (bottom), on seven datasets with one reference image per object, extending \autoref{tab:main}.
\textit{mIoU 0$\times$:} evaluated on positive test images only.
\textit{mAP 1$\times$/5$\times$:} mAP with 1 and 5 distractor images per positive image.
\textit{G-DINO:} Grounding DINO~\cite{liu2024groundingdino} using SAM~\cite{kirillov2023segment} to go from boxes to masks.
$^\dagger$: our re-implementation of FoundYou on SAM3, based on authors' code.
Best in bold, second best underlined.}
\vspace{-5pt}
\label{tab:main_full}
\end{table*}

\section{Additional Experimental Details}
\label{sec:supp_details}

\subsection{Datasets}
\label{sec:supp_datasets}
ILIAS provides no masks, so we annotate the object in its 1,232 query and 4,715 positive images of the 1,000 objects manually with the help of SAM~\cite{kirillov2023segment}.
For YCB-V and T-LESS, the references are rendered images of the synthetic physically-based training split of BOP~\cite{hodan2020bop}, in which the object is at least 80\% visible,
and the test images are the real annotated test scenes.
RoboTools provides real masked reference frames, but only boxes on its test scenes;
we turn each ground-truth box into a mask by prompting SAM3 with it.
T-LESS scenes hold several identical copies of a part, so its references and test images can contain several occurrences of the object, each one a separate ground-truth instance.
The $k\times$ test distractors of an object are retrieved from YFCC15M~\cite{thomee2016yfcc100m,radford2021learning}, the 14.8M-image subset of YFCC100M.
The query is the L2-normalised mean of the descriptors of all the references available for the object in the dataset, each cropped to the box of its mask.
We concatenate the global descriptors of DINOv2-L/14~\cite{oquab2024dinov2}, MetaCLIP-L/14~\cite{xu2024metaclip} and SigLIP-L/16~\cite{zhai2023siglip}, each L2-normalised so that a cosine in this space is the mean of the three per-space cosines.
We rank the pool by that cosine and add to the test images of the object the $k$ highest-ranked images per positive image it has.
ILIAS verified that its objects are absent from YFCC, no other dataset did, and the top ranked negatives of an object can show that specific object.
We therefore annotate for each object the last rank that still shows the object, and take the distractors from the rank below it.
These distractors come from a different pool, and are retrieved with different descriptors, than the training negatives of \ours (\autoref{sec:training_data}).

We also considered other datasets for the benchmark.
We exclude PerMIS~\cite{samuel2024whereswaldo}, because a significant portion of the objects in the dataset are persons and we do not want to support person re-identification for ethical reasons.
We also leave out further BOP datasets, such as TUD-L and LM-O~\cite{hodan2020bop}, to keep the benchmark diverse rather than focused on object pose datasets.

\subsection{Implementation}
\label{sec:supp_impl}
All implementation settings are fixed and work well across the diverse benchmark of \autoref{tab:main_full} and \autoref{tab:main}.
\ours uses SAM3~\cite{carion2025sam3segmentconcepts} in bfloat16 precision.
The prompt holds $N = 24$ prompt embeddings, each randomly initialized to the prompt embedding of a different entry of the vocabulary of $\psi$, drawn at random.
We optimize them for 300 iterations with AdamW~\cite{loshchilov2019adamw}, learning rate $10^{-2}$.
Let $E_t$ be the prompt embeddings after iteration $t$.
Inference uses their exponential moving average rather than $E_{300}$:
$\bar{E}_0 = 0$, $\bar{E}_t = 0.98\,\bar{E}_{t-1} + 0.02\,E_t$, and $E_\star = \bar{E}_{300} / (1 - 0.98^{300})$.
Each batch holds 8 training images of resolution $672 \times 672$, 6 positive and 2 negative.
A positive training image randomly rescales the reference, 
rotates it by a uniform angle about the object, places the center of the object at a uniform random point of the image and, in half of the positive training images, hides up to 40\% of the object behind a half-plane; the transformed reference is pasted on a negative image of resolution $672 \times 672$.
A negative training image applies the same random rescaling, rotation and translation to one of the selected negatives.
The loss weights are $\lambda_{\mathrm{pres}} = 5$ and $\lambda_{\mathrm{loc}} = 20$.
The smooth AP surrogate replaces $u(x)$ in \eqref{eq:ap} with $\sigma(x / 4)$.
The matching ranks the masks by $0.3\,\hat{y}_k + 0.7\,\mathrm{IoU}_k$ and marks as positive the top $C = 6$ that reach 0.4,
where $\mathrm{IoU}_k$ is the IoU between the predicted box of the $k$-th mask and the tightest box around the ground-truth mask.
The pool consists of 10M images sampled at random from the research-safe release of LAION-2B-en, the English subset of LAION-5B~\cite{schuhmann2022laion5b}.
The descriptors of the pool are patch tokens of DINOv3 ViT-L/16~\cite{simeoni2025dinov3} averaged over the image, and the reference object descriptor is the same tokens averaged over its mask;
$\mathbf{r}$ and $A$ in \eqref{eq:qp} are cosine similarities of these descriptors.
We select $m = 1000$ negatives out of the $R = 80{,}000$ highest-ranked pool images with $\lambda = 0.5$.
Test images are resized to $1008 \times 1008$ pixels.
For \ours + DINOv3, the confidence of every mask $s_k$ is multiplied by $\sigma(10\,(r_k - 0.8))$. To compute $r_k$, the test image is cropped to the tightest box around the predicted mask and the crop is resized to 448 pixels on its longer side; $r_k$ is the cosine similarity of the class tokens of DINOv3 ViT-L/16 for this crop and for the reference object cropped in the same way. Only the three most confident predicted masks are encoded and get their own $r_k$, and the rest take the lowest $r_k$ of these three.
Each seed draws the reference image of an object from the available, the initial prompt embeddings and the random augmentations.

\begin{figure}[t]
\centering
\begin{tikzpicture}
\begin{axis}[
  width=\linewidth, height=0.62\linewidth,
  xlabel={distractors per positive}, ylabel={mAP},
  xmode=log, log basis x=10,
  xtick={1,2,5,10,20,50,100}, xticklabels={1,2,5,10,20,50,100},
  xmin=0.8, xmax=130, ymin=30, ymax=71,
  grid=major, grid style={gray!25}, tick label style={font=\scriptsize}, label style={font=\small},
  every axis plot/.append style={line width=1pt, mark size=1.6pt},
  legend style={font=\scriptsize, draw=none, fill=none, at={(0.98,0.98)}, anchor=north east},
  legend columns=2, legend cell align=left,
]
\addplot[appletealD1, mark=*] coordinates {(1,58.91) (2,56.30) (5,52.01) (10,48.34) (20,44.65) (50,39.85) (100,36.30)};
\addplot[appletealL2, mark=*] coordinates {(1,63.25) (2,61.91) (5,59.77) (10,58.15) (20,56.57) (50,54.62) (100,53.27)};
\addplot[appleorangeD1, mark=square*] coordinates {(1,41.33) (2,40.90) (5,40.03) (10,39.15) (20,38.00) (50,36.28) (100,34.84)};
\addplot[appleorangeL2, mark=square*] coordinates {(1,44.00) (2,43.80) (5,43.42) (10,43.15) (20,42.83) (50,42.39) (100,42.09)};
\legend{\ours, \ours + DINOv3, FoundYou$^\dagger$, FoundYou$^\dagger$ + DINOv3}
\end{axis}
\end{tikzpicture}%
\vspace{-4pt}
\caption{\textbf{Number of distractors.} mAP as the number of distractors per positive test image grows from 1 to 100.
\textit{FoundYou$^\dagger$:} retrained by us on SAM3 (\autoref{tab:main_full}).
\textit{+ DINOv3:} used for both methods as described in \autoref{sec:supp_details};
Mean over ILIAS, YCB-V, T-LESS and RoboTools and three seeds.}
\label{fig:ilias_ladder}
\end{figure}
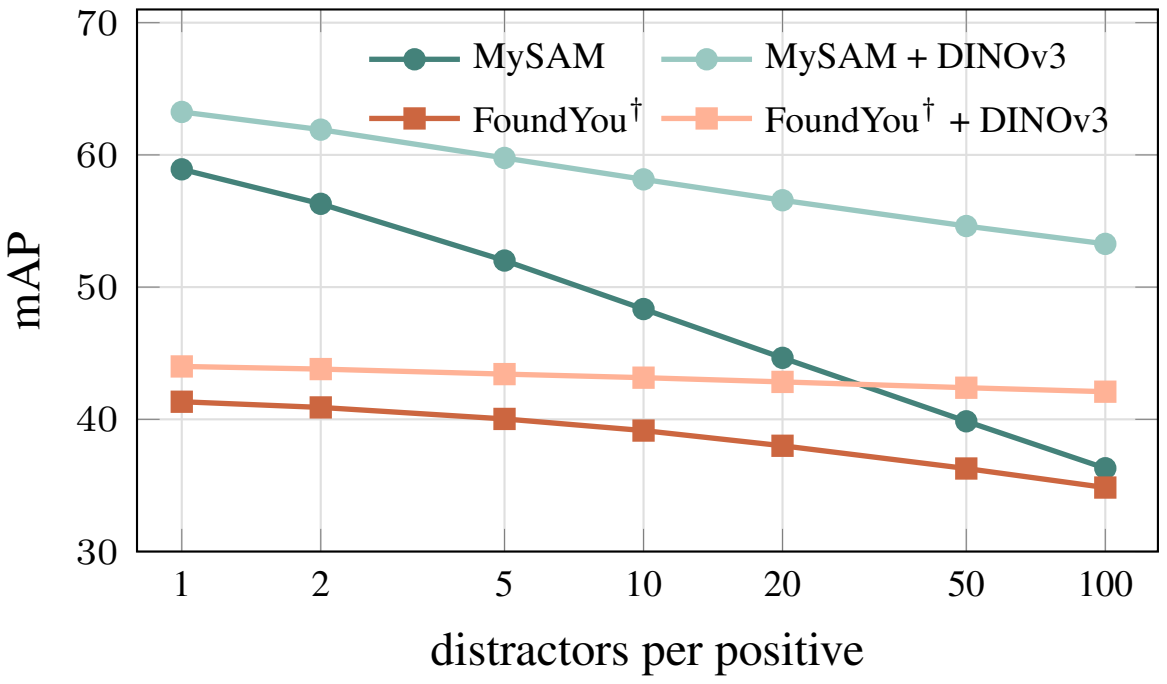

\begin{table}[t]
\vspace{-2.0pt}
\centering
\scriptsize
\setlength{\tabcolsep}{5pt}
\begin{tabular}{lr|ccc}
\toprule
Optimized & Params & mIoU 0$\times$ & mAP 1$\times$ & mAP 5$\times$ \\
\midrule
\rowcolor{appletealL4} \ours & 24.6k & \textbf{89.0} & \textbf{79.8} & \textbf{73.9} \\
Prompt tokens & 6.4k & 87.7 & 77.3 & 71.3 \\
LoRA $W_{q,k}$, last 6 & 197k & 78.5 & 67.7 & 59.0 \\
LoRA $W_{q,v}$, last 6 & 197k & 88.8 & 78.8 & 71.8 \\
LoRA $W_{q,k,v}$, last 6 & 295k & 88.8 & 78.2 & 70.9 \\
LoRA $W_{q,k,v,o}$, all 24 & 1.57M & 87.6 & 77.4 & 69.7 \\
\bottomrule
\end{tabular}%

\caption{\textbf{Parameter-efficient adaptation.}
\ours, which optimizes the prompt embeddings, against optimizing the prompt tokens at the output of the text encoder and LoRA of rank 8 in the text encoder.
\textit{Params:} trainable parameters per object.
\textit{LoRA:} on the attention projections of the last 6 or all 24 blocks; the prompt embeddings stay at their initialization.
Mean over ILIAS, YCB-V, PerSeg and PODS and three seeds; best in bold.}
\label{tab:peft}
\end{table}

\subsection{Grounding DINO}
\label{sec:supp_gdino}
For \ours on Grounding DINO (G-DINO), we optimize $N = 24$ prompt embeddings in the input space of the BERT text encoder of Grounding DINO Swin-B~\cite{liu2024groundingdino}, in the prompt ``[CLS] $\mathbf{v}_1 \dots \mathbf{v}_N$ . [SEP]''.
The localization score $\hat{y}_k$ of a mask is the sigmoid of the mean of the output logits for the $N$ prompt embeddings.
Grounding DINO has no presence score, so we drop $\mathcal{L}_{\mathrm{pres}}$ and the confidence $s_k$ is $\hat{y}_k$.
We add $\mathcal{L}_{\mathrm{loc}}$ on these localization scores with $\lambda_{\mathrm{loc}} = 20$.
The other losses and their weights follow Grounding DINO: focal loss with weight 2, L1 with 5, and GIoU with 2.
Everything else follows \ours, at Grounding DINO's input resolution.
At test time, the 100 highest-scoring boxes prompt SAM~\cite{kirillov2023segment} to get the corresponding masks.
\ours on G-DINO + DINOv3 follows the same recipe used for the SAM3 implementation.

\begin{figure}[t]
\centering
\begin{tikzpicture}
\begin{axis}[
  width=\linewidth, height=0.62\linewidth,
  xlabel={$\lambda$}, ylabel={mAP 5$\times$},
  xtick={0,0.25,0.5,0.75,1}, xticklabels={0,0.25,0.5,0.75,1},
  xmin=-0.05, xmax=1.05, ymin=70, ymax=74.5,
  grid=major, grid style={gray!25}, tick label style={font=\scriptsize}, label style={font=\small},
  every axis plot/.append style={line width=1pt, mark size=1.6pt},
  legend style={font=\small, draw=none, fill=none, at={(0.15,0.03)}, anchor=south west},
  legend cell align=left, legend columns=2,
]
\addplot[appleblue, mark=diamond*] coordinates {(0,71.91) (0.25,72.64) (0.5,73.96) (0.75,73.62) (1,72.99)};
\addplot[appleteal, mark=*] coordinates {(0,71.91) (0.25,73.40) (0.5,73.90) (0.75,73.09) (1,73.02)};
\addplot[appleorange, mark=square*] coordinates {(0,71.91) (0.25,73.19) (0.5,73.64) (0.75,72.58) (1,71.87)};
\addplot[applepurple, mark=triangle*] coordinates {(0,71.91) (0.25,73.11) (0.5,73.67) (0.75,71.57) (1,71.03)};
\legend{$R = 20$k, $R = 80$k, $R = 200$k, $R = 400$k}
\end{axis}
\end{tikzpicture}%
\vspace{-1pt}
\caption{\textbf{Hardness against redundancy.}
mAP 5$\times$ of \ours as the weight $\lambda$ in \cref{eq:qp} varies, for four numbers of candidates $R$ (\autoref{sec:training_data}).
\textit{$\lambda = 0$:} the top-$m$ of the ranking, the same for every $R$.
\textit{\ours default:} $\lambda = 0.5$, $R = 80$k.
Mean over ILIAS, YCB-V, PODS and PerSeg and three seeds.}
\label{fig:lambda_window}
\end{figure}
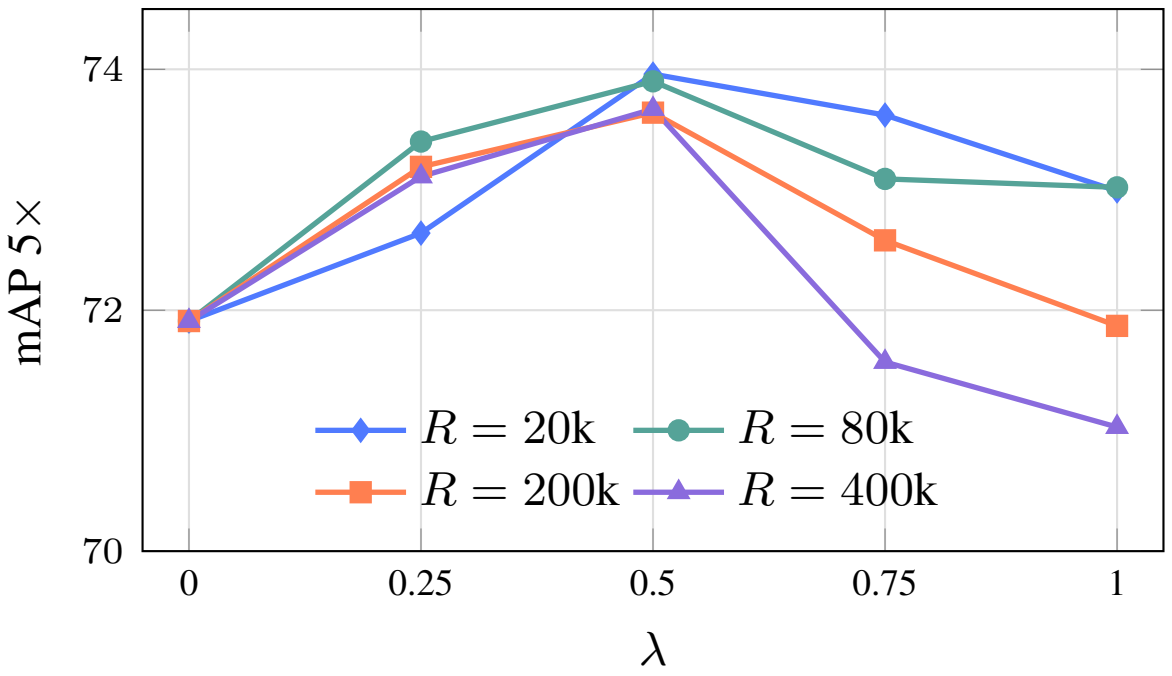

\begin{table}[t]
\centering
\vspace{1.0 pt}
\scriptsize
\setlength{\tabcolsep}{3pt}
\begin{tabular*}{\columnwidth}{@{\hspace{12pt}\extracolsep{\fill}}lccc@{\hspace{12pt}}}
\toprule
Pool & 1000 negatives & 100 negatives & 10 negatives \\
\midrule
10M & \cellcolor{appletealL4}\textbf{73.9} & 73.6 & 71.7 \\
1M & 73.2 & 73.1 & 71.3 \\
100k & 71.9 & 72.7 & 70.4 \\
\bottomrule
\end{tabular*}%

\caption{\textbf{Pool size and number of negative images.}
mAP 5$\times$ as we vary the size of the pool of training negatives (rows) and how many are mined (columns). Mean over ILIAS, YCB-V, PODS and PerSeg; best in bold.
\vspace{-3pt}}
\label{tab:abl_pool}
\end{table}

\subsection{Semantic-level Inversion}
\label{sec:supp_class}
For in-context semantic segmentation (\autoref{sec:class_level}), the reference mask counts as one region of the class, 
\ie we do not use instance annotations on any of the datasets. We optimize $N = 12$ prompt embeddings for 75 iterations.
Fewer prompt embeddings and iterations than those at the identity level are enough (\autoref{fig:iterations}):
inverting a semantic category does not require learning the details of one object, only a broad semantic concept.
Every training image is positive, as every test image of these benchmarks contains the class. 
We do not use rotation or occlusion in the training image transformations.
The negatives serve as background on positive training images.
Retrieval of semantic-level negatives is performed with the L2-normalized query $\mathbf{x}_c - 1.5\,\mathbf{x}_o$,
where $\mathbf{x}_c$, \ie the \emph{context term}, averages the patch tokens outside the reference mask with the pixels of the target semantic class blacked out and $\mathbf{x}_o$, \ie the \emph{object term}, 
is the descriptor of the pixels of the class cropped to the tightest box around the mask.
Thus the negatives match the context of the object while moving away from the class.
This steers the retrieval away from images containing the reference category.
The predicted mask comes from the semantic segmentation head of SAM3. The head does not receive extra supervision during the optimization.

\subsection{Personalized Segmentation Competitors}
\label{sec:supp_comp_pers}
Every method of \autoref{tab:main} and \autoref{tab:main_full} receives the same reference image, object mask and test images as \ours.
FoundYou~\cite{trivigno2026foundyou} adds adapters to a frozen SAM2 Hiera-S and stores the reference in the memory of the SAM2 tracker.
It is trained on UnED~\cite{ypsilantis2023uned}, which groups 2.8M images by object identity over eight domains, from landmarks and artworks to products, garments and species.
A retrieval head learns to accept other images of the reference object and to reject hard negatives of other objects;
we use it to score the single output mask.
FoundYou$^\dagger$ is the same recipe retrained by us with the authors' code on the SAM3 tracker.
\begin{figure}[t]
\vspace{-6pt}
\centering
\begin{tikzpicture}
\begin{groupplot}[
  group style={group size=1 by 2, vertical sep=1.6cm},
  width=\linewidth, height=0.5\linewidth,
  xlabel={seconds},
  grid=major, grid style={gray!25}, tick label style={font=\scriptsize}, label style={font=\small},
  title style={font=\small, yshift=-4pt},
  every axis plot/.append style={line width=1pt, mark size=2pt},
  legend style={font=\scriptsize, draw=none, fill=none, at={(0.98,0.03)}, anchor=south east},
  legend cell align=left,
  /tikz/lbl/.style={font=\fontsize{6}{7}\selectfont, inner sep=2pt},
]
\nextgroupplot[title={Identity}, ylabel={mAP 5$\times$},
  xmin=0, xmax=112, xtick={0,20,40,60,80,100}, ymin=66.5, ymax=78, ytick={68,70,72,74,76}]
\addplot[appletealD1, mark=*] coordinates {(16.07,68.65) (32.13,73.16) (48.20,74.33) (64.27,74.63) (80.33,74.80)};
\addplot[applepurple!70!black, mark=*] coordinates {(39.70,72.28) (48.20,74.33) (77.30,75.24) (102.50,75.95)};
\legend{iterations (672 res.), training res. (300 iter.)}
\node[lbl, text=appletealD1, below right] at (axis cs:16.07,68.65) {100};
\node[lbl, text=appletealD1, above left] at (axis cs:32.13,73.16) {200};
\node[lbl, text=appletealD1, above, yshift=3pt] at (axis cs:48.20,74.33) {300};
\node[lbl, text=appletealD1, below right] at (axis cs:64.27,74.63) {400};
\node[lbl, text=appletealD1, below, yshift=-3pt] at (axis cs:80.33,74.80) {500};
\node[lbl, text=applepurple!70!black, below right] at (axis cs:39.70,72.28) {504};
\node[lbl, text=applepurple!70!black, below right] at (axis cs:48.20,74.33) {672};
\node[lbl, text=applepurple!70!black, above, yshift=4pt] at (axis cs:77.30,75.04) {840};
\node[lbl, text=applepurple!70!black, above, yshift=3pt] at (axis cs:102.50,75.95) {1008};
\nextgroupplot[title={Semantic}, ylabel={mIoU},
  xmin=2, xmax=28.5, xtick={5,10,15,20,25}, ymin=63.5, ymax=65.45, ytick={64,64.5,65}]
\addplot[appletealD1, mark=*] coordinates {(4.02,64.27) (8.03,64.85) (12.05,64.96) (16.07,64.75)};
\addplot[applepurple!70!black, mark=*] coordinates {(9.93,63.79) (12.05,64.96) (19.33,65.04) (25.63,65.08)};
\legend{iterations (672 res.), training res. (75 iter.)}
\node[lbl, text=appletealD1, above left] at (axis cs:4.02,64.27) {25};
\node[lbl, text=appletealD1, above left] at (axis cs:8.03,64.85) {50};
\node[lbl, text=appletealD1, above left] at (axis cs:12.05,64.96) {75};
\node[lbl, text=appletealD1, below left] at (axis cs:16.07,64.75) {100};
\node[lbl, text=applepurple!70!black, below left] at (axis cs:9.93,63.79) {504};
\node[lbl, text=applepurple!70!black, below right, yshift=-2.5pt] at (axis cs:12.05,64.96) {672};
\node[lbl, text=applepurple!70!black, above, yshift=3pt] at (axis cs:19.33,65.04) {840};
\node[lbl, text=applepurple!70!black, above, yshift=3pt] at (axis cs:25.63,65.08) {1008};
\end{groupplot}
\end{tikzpicture}%
\caption{\textbf{Performance \vs inversion time} in seconds per object on one NVIDIA H200 GPU.
\textit{Iterations:} number of optimization iterations with $672 \times 672$ training resolution.
\textit{Training res.:} side of the square training images with the default number of iterations.
\textit{Time:} seconds needed to invert the visual prompt into prompt embeddings.
\textit{Top:} identity level, mAP 5$\times$, mean over YCB-V, PODS, and PerSeg (default 300 iterations).
\textit{Bottom:} semantic level, mIoU mean over COCO-20$^i$, SUIM, and ISIC (default 75 iterations).}
\label{fig:iterations}
\end{figure}
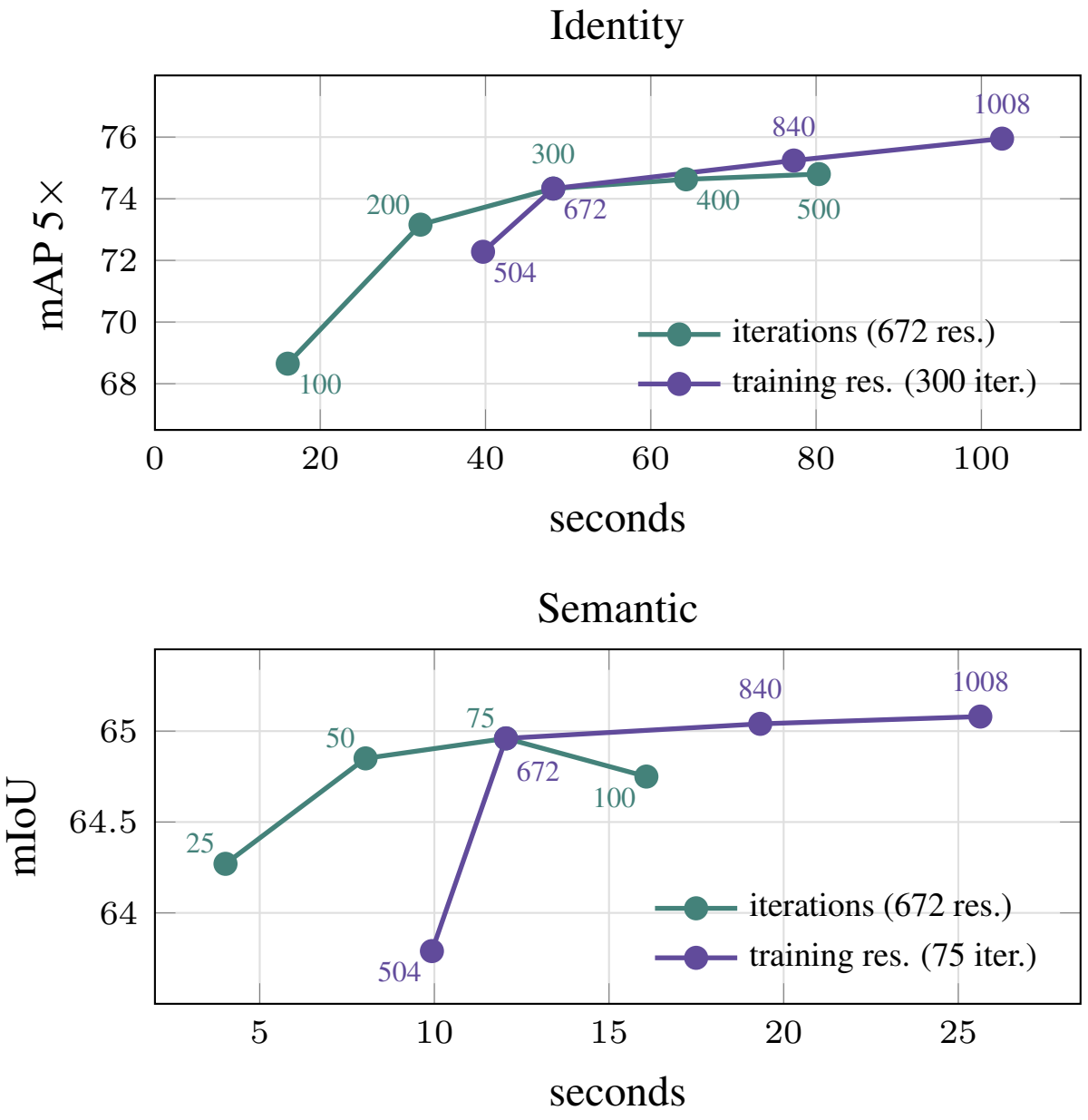
\begin{table}[t]
\centering
\scriptsize
\setlength{\tabcolsep}{5.5pt}
\begin{tabular}{llcccc}
\toprule
Pool & $\lambda$ & False (\%) & $\Delta$ mIoU 0$\times$ & $\Delta$ mAP 1$\times$ & $\Delta$ mAP 5$\times$ \\
\midrule
10M & 0 & 0.17 & $-$0.1 & $-$0.4 & $-$0.5 \\
\rowcolor{appletealL4} & 0.5 & 0.02 & $-$0.2 & $-$0.6 & $-$0.6 \\
\midrule
1M & 0 & 2.65 & $-$0.7 & $-$3.3 & $-$4.6 \\
 & 0.5 & 0.09 & +0.2 & $-$0.3 & $-$0.4 \\
\midrule
100k & 0 & 8.70 & $-$2.3 & $-$10.7 & $-$14.7 \\
 & 0.5 & 1.46 & $-$0.2 & $-$2.4 & $-$3.6 \\
\bottomrule
\end{tabular}%

\caption{\textbf{False negatives in the pool.}
Performance change of \ours when half of the object's test images are added to the pool of training negatives, with ($\lambda = 0.5$) and without ($\lambda = 0$) the redundancy term of \cref{eq:qp}. Three pool sizes.
\textit{False:} share of the added images among the 1000 selected negatives; with $\lambda = 0$, the top 1000 of the ranking.
Evaluated on the other half of test images; mean over YCB-V, T-LESS and RoboTools and three seeds.}
\label{tab:pollution}
\end{table}

\begin{table}[t]
\vspace{-2pt}
\centering
\scriptsize
\setlength{\tabcolsep}{9pt}
\begin{tabular}{lc|ccc}
\toprule
Method & Avg. & LVIS & COCO & ISIC \\
\midrule
\rowcolor{appletealL4} \ours & \textbf{62.1} & \textbf{50.7} & \textbf{68.6} & 66.8 \\
w/o context term & 61.6 & 50.2 & 68.0 & 66.5 \\
w/o object term & 60.3 & 48.0 & 65.1 & \textbf{67.9} \\
object as query & 55.7 & 42.3 & 57.4 & 67.4 \\
\midrule
w/o negatives & 60.1 & 48.5 & 65.9 & 65.8 \\
\bottomrule
\end{tabular}%

\vspace{-2pt}
\caption{\textbf{Negatives for in-context segmentation.}
\ours retrieves its training negatives with the query $\mathbf{x}_c - 1.5\,\mathbf{x}_o$ (\autoref{sec:supp_details}).
\textit{w/o context term:} query $-\mathbf{x}_o$.
\textit{w/o object term:} query $\mathbf{x}_c$.
\textit{object as query:} query $\mathbf{x}_o$.
\textit{w/o negatives:} no negatives in the training images.
mIoU on LVIS-92$^i$, COCO-20$^i$ and ISIC; best in bold.
\vspace{-8pt}
}
\label{tab:abl_incontext}
\end{table}
PerSAM~\cite{zhang2024persam} needs no training: it compares the features of the test image with those of the reference object in SAM ViT-H~\cite{kirillov2023segment} and prompts SAM with a point at the most similar patch location.
PerSAM-F additionally learns, on the reference alone, how to weight the three mask scales that SAM outputs;
we run their official code and, as they output no confidence, score their single mask with the cosine similarity at that patch location, rescaled to $[0,1]$.
PDM~\cite{samuel2024whereswaldo} localizes the object by matching the self-attention features of Stable Diffusion (SD) 1.4 at $512 \times 512$ between the reference and the inverted test image;
we run their official code and prompt PerSAM with the best-matching locations as positive points and the least similar one as negative, and score its single mask with the retrieval score of PDM, rescaled to $[0,1]$.
RNS~\cite{aravanis2026retrievesegmentexamplesbridge} pools the DINOv3 ViT-L/16 features of the reference inside and outside the object mask into an object and a background support vector,
and for each test image trains a linear classifier on them to label the regions of the SAM2.1 automatic mask generator;
we run its official code and predict the union of the regions labeled as the object in each test image, scored with the highest object probability among the regions.
INSID3~\cite{cuttano2026insid3}, an in-context segmenter, matches DINOv3 features of the reference and the test image without training;
we run its official code with ViT-L/16, and score its single mask with the mean cosine similarity between the DINOv3 features of the patches under the mask and the reference object, rescaled to $[0,1]$.
CNOS~\cite{nguyen2023cnos} segments every object of the test image with the automatic mask generator of SAM ViT-H and scores each mask by the cosine similarity of the DINOv2 ViT-L/14 class token~\cite{oquab2024dinov2} of its crop to templates of the object; we run its official code with the reference cropped to the mask being the single template.
The SAM3 baselines use the same checkpoint as \ours at $1008 \times 1008$, and score each mask with \eqref{eq:sam3_score} unless stated otherwise.
FSS-SAM3~\cite{tsai2026fsssam3} places the reference in the bottom 60\% of the canvas and the test image in the top 40\%, and its exemplar box encloses the annotated object in the reference. The predicted masks are the ones on the test image, each with its SAM3 confidence.
SAM3 + Proposal Matching obtains its object-agnostic masks with the text prompt ``visual'', and scores each by the cosine similarity between the mean descriptor of the patches under the mask and that of the reference object, rescaled to $[0,1]$.
Caption + SAM3 uses the fifth of the six levels of detail of \autoref{fig:tokens}, written by GPT-6.1 from the reference alone; in \autoref{tab:main_full}.
FoundYou, INSID3, PerSAM, PerSAM-F, PDM and RNS predict one mask per test image; CNOS and the SAM3-based methods predict many scored masks.
mIoU takes the union of masks with confidence above 0.5 on each test image. The exception is SAM3 + Proposal Matching, where it takes those above 0.85, the threshold that maximizes its average performance over the benchmark, so that this competitor is as strong as possible.
At 0$\times$, every test image contains the object, so an empty prediction is always wrong.
This would favor methods that always predict a mask over methods that keep only the masks above a confidence threshold.
For a fair comparison, whenever a method paints no mask on a test image, we take its most confident mask instead. We do this for every method.

\subsection{In-Context Segmentation Competitors}
\label{sec:supp_comp_incontext}
In \autoref{tab:incontext}, the numbers of SegIC~\cite{meng2024segic}, PerSAM, GF-SAM~\cite{zhang2024gfsam} and INSID3 are those reported by~\cite{cuttano2026insid3}.
We evaluate FoRIS~\cite{hu2026foris}, FSS-SAM3 and M2C~\cite{zhou2026m2c} on the same episodes, based on their official code.
FoRIS matches frozen DINOv3 ViT-L/16 features at $1024 \times 1024$ with an improved recipe compared to INSID3.
FSS-SAM3 stitches the reference and the test image as above and the exemplar box encloses the whole reference mask.
M2C fits an offset to the prompt embeddings of a text prompt of a frozen SAM3 with the loss of SAM3, from the reference alone and with its own settings;
as no class name is given, the text is initialized with ``visual''.
For these three methods and \ours, an empty prediction stays empty.

\section{Additional Experimental Results}
\label{sec:supp_results}

\subsection{Baselines}
\label{sec:supp_baselines}
\autoref{tab:main_full} extends \autoref{tab:main} with more baselines and variants.
The DINOv3 rescoring helps FoundYou$^\dagger$ too, by 1.7 mAP 1$\times$ and 2.3 mAP 5$\times$ on average, but it stays 12.4 and 10.0 below \ours + DINOv3.
PerSeg is the exception: there FoundYou$^\dagger$ + DINOv3 surpasses \ours + DINOv3 by 0.6 mAP 1$\times$ and 0.9 mAP 5$\times$, with the same 97.0 mIoU 0$\times$.

\subsection{Number of Distractors}
\label{sec:supp_distractors}
\autoref{fig:ilias_ladder} grows the number of distractors per positive test image from 1 to 100.
\ours + DINOv3 stays the best throughout, with 53.3 mAP at 100 distractors against 42.1 for FoundYou$^\dagger$ + DINOv3.
Without DINOv3, \ours loses more as distractors grow but stays above FoundYou$^\dagger$.

\subsection{Parameter-Efficient Adaptation}
\label{sec:supp_peft}
\autoref{tab:peft} compares the prompt embeddings that \ours optimizes with two other ways to optimize the frozen SAM3 for an object.
The first optimizes the prompt tokens $\psi(E)$ at the output of the text encoder instead of the input. The prompt tokens at the positions of $\mathbf{v}_1, \dots, \mathbf{v}_{24}$ and $\mathbf{e}_{\mathrm{eos}}$ are optimized, initialized with $\psi$ applied to the initial prompt of \ours.
The second is LoRA~\cite{hu2022lora} on the attention projections of $\psi$,
while the prompt embeddings stay at the initialization of \ours.
Every variant keeps the rest of the recipe of \ours apart from the learning rate which is tuned.
\ours performs best on every metric.
LoRA, with 8 to 64 times the parameters of \ours, reaches at most 71.8 mAP 5$\times$, against 73.9 for \ours.
Adapting only $W_q$ and $W_k$ fails, with 59.0 mAP 5$\times$: it only changes the attention between the randomly initialized prompt embeddings, so it cannot add the appearance of the object to the prompt.
Optimizing the prompt tokens reaches 87.7 mIoU 0$\times$ and 71.3 mAP 5$\times$, against 89.0 and 73.9 for \ours.

\subsection{Hardness against Redundancy}
\label{sec:supp_lambda}
\autoref{fig:lambda_window} extends \autoref{tab:abl_neg} of the main paper to more values of $\lambda$ and to other numbers of candidates $R$.
$\lambda = 0.5$ is the best trade-off for every $R$.
Fewer candidates need a larger $\lambda$: with $\lambda = 0.25$, $R = 20$k reaches 72.6, against 73.1 to 73.4 for larger $R$. When the redundancy term dominates, more candidates let the selection reach easier images, \ie images with lower similarity to the reference: with $\lambda = 1$, mAP 5$\times$ falls from 73.0 with $R = 20$k and 80k to 71.0 with $R = 400$k, below selecting by hardness only (71.9).

\subsection{Pool Size and Number of Negative Images}
\label{sec:supp_pool}
A larger pool offers harder and more diverse negatives (\autoref{tab:abl_pool}).
We perform an experiment with pools of size the 10M, 1M and 100k~\footnote{The numbers of candidates are $R = 80k$, $8k$ and $2k$ images, respectively, so that average hardness is roughly constant.} while we vary the number of negatives selected from them. Larger pools improve no matter the number of selected negatives, nevertheless, 1M seems enough. Moreover, 10 negatives are too few and not diverse enough to enforce generalization, while above 100 performance saturates. 

\subsection{Inversion Iterations and Training Resolution}
\label{sec:supp_iterations}
\autoref{fig:iterations} trades accuracy for inversion time by varying the number of optimization iterations or the resolution of the training images.
At the identity level, mAP 5$\times$ rises from 68.7 with 100 iterations (16\,s) to 74.3 with 300, the default (48\,s), and then saturates.
At the semantic level, fewer iterations suffice: mIoU peaks at 75, the default, with 65.0 in 12\,s, and 25 already reach 64.3 in 4\,s,
while a third of the default costs 5.7 mAP 5$\times$ at the identity level.
A semantic category is faster to learn than an object identity, since the text prompt space of SAM3 was trained mainly on semantic concepts.
However, training resolution of $672 \times 672$ or below compromises the performance: larger images change mIoU by at most 0.1, while $504 \times 504$ loses 1.2.

The cost of negative image retrieval and selection among the top ranked candidates is insignificant compared to optimization of the prompt embeddings thus not included. 

\subsection{Oracle Analysis of False Negatives in the Pool}
\label{sec:supp_pollution}
A web pool may contain images of the object itself, and since these are the most similar to the reference, the hardness term ranks them first and they become false negatives during training. We cannot identify such images in a real web pool, so we run an oracle experiment that injects known images of the object in the pool and measures how often they are selected and how much of this the redundancy term prevents.
We simulate this on YCB-V, T-LESS and RoboTools, datasets that contain many test images per object, by adding half of the test images of each object, to the pool. These images play the role of the "false negatives" in the pool. We then evaluate the performance and the percentage of false negatives in the selected negative images of \ours on the other half of the test images (\autoref{tab:pollution}).
With a big enough (10M) pool, the added images are "hidden" among similar web images: they are 0.17\% of the top 1000, and no evaluation metric changes by more than 0.6. Smaller pools surface them: with $\lambda = 0$, they are 2.65\% of the negatives with 1M images and 8.70\% with 100k, and mAP 5$\times$ drops by 4.6 and 14.7. \ours's redundancy term removes most of the false negatives in the selected 1000, since images that contain the same identity are similar to each other.
With 100k images, $\lambda = 0.5$ keeps 1.46\% of them and loses 3.6 mAP 5$\times$, against 14.7 with $\lambda = 0$. mIoU 0$\times$ changes by at most 2.3, so false negatives mainly harm recognition rather than segmentation.

\subsection{Negatives for In-Context Segmentation}
\label{sec:supp_incontext_negs}
\autoref{tab:abl_incontext} varies the query that retrieves the training negatives at the semantic level (\autoref{sec:class_level}).
Retrieving them by similarity to the object, as for personalized segmentation, fails clearly: mIoU drops by 6.4 on average and by 11.2 on COCO-20$^i$.
The images most similar to the object are largely instances of its class, and they become false negatives.
The negatives that make \ours a personalized segmenter thus break it as an in-context segmenter, which supports the choice of negatives as a granularity knob (\autoref{sec:intro}).
Both terms of our query matter.
Without the object term, the query can retrieve scenes that contain the class itself, and mIoU drops by 1.8;
without the context term, the negatives no longer share the surroundings of the class, and mIoU drops by 0.5, on all three datasets.
The mined negatives matter beyond the surroundings that the reference image already provides:
trained without negatives, \ours sees only the reference and its own background, and mIoU drops by 2.0 on all three datasets.

\subsection{Qualitative Results}
\label{sec:supp_qual}
\begin{figure*}[p]
\centering
\setlength{\tabcolsep}{0pt}
\renewcommand{\arraystretch}{0}
\newcommand{\qualVR}{\kern2pt\vrule width 0.8pt\kern2pt}
\newcommand{\qualVN}{\kern1.5pt}
\newcommand{\qualGap}{\rule[-1.5pt]{0pt}{1.5pt}}
\newlength{\qualcellw}\setlength{\qualcellw}{\dimexpr(\textwidth-10pt-9.6pt-7.5pt)/8\relax}
\newcommand{\qualcell}[1]{\includegraphics[width=\qualcellw]{figs/#1}}
\newcommand{\qualds}[1]{\rotatebox{90}{\makebox[\qualcellw]{\scriptsize #1}}\kern2pt}
\newcommand{\qualhead}[2]{\parbox[b]{\qualcellw}{\centering\scriptsize\textcolor{#1}{#2}\par\vspace{2pt}}}
\newcommand{\qualrow}[2]{\qualGap\qualds{#1} & \qualcell{figure12_column1_row#2.jpg} &\qualVR&
  \qualcell{figure12_column2_row#2.jpg} &\qualVN& \qualcell{figure12_column3_row#2.jpg} &\qualVN& \qualcell{figure12_column4_row#2.jpg} &\qualVN& \qualcell{figure12_column5_row#2.jpg} &\qualVR&
  \qualcell{figure12_column6_row#2.jpg} &\qualVN& \qualcell{figure12_column7_row#2.jpg} &\qualVN& \qualcell{figure12_column8_row#2.jpg} \\}
\begin{tabular}{cccccccccccccccc}
 & & & \multicolumn{7}{c}{\small Positive\vspace{3pt}} & & \multicolumn{5}{c}{\small Distractor\vspace{3pt}} \\
 & \qualhead{black}{Reference} & &
 \qualhead{black}{Test Image + GT} & & \qualhead{appletealD1}{\textbf{\ours}} & & \qualhead{appleblue}{FoundYou$^\dagger$} & & \qualhead{applepink}{CNOS} & &
 \qualhead{appletealD1}{\textbf{\ours}} & & \qualhead{appleblue}{FoundYou$^\dagger$} & & \qualhead{applepink}{CNOS} \\
\qualrow{ILIAS}{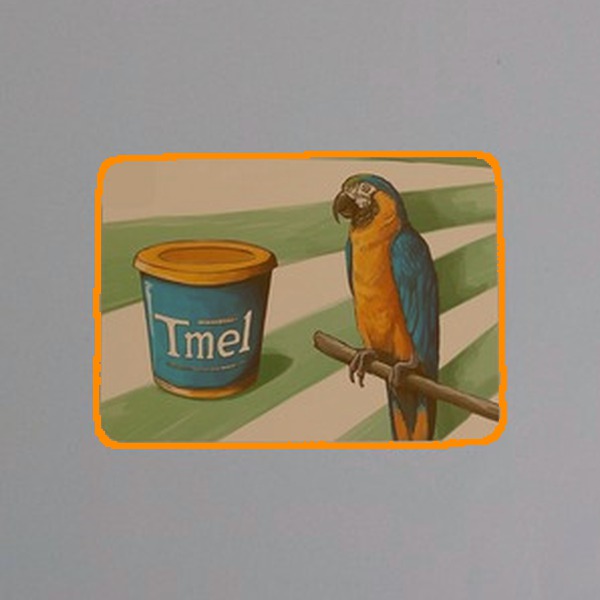}
\qualrow{ILIAS}{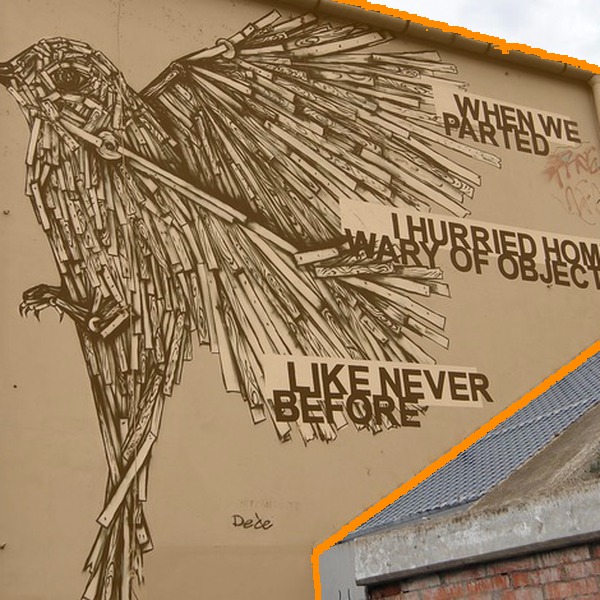}
\qualrow{RoboTools}{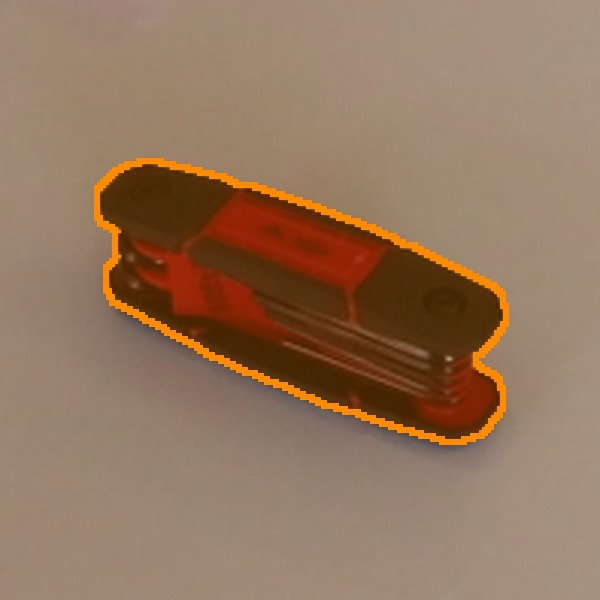}
\qualrow{RoboTools}{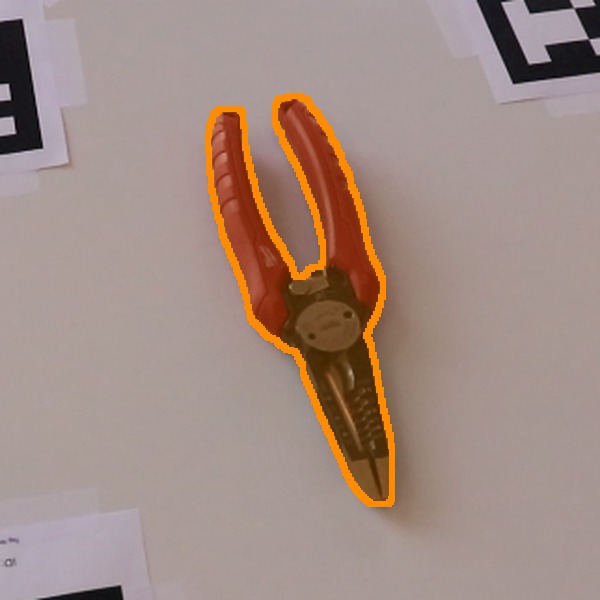}
\qualrow{YCB-V}{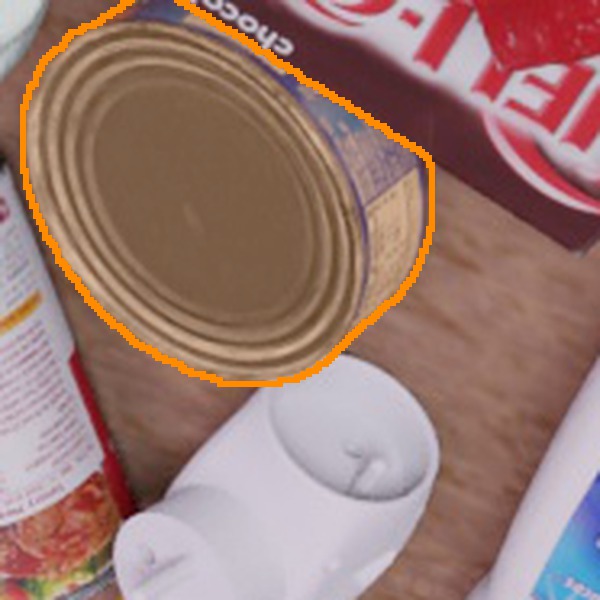}
\qualrow{T-LESS}{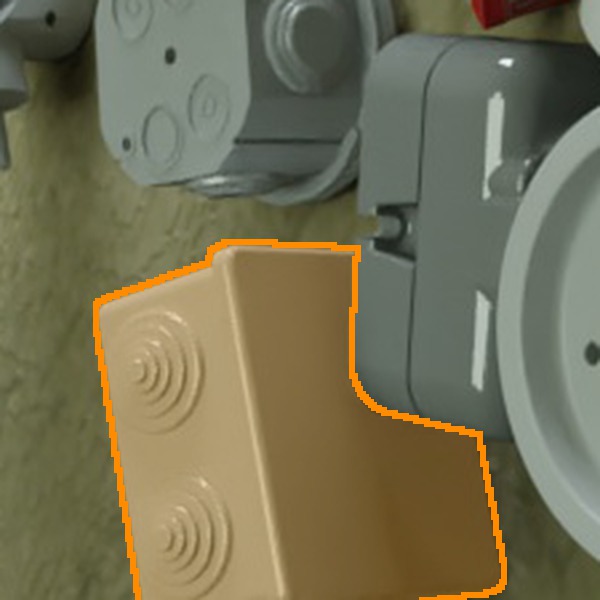}
\qualrow{PerSeg}{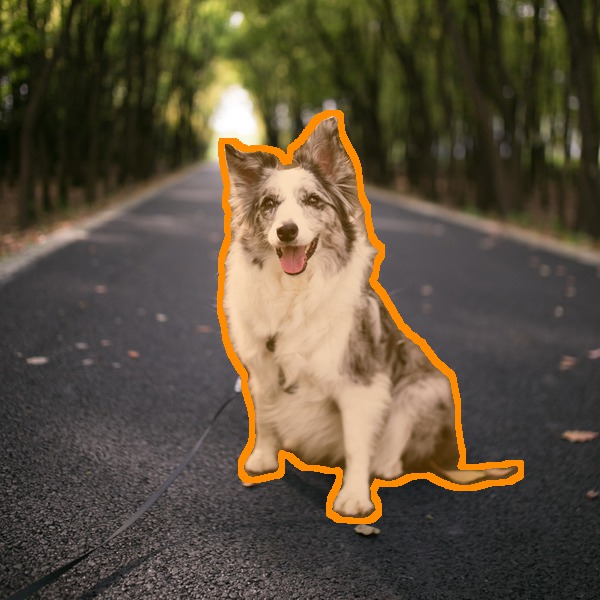}
\qualrow{PODS}{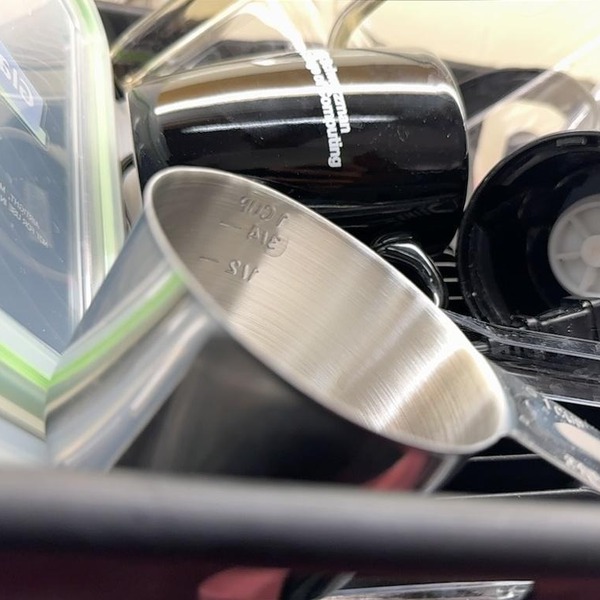}
\qualrow{DF2}{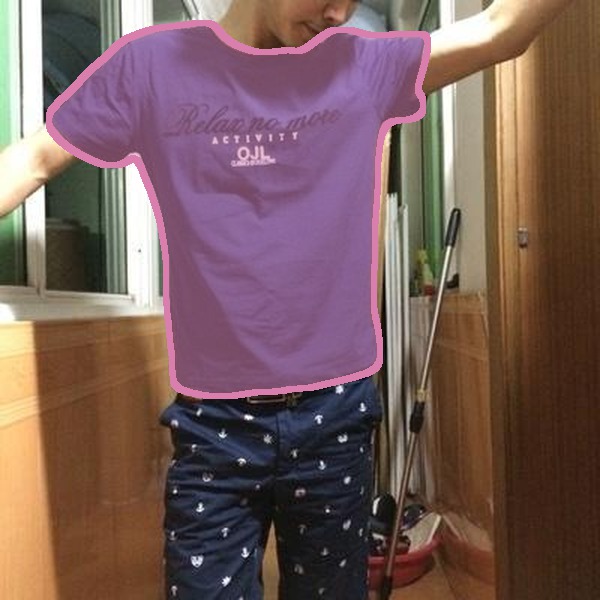}
\end{tabular}
\caption{\textbf{Qualitative results, personalized segmentation.} Predictions of \ours, FoundYou$^\dagger$ and CNOS for one object per row, with every mask of confidence above the threshold.
\textit{Reference:} the image and object mask that every method receives.
\textit{Positive:} a test image that shows the object, with its ground-truth mask.
\textit{Distractor:} a test image retrieved for the object that does not show it, so every mask on it is a false positive.
\textit{FoundYou$^\dagger$:} retrained by us on SAM3, as in \autoref{tab:main}.}
\label{fig:qualitative}
\end{figure*}

\autoref{fig:qualitative} shows one object of each benchmark with a positive test image and a distractor. \ours segments the object behind plastic (first row), severe viewpoint shift (second row), zoomed-out (rows three and four), in cluttered scenes (rows five, six, eight), finds both occurrences of the reference object on T-LESS (row six). Moreover, it stays silent on distractors of the same kind, on which the competitors fire.
FoundYou$^\dagger$ also scatters blocky fragments around its masks (rows one, two and five), artifacts of the adapters that change the features of the image encoder, whereas \ours leaves the features of SAM3 untouched.

\begin{figure*}[p]
\centering
\setlength{\tabcolsep}{0pt}
\renewcommand{\arraystretch}{0}
\newcommand{\qcVR}{\kern2pt\vrule width 0.8pt\kern2pt}
\newcommand{\qcVN}{\kern1.5pt}
\newcommand{\qcGap}{\rule[-1.5pt]{0pt}{1.5pt}}
\newlength{\qccellw}\setlength{\qccellw}{\dimexpr(\textwidth-10pt-4.8pt-9pt)/8\relax}
\newcommand{\qccell}[1]{\includegraphics[width=\qccellw]{figs/#1}}
\newcommand{\qcds}[1]{\rotatebox{90}{\makebox[\qccellw]{\scriptsize #1}}\kern2pt}
\newcommand{\qchead}[2]{\parbox[b]{\qccellw}{\centering\scriptsize\textcolor{#1}{#2}\par\vspace{2pt}}}
\newcommand{\qcrow}[2]{\qcGap\qcds{#1} & \qccell{figure13_column1_row#2.jpg} &\qcVR&
  \qccell{figure13_column2_row#2.jpg} &\qcVN& \qccell{figure13_column3_row#2.jpg} &\qcVN& \qccell{figure13_column4_row#2.jpg} &\qcVN& \qccell{figure13_column5_row#2.jpg} &\qcVN&
  \qccell{figure13_column6_row#2.jpg} &\qcVN& \qccell{figure13_column7_row#2.jpg} &\qcVN& \qccell{figure13_column8_row#2.jpg} \\}
\begin{tabular}{cccccccccccccccc}
 & \qchead{black}{Reference} & &
 \qchead{black}{Test Image + GT} & & \qchead{appletealD1}{\textbf{\ours}} & & \qchead{applepurple}{INSID3} & & \qchead{appleblue}{FoRIS$^\dagger$} & &
 \qchead{applepink}{FSS-SAM3$^\dagger$} & & \qchead{BrickRed}{M2C$^\dagger$} & & \qchead{OliveGreen}{PerSAM} \\
\qcrow{LVIS}{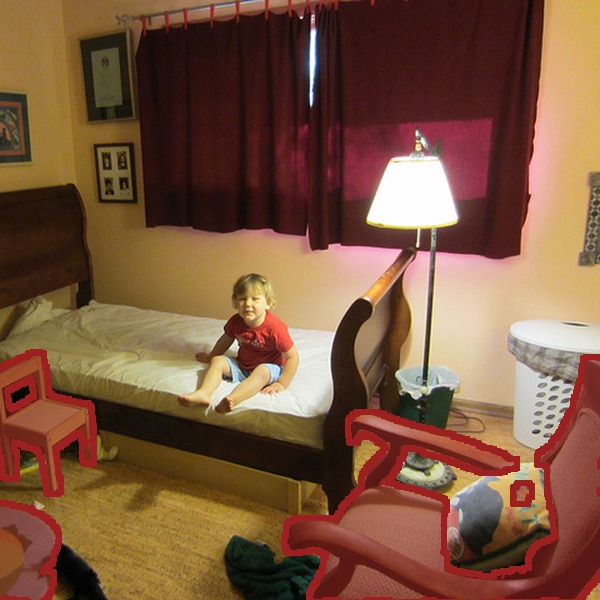}
\qcrow{LVIS}{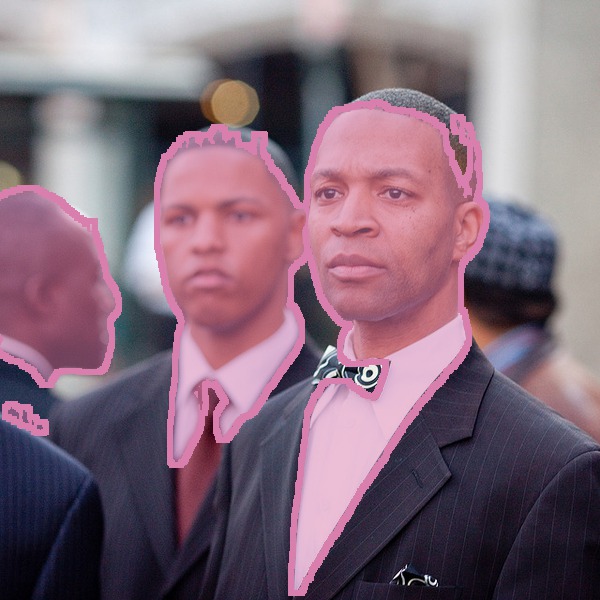}
\qcrow{COCO}{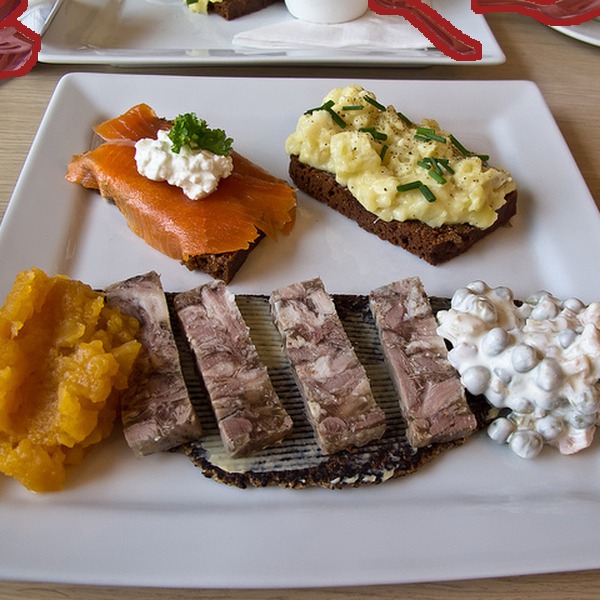}
\qcrow{COCO}{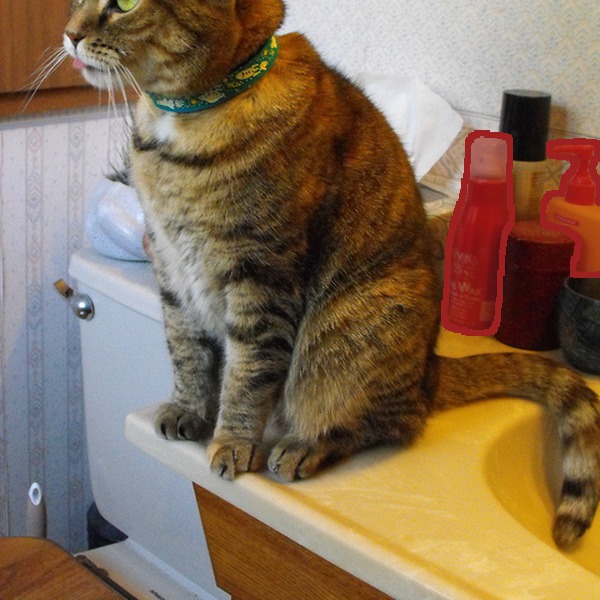}
\qcrow{ISIC}{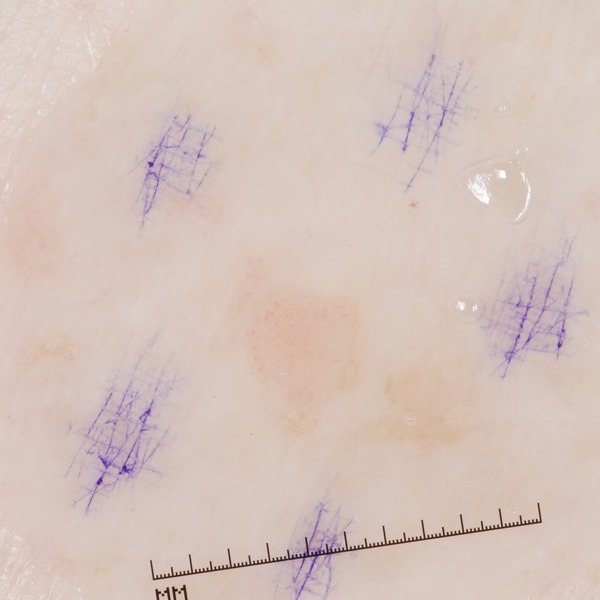}
\qcrow{SUIM}{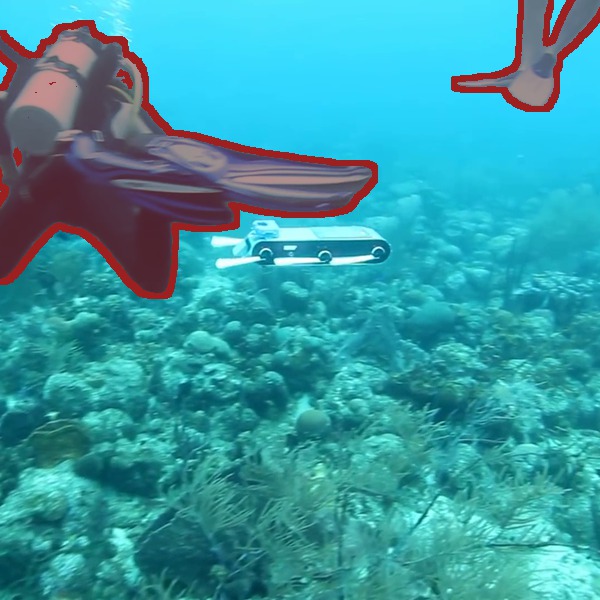}
\qcrow{iSAID}{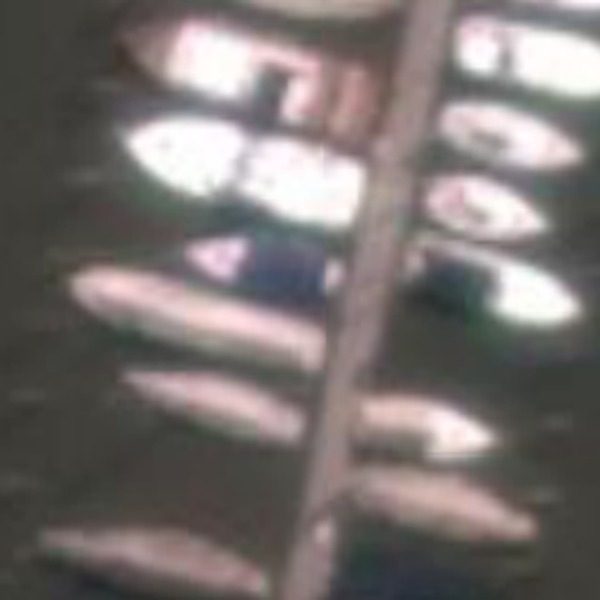}
\qcrow{Pascal}{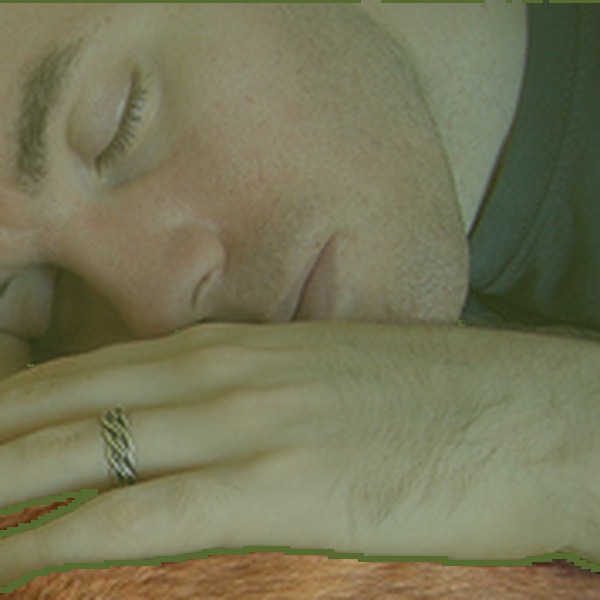}
\qcrow{PACO}{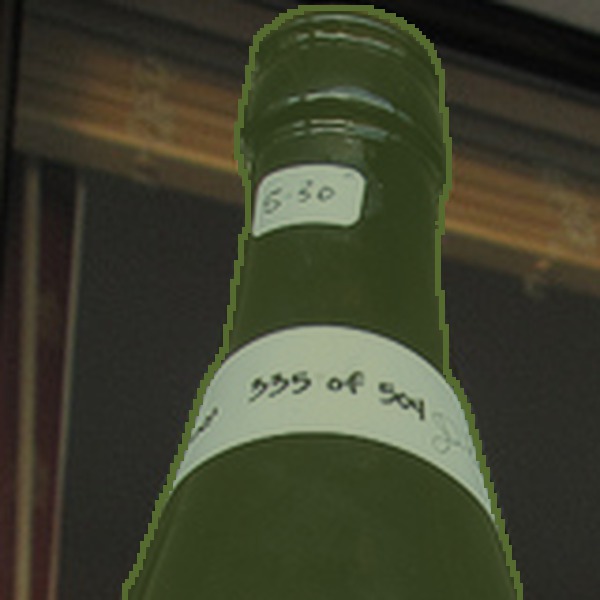}
\end{tabular}
\caption{\textbf{Qualitative results, in-context segmentation.}
Predictions of \ours and five competitors of \autoref{tab:incontext} for one episode per row.
\textit{Reference:} the reference image with the mask of the class.
\textit{Test Image + GT:} the test image with every region of the class.
\textit{Predictions:} the mask each method paints, as scored in \autoref{tab:incontext}; an image without overlay means an empty prediction.}
\label{fig:qualitative_cls}
\end{figure*}

\autoref{fig:qualitative_cls} shows the same for in-context segmentation, one episode of each benchmark of \autoref{tab:incontext} except Chest X-ray. \ours finds the class where the competitors segment a co-occurring object, such as the floor and chairs around a laundry hamper, the suit around a pocket handkerchief or the ships moored in a harbour, and at the part level it finds the neck of a person rather than the face.

\begin{figure*}[p]
\centering
\newlength{\qpc}\setlength{\qpc}{\dimexpr(\textwidth-66pt)/10\relax}
\newlength{\qprefw}\setlength{\qprefw}{\dimexpr2\qpc+1.5pt\relax}
\newlength{\qplw}\setlength{\qplw}{38pt}
\newcommand{\qpg}{\kern1.5pt}
\newcommand{\qpneg}[2]{\includegraphics[width=\qpc]{figs/#1.jpg}\llap{\makebox[\qpc][l]{\kern1pt\raisebox{1pt}{\setlength{\fboxsep}{0.7pt}\colorbox{black!60}{\textcolor{white}{\fontsize{4.6pt}{4.6pt}\selectfont #2}}}}}}
\newcommand{\qplab}[2]{\parbox[b][\qpc][c]{\qplw}{\centering\scriptsize$\lambda = #1$\\[2pt]{\fontsize{5pt}{6pt}\selectfont AP 5$\times$}\\[0.5pt]#2}}
\newcommand{\qpex}[6]{\hbox{\rotatebox{90}{\makebox[\qprefw]{\scriptsize #2}}\kern2pt%
  \includegraphics[width=\qprefw]{figs/#1.jpg}\kern3pt%
  \vbox{\hbox{\qplab#3\kern2pt#4}\kern1.5pt\hbox{\qplab#5\kern2pt#6}}}\par\vspace{5pt}}
\hbox{\kern8.5pt\makebox[\qprefw]{\scriptsize Reference}\kern3pt\makebox[\qplw]{}\kern2pt%
  \makebox[\dimexpr8\qpc+10.5pt\relax]{\scriptsize Training negatives}}\par\vspace{2pt}
\input{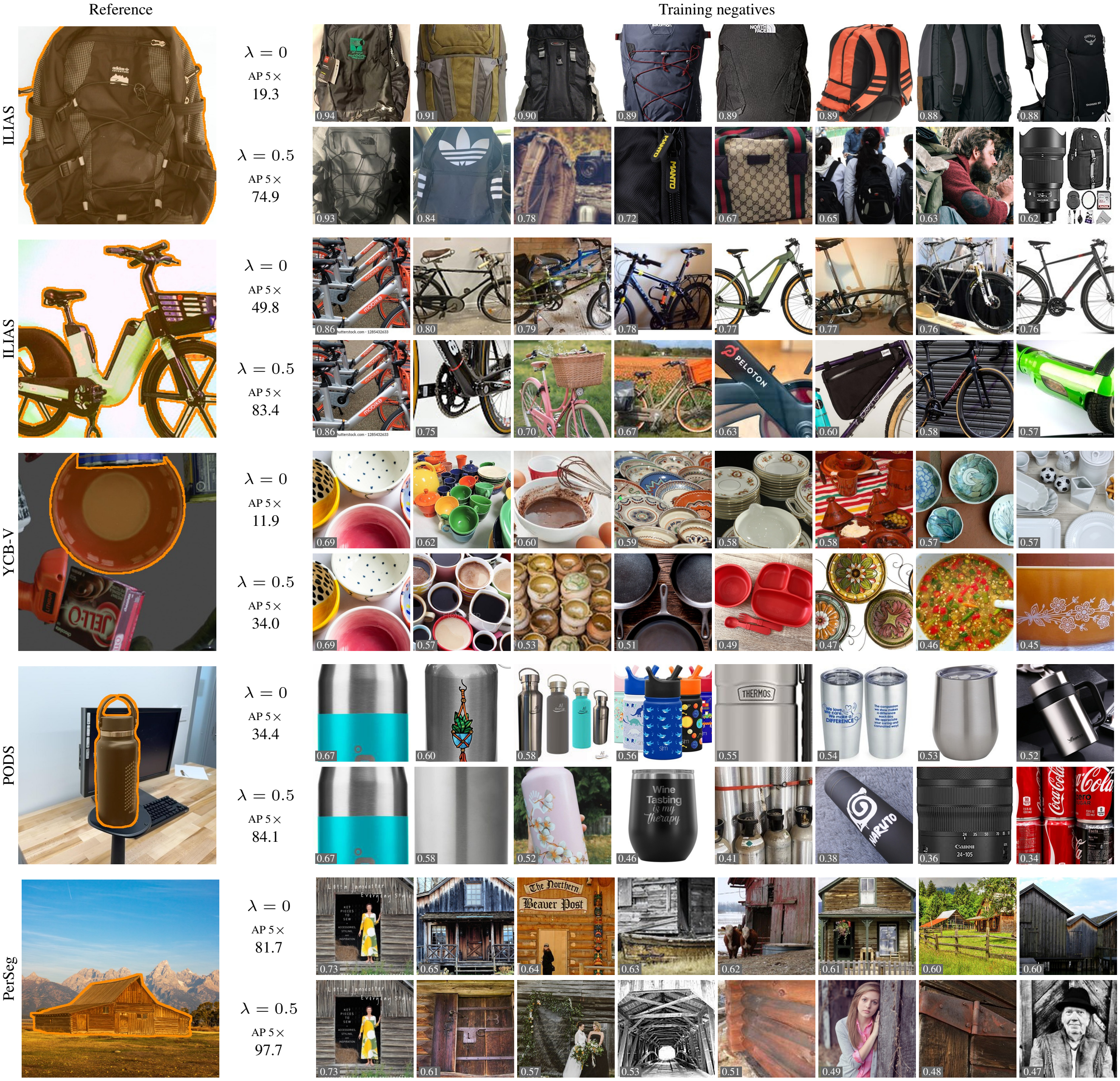}
\caption{\textbf{Negative selection with and without the redundancy term.}
Eight of the 1000 training negatives of five objects, selected with $\lambda = 0$, \ie the 1000 pool images most similar to the reference, and with $\lambda = 0.5$, the default, out of the $R = 80{,}000$ most similar, following \eqref{eq:qp}.
\textit{AP 5$\times$:} average precision of the object with 5$\times$ distractors using these negatives.}
\label{fig:qp_negatives}
\end{figure*}

\autoref{fig:qp_negatives} shows what the redundancy term of \eqref{eq:qp} changes in the training negatives and in the AP 5$\times$ of the object.
With $\lambda = 0$, the 1000 negatives of an object are dominated by one kind of image, such as backpacks, bicycles, bowls and plates, steel bottles or wooden cabins.
With $\lambda = 0.5$, they cover many kinds of similarity, such as a designer bag and people who carry backpacks, and a bike for exercise, a frame bag, and a hoverboard for the bicycle.
On these five objects, AP 5$\times$ rises by 16.0 to 55.6 points.

\section*{Ethics Statement}

\ours segments objects of a specific identity. Applied to humans, this capability amounts to person re-identification, which can enable the surveillance and tracking of individuals without their consent. Because of these ethical and societal implications, we deliberately exclude this task from our work and evaluation, and we explicitly oppose any application of \ours to the identification or tracking of people.

\section*{Acknowledgements}
\label{sec:ackn}
We would like to thank Naomi Kombol and Pavel \v{S}uma for their valuable comments on the manuscript,
and the authors of FoundYou~\cite{trivigno2026foundyou}, especially Gabriele Trivigno, for providing the FoundYou training code.

This work was supported by the Czech Technical University in Prague grant No. SGS26/074/OHK3/1T/13,
the EU Horizon Europe programme MSCA PF RAVIOLI (No. 101205297) and MSCA PF LUSt (No. 101154126),
and the GACR grant GA26-24228S.
We acknowledge VSB–Technical University of Ostrava, IT4Innovations National Supercomputing Center, Czech Republic,
for awarding the project OPEN-37-29 access to the LUMI supercomputer,
owned by the EuroHPC Joint Undertaking, hosted by CSC (Finland) and the LUMI consortium,
through the Ministry of Education, Youth and Sports of the Czech Republic via the e-INFRA CZ project (ID: 90254).
We acknowledge EuroHPC JU for awarding the projects  EHPC-DEV-2026D02-029 and EHPC-DEV-2026D11-041
access to the LUMI-G partition of LUMI, hosted by CSC (Finland).
The access to the computational infrastructure of the OP VVV funded project CZ.02.1.01/0.0/0.0/16\_019/0000765 ``Research Center for Informatics'' is also gratefully acknowledged.

{
    \small
    \bibliographystyle{ieeenat_fullname}
    \bibliography{main}

\begin{thebibliography}{60}
\providecommand{\natexlab}[1]{#1}
\providecommand{\url}[1]{\texttt{#1}}
\expandafter\ifx\csname urlstyle\endcsname\relax
  \providecommand{\doi}[1]{doi: #1}\else
  \providecommand{\doi}{doi: \begingroup \urlstyle{rm}\Url}\fi

\bibitem[Alaluf et~al.(2024)Alaluf, Richardson, Tulyakov, Aberman, and Cohen-Or]{alaluf2024myvlm}
Yuval Alaluf, Elad Richardson, Sergey Tulyakov, Kfir Aberman, and Daniel Cohen-Or.
\newblock {MyVLM}: Personalizing {VLMs} for user-specific queries.
\newblock In \emph{Proc. European Conf. Computer Vision (ECCV)}, 2024.

\bibitem[Aravanis et~al.(2026)Aravanis, Stojni{\'c}, Psomas, Komodakis, and Tolias]{aravanis2026retrievesegmentexamplesbridge}
Tilemachos Aravanis, Vladan Stojni{\'c}, Bill Psomas, Nikos Komodakis, and Giorgos Tolias.
\newblock Retrieve and segment: Are a few examples enough to bridge the supervision gap in open-vocabulary segmentation?
\newblock In \emph{Proc. IEEE/CVF Conf. Computer Vision and Pattern Recognition (CVPR)}, 2026.

\bibitem[Brown et~al.(2020)Brown, Xie, Kalogeiton, and Zisserman]{brown2020smoothap}
Andrew Brown, Weidi Xie, Vicky Kalogeiton, and Andrew Zisserman.
\newblock Smooth-{AP}: Smoothing the path towards large-scale image retrieval.
\newblock In \emph{Proc. European Conf. Computer Vision (ECCV)}, 2020.

\bibitem[Candemir et~al.(2014)Candemir, Jaeger, Palaniappan, Musco, Singh, Xue, Karargyris, Antani, Thoma, and McDonald]{candemir2014lung}
Sema Candemir, Stefan Jaeger, Kannappan Palaniappan, Jonathan~P. Musco, Rahul~K. Singh, Zhiyun Xue, Alexandros Karargyris, Sameer Antani, George Thoma, and Clement~J. McDonald.
\newblock Lung segmentation in chest radiographs using anatomical atlases with nonrigid registration.
\newblock \emph{IEEE Trans. Medical Imaging (TMI)}, 2014.

\bibitem[Carion et~al.(2020)Carion, Massa, Synnaeve, Usunier, Kirillov, and Zagoruyko]{carion2020detr}
Nicolas Carion, Francisco Massa, Gabriel Synnaeve, Nicolas Usunier, Alexander Kirillov, and Sergey Zagoruyko.
\newblock End-to-end object detection with transformers.
\newblock In \emph{Proc. European Conf. Computer Vision (ECCV)}, 2020.

\bibitem[Carion et~al.(2026)Carion, Gustafson, Hu, Debnath, Hu, Suris, Ryali, Alwala, Khedr, Huang, Lei, Ma, Guo, Kalla, Marks, Greer, Wang, Sun, R{\"a}dle, Afouras, Mavroudi, Xu, Wu, Zhou, Momeni, Hazra, Ding, Vaze, Porcher, Li, Li, Kamath, Cheng, Doll{\'a}r, Ravi, Saenko, Zhang, and Feichtenhofer]{carion2025sam3segmentconcepts}
Nicolas Carion, Laura Gustafson, Yuan-Ting Hu, Shoubhik Debnath, Ronghang Hu, Didac Suris, Chaitanya Ryali, Kalyan~Vasudev Alwala, Haitham Khedr, Andrew Huang, Jie Lei, Tengyu Ma, Baishan Guo, Arpit Kalla, Markus Marks, Joseph Greer, Meng Wang, Peize Sun, Roman R{\"a}dle, Triantafyllos Afouras, Effrosyni Mavroudi, Kai Xu, Tsung-Han Wu, Yu Zhou, Liliane Momeni, Rishi Hazra, Shuangrui Ding, Sagar Vaze, Fran{\c c}ois Porcher, Feng Li, Siyuan Li, Aishwarya Kamath, Ho~Kei Cheng, Piotr Doll{\'a}r, Nikhila Ravi, Kate Saenko, Pengchuan Zhang, and Christoph Feichtenhofer.
\newblock {SAM 3}: Segment anything with concepts.
\newblock In \emph{Proc. Int. Conf. Learning Representations (ICLR)}, 2026.

\bibitem[Chen et~al.(2018)Chen, Papandreou, Kokkinos, Murphy, and Yuille]{chen2018deeplab}
Liang-Chieh Chen, George Papandreou, Iasonas Kokkinos, Kevin Murphy, and Alan~L. Yuille.
\newblock {DeepLab}: Semantic image segmentation with deep convolutional nets, atrous convolution, and fully connected crfs.
\newblock \emph{IEEE Trans. Pattern Analysis and Machine Intelligence (TPAMI)}, 2018.

\bibitem[Codella et~al.(2019)Codella, Rotemberg, Tschandl, Celebi, Dusza, Gutman, Helba, Kalloo, Liopyris, Marchetti, Kittler, and Halpern]{codella2019isic}
Noel Codella, Veronica Rotemberg, Philipp Tschandl, M.~Emre Celebi, Stephen Dusza, David Gutman, Brian Helba, Aadi Kalloo, Konstantinos Liopyris, Michael Marchetti, Harald Kittler, and Allan Halpern.
\newblock Skin lesion analysis toward melanoma detection 2018: A challenge hosted by the international skin imaging collaboration ({ISIC}).
\newblock \emph{arXiv preprint arXiv:1902.03368}, 2019.

\bibitem[Cuttano et~al.(2026)Cuttano, Trivigno, Reich, Cremers, Masone, and Roth]{cuttano2026insid3}
Claudia Cuttano, Gabriele Trivigno, Christoph Reich, Daniel Cremers, Carlo Masone, and Stefan Roth.
\newblock {INSID3}: Training-free in-context segmentation with {DINOv3}.
\newblock In \emph{Proc. IEEE/CVF Conf. Computer Vision and Pattern Recognition (CVPR)}, 2026.

\bibitem[Gal et~al.(2023)Gal, Alaluf, Atzmon, Patashnik, Bermano, Chechik, and Cohen-Or]{gal2023textualinversion}
Rinon Gal, Yuval Alaluf, Yuval Atzmon, Or Patashnik, Amit~H. Bermano, Gal Chechik, and Daniel Cohen-Or.
\newblock An image is worth one word: Personalizing text-to-image generation using textual inversion.
\newblock In \emph{Proc. Int. Conf. Learning Representations (ICLR)}, 2023.

\bibitem[Ge et~al.(2019)Ge, Zhang, Wang, Tang, and Luo]{ge2019deepfashion2}
Yuying Ge, Ruimao Zhang, Xiaogang Wang, Xiaoou Tang, and Ping Luo.
\newblock {DeepFashion2}: A versatile benchmark for detection, pose estimation, segmentation and re-identification of clothing images.
\newblock In \emph{Proc. IEEE/CVF Conf. Computer Vision and Pattern Recognition (CVPR)}, 2019.

\bibitem[Gollapudi and Sharma(2009)]{gollapudi2009diversification}
Sreenivas Gollapudi and Aneesh Sharma.
\newblock An axiomatic approach for result diversification.
\newblock In \emph{Proc. Int. World Wide Web Conf. (WWW)}, 2009.

\bibitem[He et~al.(2017)He, Gkioxari, Doll{\'a}r, and Girshick]{he2017mask}
Kaiming He, Georgia Gkioxari, Piotr Doll{\'a}r, and Ross Girshick.
\newblock Mask {R-CNN}.
\newblock In \emph{Proc. IEEE Int. Conf. Computer Vision (ICCV)}, 2017.

\bibitem[Hoda{\v{n}} et~al.(2017)Hoda{\v{n}}, Haluza, Obdr{\v{z}}{\'a}lek, Matas, Lourakis, and Zabulis]{hodan2017tless}
Tom{\'a}{\v{s}} Hoda{\v{n}}, Pavel Haluza, {\v{S}}t{\v{e}}p{\'a}n Obdr{\v{z}}{\'a}lek, Ji{\v{r}}{\'i} Matas, Manolis Lourakis, and Xenophon Zabulis.
\newblock {T-LESS}: An {RGB-D} dataset for 6{D} pose estimation of texture-less objects.
\newblock In \emph{Proc. IEEE Winter Conf. Applications of Computer Vision (WACV)}, 2017.

\bibitem[Hoda{\v{n}} et~al.(2020)Hoda{\v{n}}, Sundermeyer, Drost, Labb{\'e}, Brachmann, Michel, Rother, and Matas]{hodan2020bop}
Tom{\'a}{\v{s}} Hoda{\v{n}}, Martin Sundermeyer, Bertram Drost, Yann Labb{\'e}, Eric Brachmann, Frank Michel, Carsten Rother, and Ji{\v{r}}{\'i} Matas.
\newblock {BOP} challenge 2020 on 6{D} object localization.
\newblock In \emph{Proc. European Conf. Computer Vision Workshops (ECCVW)}, 2020.

\bibitem[Hu et~al.(2022)Hu, Shen, Wallis, Allen-Zhu, Li, Wang, Wang, and Chen]{hu2022lora}
Edward~J. Hu, Yelong Shen, Phillip Wallis, Zeyuan Allen-Zhu, Yuanzhi Li, Shean Wang, Lu Wang, and Weizhu Chen.
\newblock {LoRA}: Low-rank adaptation of large language models.
\newblock In \emph{Proc. Int. Conf. Learning Representations (ICLR)}, 2022.

\bibitem[Hu et~al.(2026)Hu, Yin, Dou, Zhang, Wang, Hu, Hu, and Wang]{hu2026foris}
Ming Hu, Jianfu Yin, Mingyu Dou, Miaomiao Zhang, Yao Wang, Cong Hu, Bingliang Hu, and Quan Wang.
\newblock {FoRIS}: Progressive foreground refinement for training-free in-context segmentation.
\newblock \emph{arXiv preprint arXiv:2609.03384}, 2026.

\bibitem[Islam et~al.(2020)Islam, Edge, Xiao, Luo, Mehtaz, Morse, Enan, and Sattar]{islam2020suim}
Md~Jahidul Islam, Chelsey Edge, Yuyang Xiao, Peigen Luo, Muntaqim Mehtaz, Christopher Morse, Sadman~Sakib Enan, and Junaed Sattar.
\newblock Semantic segmentation of underwater imagery: Dataset and benchmark.
\newblock In \emph{Proc. IEEE/RSJ Int. Conf. Intelligent Robots and Systems (IROS)}, 2020.

\bibitem[Jaeger et~al.(2014)Jaeger, Karargyris, Candemir, Folio, Siegelman, Callaghan, Xue, Palaniappan, Singh, Antani, et~al.]{jaeger2014tuberculosis}
Stefan Jaeger, Alexandros Karargyris, Sema Candemir, Les Folio, Jenifer Siegelman, Fiona Callaghan, Zhiyun Xue, Kannappan Palaniappan, Rahul~K. Singh, Sameer Antani, et~al.
\newblock Automatic tuberculosis screening using chest radiographs.
\newblock \emph{IEEE Trans. Medical Imaging (TMI)}, 2014.

\bibitem[Kirillov et~al.(2019{\natexlab{a}})Kirillov, Girshick, He, and Doll{\'a}r]{kirillov2019panopticfpn}
Alexander Kirillov, Ross Girshick, Kaiming He, and Piotr Doll{\'a}r.
\newblock Panoptic feature pyramid networks.
\newblock In \emph{Proc. IEEE/CVF Conf. Computer Vision and Pattern Recognition (CVPR)}, 2019{\natexlab{a}}.

\bibitem[Kirillov et~al.(2019{\natexlab{b}})Kirillov, He, Girshick, Rother, and Doll{\'a}r]{kirillov2019panoptic}
Alexander Kirillov, Kaiming He, Ross Girshick, Carsten Rother, and Piotr Doll{\'a}r.
\newblock Panoptic segmentation.
\newblock In \emph{Proc. IEEE/CVF Conf. Computer Vision and Pattern Recognition (CVPR)}, 2019{\natexlab{b}}.

\bibitem[Kirillov et~al.(2023)Kirillov, Mintun, Ravi, Mao, Rolland, Gustafson, Xiao, Whitehead, Berg, Lo, Doll{\'a}r, and Girshick]{kirillov2023segment}
Alexander Kirillov, Eric Mintun, Nikhila Ravi, Hanzi Mao, Chloe Rolland, Laura Gustafson, Tete Xiao, Spencer Whitehead, Alexander~C. Berg, Wan-Yen Lo, Piotr Doll{\'a}r, and Ross Girshick.
\newblock Segment anything.
\newblock In \emph{Proc. IEEE/CVF Int. Conf. Computer Vision (ICCV)}, 2023.

\bibitem[Kordopatis-Zilos et~al.(2025)Kordopatis-Zilos, Stojni{\'c}, Manko, {\v S}uma, Ypsilantis, Efthymiadis, Laskar, Matas, Chum, and Tolias]{kordopatiszilos2025ilias}
Giorgos Kordopatis-Zilos, Vladan Stojni{\'c}, Anna Manko, Pavel {\v S}uma, Nikolaos-Antonios Ypsilantis, Nikos Efthymiadis, Zakaria Laskar, Ji{\v r}{\'\i} Matas, Ond{\v r}ej Chum, and Giorgos Tolias.
\newblock {ILIAS}: Instance-level image retrieval at scale.
\newblock In \emph{Proc. IEEE/CVF Conf. Computer Vision and Pattern Recognition (CVPR)}, 2025.

\bibitem[Kumari et~al.(2023)Kumari, Zhang, Zhang, Shechtman, and Zhu]{kumari2023customdiffusion}
Nupur Kumari, Bingliang Zhang, Richard Zhang, Eli Shechtman, and Jun-Yan Zhu.
\newblock Multi-concept customization of text-to-image diffusion.
\newblock In \emph{Proc. IEEE/CVF Conf. Computer Vision and Pattern Recognition (CVPR)}, 2023.

\bibitem[Lester et~al.(2021)Lester, Al-Rfou, and Constant]{lester2021prompttuning}
Brian Lester, Rami Al-Rfou, and Noah Constant.
\newblock The power of scale for parameter-efficient prompt tuning.
\newblock In \emph{Proc. Conf. Empirical Methods in Natural Language Processing (EMNLP)}, 2021.

\bibitem[Li et~al.(2023)Li, Wang, Hu, Wang, and Scherer]{li2023voxdet}
Bowen Li, Jiashun Wang, Yaoyu Hu, Chen Wang, and Sebastian Scherer.
\newblock {VoxDet}: Voxel learning for novel instance detection.
\newblock In \emph{Advances in Neural Information Processing Systems (NeurIPS)}, 2023.

\bibitem[Lin et~al.(2014)Lin, Maire, Belongie, Hays, Perona, Ramanan, Doll{\'a}r, and Zitnick]{lin2014coco}
Tsung-Yi Lin, Michael Maire, Serge Belongie, James Hays, Pietro Perona, Deva Ramanan, Piotr Doll{\'a}r, and C.~Lawrence Zitnick.
\newblock Microsoft {COCO}: Common objects in context.
\newblock In \emph{Proc. European Conf. Computer Vision (ECCV)}, 2014.

\bibitem[Lin et~al.(2017)Lin, Goyal, Girshick, He, and Doll{\'a}r]{lin2017focal}
Tsung-Yi Lin, Priya Goyal, Ross Girshick, Kaiming He, and Piotr Doll{\'a}r.
\newblock Focal loss for dense object detection.
\newblock In \emph{Proc. IEEE Int. Conf. Computer Vision (ICCV)}, 2017.

\bibitem[Liu et~al.(2024{\natexlab{a}})Liu, Zeng, Ren, Li, Zhang, Yang, Jiang, Li, Yang, Su, Zhu, and Zhang]{liu2024groundingdino}
Shilong Liu, Zhaoyang Zeng, Tianhe Ren, Feng Li, Hao Zhang, Jie Yang, Qing Jiang, Chunyuan Li, Jianwei Yang, Hang Su, Jun Zhu, and Lei Zhang.
\newblock {Grounding DINO}: Marrying {DINO} with grounded pre-training for open-set object detection.
\newblock In \emph{Proc. European Conf. Computer Vision (ECCV)}, 2024{\natexlab{a}}.

\bibitem[Liu et~al.(2024{\natexlab{b}})Liu, Zhu, Li, Chen, Wang, and Shen]{liu2024matcher}
Yang Liu, Muzhi Zhu, Hengtao Li, Hao Chen, Xinlong Wang, and Chunhua Shen.
\newblock Matcher: Segment anything with one shot using all-purpose feature matching.
\newblock In \emph{Proc. Int. Conf. Learning Representations (ICLR)}, 2024{\natexlab{b}}.

\bibitem[Long et~al.(2015)Long, Shelhamer, and Darrell]{long2015fully}
Jonathan Long, Evan Shelhamer, and Trevor Darrell.
\newblock Fully convolutional networks for semantic segmentation.
\newblock In \emph{Proc. IEEE Conf. Computer Vision and Pattern Recognition (CVPR)}, 2015.

\bibitem[Loshchilov and Hutter(2019)]{loshchilov2019adamw}
Ilya Loshchilov and Frank Hutter.
\newblock Decoupled weight decay regularization.
\newblock In \emph{Proc. Int. Conf. Learning Representations (ICLR)}, 2019.

\bibitem[Meng et~al.(2024)Meng, Lan, Li, Alvarez, Wu, and Jiang]{meng2024segic}
Lingchen Meng, Shiyi Lan, Hengduo Li, Jose~M. Alvarez, Zuxuan Wu, and Yu-Gang Jiang.
\newblock {SEGIC}: Unleashing the emergent correspondence for in-context segmentation.
\newblock In \emph{Proc. European Conf. Computer Vision (ECCV)}, 2024.

\bibitem[Milletari et~al.(2016)Milletari, Navab, and Ahmadi]{milletari2016vnet}
Fausto Milletari, Nassir Navab, and Seyed-Ahmad Ahmadi.
\newblock {V-Net}: Fully convolutional neural networks for volumetric medical image segmentation.
\newblock In \emph{Proc. Int. Conf. 3D Vision (3DV)}, 2016.

\bibitem[Nguyen and Todorovic(2019)]{nguyen2019fwb}
Khoi Nguyen and Sinisa Todorovic.
\newblock Feature weighting and boosting for few-shot segmentation.
\newblock In \emph{Proc. IEEE/CVF Int. Conf. Computer Vision (ICCV)}, 2019.

\bibitem[Nguyen et~al.(2024)Nguyen, Liu, Li, Cai, Ojha, and Lee]{nguyen2024yollava}
Thao Nguyen, Haotian Liu, Yuheng Li, Mu Cai, Utkarsh Ojha, and Yong~Jae Lee.
\newblock Yo'{LLaVA}: Your personalized language and vision assistant.
\newblock In \emph{Advances in Neural Information Processing Systems (NeurIPS)}, 2024.

\bibitem[Nguyen et~al.(2023)Nguyen, Groueix, Ponimatkin, Lepetit, and Hoda{\v{n}}]{nguyen2023cnos}
Van~Nguyen Nguyen, Thibault Groueix, Georgy Ponimatkin, Vincent Lepetit, and Tom{\'a}{\v{s}} Hoda{\v{n}}.
\newblock {CNOS}: A strong baseline for {CAD}-based novel object segmentation.
\newblock In \emph{Proc. IEEE/CVF Int. Conf. Computer Vision Workshops (ICCVW)}, 2023.

\bibitem[Oquab et~al.(2024)Oquab, Darcet, Moutakanni, Vo, Szafraniec, Khalidov, Fernandez, Haziza, Massa, El-Nouby, et~al.]{oquab2024dinov2}
Maxime Oquab, Timoth{\'e}e Darcet, Th{\'e}o Moutakanni, Huy Vo, Marc Szafraniec, Vasil Khalidov, Pierre Fernandez, Daniel Haziza, Francisco Massa, Alaaeldin El-Nouby, et~al.
\newblock {DINOv2}: Learning robust visual features without supervision.
\newblock \emph{Transactions on Machine Learning Research (TMLR)}, 2024.

\bibitem[Psomas et~al.(2025)Psomas, Retsinas, Efthymiadis, Filntisis, Avrithis, Maragos, Chum, and Tolias]{psomas2025instancelevelcomposedimageretrieval}
Bill Psomas, George Retsinas, Nikos Efthymiadis, Panagiotis Filntisis, Yannis Avrithis, Petros Maragos, Ond{\v r}ej Chum, and Giorgos Tolias.
\newblock Instance-level composed image retrieval.
\newblock In \emph{Advances in Neural Information Processing Systems (NeurIPS)}, 2025.

\bibitem[{Qwen Team}(2025)]{qwen2025qwen3vl}
{Qwen Team}.
\newblock Qwen3-vl technical report.
\newblock \emph{arXiv preprint arXiv:2511.21631}, 2025.

\bibitem[Radford et~al.(2021)Radford, Kim, Hallacy, Ramesh, Goh, Agarwal, Sastry, Askell, Mishkin, Clark, Krueger, and Sutskever]{radford2021learning}
Alec Radford, Jong~Wook Kim, Chris Hallacy, Aditya Ramesh, Gabriel Goh, Sandhini Agarwal, Girish Sastry, Amanda Askell, Pamela Mishkin, Jack Clark, Gretchen Krueger, and Ilya Sutskever.
\newblock Learning transferable visual models from natural language supervision.
\newblock In \emph{Proc. 38th Int. Conf. Machine Learning (ICML)}, 2021.

\bibitem[Ravi et~al.(2024)Ravi, Gabeur, Hu, Hu, Ryali, Ma, Khedr, R{\"a}dle, Rolland, Gustafson, Mintun, Pan, Alwala, Carion, Wu, Girshick, Doll{\'a}r, and Feichtenhofer]{ravi2024sam2}
Nikhila Ravi, Valentin Gabeur, Yuan-Ting Hu, Ronghang Hu, Chaitanya Ryali, Tengyu Ma, Haitham Khedr, Roman R{\"a}dle, Chloe Rolland, Laura Gustafson, Eric Mintun, Junting Pan, Kalyan~Vasudev Alwala, Nicolas Carion, Chao-Yuan Wu, Ross Girshick, Piotr Doll{\'a}r, and Christoph Feichtenhofer.
\newblock {SAM 2}: Segment anything in images and videos.
\newblock \emph{arXiv preprint arXiv:2408.00714}, 2024.

\bibitem[Samuel et~al.(2024)Samuel, Ben-Ari, Levy, Darshan, and Chechik]{samuel2024whereswaldo}
Dvir Samuel, Rami Ben-Ari, Matan Levy, Nir Darshan, and Gal Chechik.
\newblock Where's {Waldo}: Diffusion features for personalized segmentation and retrieval.
\newblock In \emph{Advances in Neural Information Processing Systems (NeurIPS)}, 2024.

\bibitem[Schuhmann et~al.(2022)Schuhmann, Beaumont, Vencu, Gordon, Wightman, Cherti, Coombes, Katta, Mullis, Wortsman, Schramowski, Kundurthy, Crowson, Schmidt, Kaczmarczyk, and Jitsev]{schuhmann2022laion5b}
Christoph Schuhmann, Romain Beaumont, Richard Vencu, Cade Gordon, Ross Wightman, Mehdi Cherti, Theo Coombes, Aarush Katta, Clayton Mullis, Mitchell Wortsman, Patrick Schramowski, Srivatsa Kundurthy, Katherine Crowson, Ludwig Schmidt, Robert Kaczmarczyk, and Jenia Jitsev.
\newblock {LAION-5B}: An open large-scale dataset for training next generation image-text models.
\newblock In \emph{Advances in Neural Information Processing Systems (NeurIPS) Datasets and Benchmarks Track}, 2022.

\bibitem[Sim{\'e}oni et~al.(2025)Sim{\'e}oni, Vo, Seitzer, Baldassarre, Oquab, Jose, Khalidov, Szafraniec, Yi, Ramamonjisoa, et~al.]{simeoni2025dinov3}
Oriane Sim{\'e}oni, Huy~V. Vo, Maximilian Seitzer, Federico Baldassarre, Maxime Oquab, Cijo Jose, Vasil Khalidov, Marc Szafraniec, Seungeun Yi, Micha{\"e}l Ramamonjisoa, et~al.
\newblock {DINOv3}.
\newblock \emph{arXiv preprint arXiv:2508.10104}, 2025.

\bibitem[Sundaram et~al.(2025)Sundaram, Chae, Tian, Beery, and Isola]{sundaram2025personalized}
Shobhita Sundaram, Julia Chae, Yonglong Tian, Sara Beery, and Phillip Isola.
\newblock Personalized representation from personalized generation.
\newblock In \emph{Proc. Int. Conf. Learning Representations (ICLR)}, 2025.

\bibitem[Thomee et~al.(2016)Thomee, Shamma, Friedland, Elizalde, Ni, Poland, Borth, and Li]{thomee2016yfcc100m}
Bart Thomee, David~A. Shamma, Gerald Friedland, Benjamin Elizalde, Karl Ni, Douglas Poland, Damian Borth, and Li-Jia Li.
\newblock {YFCC100M}: The new data in multimedia research.
\newblock \emph{Communications of the ACM}, 59\penalty0 (2):\penalty0 64--73, 2016.

\bibitem[Trivigno et~al.(2026)Trivigno, Alfaro, Cuttano, Berton, Pay{\'a}, and Masone]{trivigno2026foundyou}
Gabriele Trivigno, Marcos Alfaro, Claudia Cuttano, Gabriele Berton, Luis Pay{\'a}, and Carlo Masone.
\newblock {FoundYou}: A unified model for personalized segmentation and retrieval.
\newblock In \emph{Proc. European Conf. Computer Vision (ECCV)}, 2026.

\bibitem[Tsai et~al.(2026)Tsai, Lin, and Wang]{tsai2026fsssam3}
Yi-Jen Tsai, Yen-Yu Lin, and Chien-Yao Wang.
\newblock Few-shot semantic segmentation meets {SAM3}.
\newblock \emph{arXiv preprint arXiv:2604.05433}, 2026.

\bibitem[Tschandl et~al.(2018)Tschandl, Rosendahl, and Kittler]{tschandl2018ham10000}
Philipp Tschandl, Cliff Rosendahl, and Harald Kittler.
\newblock The {HAM10000} dataset, a large collection of multi-source dermatoscopic images of common pigmented skin lesions.
\newblock \emph{Scientific Data}, 2018.

\bibitem[Wang et~al.(2023)Wang, Zhang, Cao, Wang, Shen, and Huang]{wang2023seggpt}
Xinlong Wang, Xiaosong Zhang, Yue Cao, Wen Wang, Chunhua Shen, and Tiejun Huang.
\newblock {SegGPT}: Towards segmenting everything in context.
\newblock In \emph{Proc. IEEE/CVF Int. Conf. Computer Vision (ICCV)}, 2023.

\bibitem[Xiang et~al.(2018)Xiang, Schmidt, Narayanan, and Fox]{xiang2018posecnn}
Yu Xiang, Tanner Schmidt, Venkatraman Narayanan, and Dieter Fox.
\newblock {PoseCNN}: A convolutional neural network for 6{D} object pose estimation in cluttered scenes.
\newblock In \emph{Proc. Robotics: Science and Systems (RSS)}, 2018.

\bibitem[Xu et~al.(2024)Xu, Xie, Tan, Huang, Howes, Sharma, Li, Ghosh, Zettlemoyer, and Feichtenhofer]{xu2024metaclip}
Hu Xu, Saining Xie, Xiaoqing~Ellen Tan, Po-Yao Huang, Russell Howes, Vasu Sharma, Shang-Wen Li, Gargi Ghosh, Luke Zettlemoyer, and Christoph Feichtenhofer.
\newblock Demystifying {CLIP} data.
\newblock In \emph{Proc. Int. Conf. Learning Representations (ICLR)}, 2024.

\bibitem[Yao et~al.(2022)Yao, Cao, Feng, Cheng, and Han]{yao2022isaid5i}
Xiwen Yao, Qinglong Cao, Xiaoxu Feng, Gong Cheng, and Junwei Han.
\newblock Scale-aware detailed matching for few-shot aerial image semantic segmentation.
\newblock \emph{IEEE Trans. Geoscience and Remote Sensing (TGRS)}, 2022.

\bibitem[Ypsilantis et~al.(2023)Ypsilantis, Chen, Cao, Lipovsk{\'y}, Dogan-Sch{\"o}nberger, Makosa, Bluntschli, Seyedhosseini, Chum, and Araujo]{ypsilantis2023uned}
Nikolaos-Antonios Ypsilantis, Kaifeng Chen, Bingyi Cao, M{\'a}rio Lipovsk{\'y}, Pelin Dogan-Sch{\"o}nberger, Grzegorz Makosa, Boris Bluntschli, Mojtaba Seyedhosseini, Ond{\v{r}}ej Chum, and Andr{\'e} Araujo.
\newblock Towards universal image embeddings: A large-scale dataset and challenge for generic image representations.
\newblock In \emph{Proc. IEEE/CVF Int. Conf. Computer Vision (ICCV)}, 2023.

\bibitem[Zhai et~al.(2023)Zhai, Mustafa, Kolesnikov, and Beyer]{zhai2023siglip}
Xiaohua Zhai, Basil Mustafa, Alexander Kolesnikov, and Lucas Beyer.
\newblock Sigmoid loss for language image pre-training.
\newblock In \emph{Proc. IEEE/CVF Int. Conf. Computer Vision (ICCV)}, 2023.

\bibitem[Zhang et~al.(2024{\natexlab{a}})Zhang, Gao, Jiao, Liu, and Wei]{zhang2024gfsam}
Anqi Zhang, Guangyu Gao, Jianbo Jiao, Chi~Harold Liu, and Yunchao Wei.
\newblock Bridge the points: Graph-based few-shot segment anything semantically.
\newblock In \emph{Advances in Neural Information Processing Systems (NeurIPS)}, 2024{\natexlab{a}}.

\bibitem[Zhang et~al.(2024{\natexlab{b}})Zhang, Jiang, Guo, Yan, Pan, Ma, Dong, Gao, and Li]{zhang2024persam}
Renrui Zhang, Zhengkai Jiang, Ziyu Guo, Shilin Yan, Junting Pan, Xianzheng Ma, Hao Dong, Peng Gao, and Hongsheng Li.
\newblock Personalize segment anything model with one shot.
\newblock In \emph{Proc. Int. Conf. Learning Representations (ICLR)}, 2024{\natexlab{b}}.

\bibitem[Zhou et~al.(2022)Zhou, Yang, Loy, and Liu]{zhou2022coop}
Kaiyang Zhou, Jingkang Yang, Chen~Change Loy, and Ziwei Liu.
\newblock Learning to prompt for vision-language models.
\newblock \emph{Int. J. Computer Vision (IJCV)}, 2022.

\bibitem[Zhou et~al.(2026)Zhou, Zhai, Hu, Chen, Li, and Wang]{zhou2026m2c}
Quan Zhou, Shaoqing Zhai, Qiang Hu, Jia Chen, Qiang Li, and Zhiwei Wang.
\newblock Mask to concept: Auto-promptable {SAM3} via efficient test-time concept embedding search for few-shot annotation.
\newblock In \emph{Proc. Int. Conf. Medical Image Computing and Computer-Assisted Intervention (MICCAI)}, 2026.

\end{thebibliography}
}

\end{document}